\documentclass{article} 
\usepackage[textsize=footnotesize,disable]{todonotes}
\usepackage[T1]{fontenc}
\usepackage{iclr2027_conference,times}
\pdfoutput=1

\usepackage{amsmath,amsfonts,bm}

\def\eqref#1{equation~\ref{#1}}

\def\1{\bm{1}}

\def\rs{{\textnormal{s}}}

\DeclareMathAlphabet{\mathsfit}{\encodingdefault}{\sfdefault}{m}{sl}
\SetMathAlphabet{\mathsfit}{bold}{\encodingdefault}{\sfdefault}{bx}{n}

\newcommand{\E}{\mathbb{E}}
\newcommand{\Ls}{\mathcal{L}}
\newcommand{\R}{\mathbb{R}}

\newcommand{\reg}{\lambda}

\DeclareMathOperator*{\argmax}{arg\,max}
\DeclareMathOperator*{\argmin}{arg\,min}

\DeclareMathOperator{\sign}{sign}

\DeclareMathOperator{\scale}{scale}

\newcommand{\drvA}{\mathbf{A}}
\newcommand{\drvB}{\mathbf{B}}
\newcommand{\drvC}{\mathbf{C}}
\newcommand{\drvK}{\mathbf{K}}
\newcommand{\drvV}{\mathbf{V}}

\DeclareMathOperator{\cheetah}{\textsc{BeamAlignment}}
\DeclareMathOperator{\relign}{\textsc{Relign}}
\DeclareMathOperator{\optiland}{\textsc{LensAlignment}}
\DeclareMathOperator{\interferobot}{\textsc{Interferobot}}
\DeclareMathOperator{\bolt}{\textsc{SpheroEnv}}
\DeclareMathOperator{\lighttunnel}{\textsc{LightTunnel}}

\usepackage{tikz}
\usepackage{graphicx}
\usepackage{booktabs}
\usepackage{subcaption}
\usepackage{hyperref}
\usepackage{url}
\usepackage{amsthm}
\usepackage{amssymb}

\theoremstyle{plain}
\newtheorem{theorem}{Theorem}
\newtheorem{proposition}{Proposition}
\newtheorem{lemma}{Lemma}
\newtheorem{corollary}{Corollary}
\theoremstyle{definition}
\newtheorem{defn}{Definition}
\newtheorem{example}{Example}
\theoremstyle{remark}
\newtheorem{remark}{Remark}

\title{Action-coordinate world models for precise control from offline data}

\author{Tobias Schm\"ahling, Edgar Wolf \& Tobias Windisch \\
Institute for Machine Vision \\
University of Applied Sciences Kempten \\
Kempten, Germany \\
\texttt{\{tobias.schmaehling,edgar.wolf,tobias.windisch\}@hs-kempten.de}
}

\iclrfinalcopy
\begin{document}

\maketitle
\lhead{Preprint.}

\begin{abstract}
World models are trained to predict and then used to plan. Where the task demands precision, the
two objectives come apart: a model that fits its observations can still leave the planner without a
route to the target.
We study tasks in which objects have to be placed precisely to maximize a signal, although their
positions are never observed directly and a context both displaces them and distorts every
movement.
For them, we introduce action-coordinates, latent representations in which actions act
linearly and the target sits at the origin, and build a world model architecture on top of them
that moves structure from the planner into the representation.
Our theory gives conditions under which action-coordinates exist, the structure they impose, and
when they can be learned from high-dimensional observations, together with a closed-form policy
and conditions under which it is optimal.
On challenging benchmarks of high-fidelity, visually observed tasks, action-coordinate world
models outperform planner-based and gradient-based world models and confirm the assumptions of
our theory.
\end{abstract}

\begin{center}
    \url{https://hs-kempten.github.io/ac_world_model/}
\end{center}

\section{Introduction}

Model-based reinforcement learning promises control where interaction is expensive: a world model
is fitted to logged transitions, and a planner searches it for the action to apply, by imagining
rollouts in a learned latent space~\citep{dreamer}, by training on the robot
itself~\citep{daydreamer}, or by gradient-based planning on the predicted
return~\citep{psenka2026parallel}. This division of labor leaves the search with the harder half,
where planning over a learned model is considerably harder than the accuracy of that model
suggests~\citep{search_in_mbrl}. Offline, these difficulties
compound~\citep{levine2020offline}: the planner exploits the model where the data end, a failure
mode that model-based offline methods counter with uncertainty penalties or
pessimism~\citep{mopo,morel}.
Tasks on high-precision technical systems that are operated under partial observability, and
whose reward is highly sensitive to small misalignments, are a failure case of this
division: a residual the model considers small can be a large misalignment, and if no single image
reveals the context, identifying it across frames falls to the planner, which cannot return it to
the model.

We ask how much of the control problem in such tasks a learned representation can carry. Latent
spaces in which actions act simply are a familiar track (Section~\ref{sec:related}), where the
operator that moves the latent is typically learned as well. We take a more radical route that
makes planning in the latent trivial: we learn \emph{action-coordinate systems}, latent
coordinates in which actions act linearly and the target sits at the origin. Solving such a task is then steering the latent to zero, which is closed-form, and no
search is left to a planner. The heavy
lifting falls to the encoder, which has to absorb the distortion a context causes into coordinates
that remain linear in the actions.

In Section~\ref{sec:acs}, we formalize action-coordinate systems, study when they exist, and when
a closed-form policy is step-optimal. Section~\ref{sec:learning} settles when an encoder can
realize them from images and actions alone, how much history it needs, and that a memoryless
encoder suffices when the context is identified from probing steps instead. Our benchmark is a
challenging set of contextual, visually observed tasks from optics, accelerator physics and
robotics, two of which run on real hardware, which we bring under one mathematical structure and
show to admit action-coordinates (Section~\ref{sec:environments}). 
Finally, we solve these tasks from high-dimensional offline data alone, with fewer episodes and a
better final reward than other model-based and model-free baselines (Section~\ref{sec:experiments}).

\subsection{Problem formulation}\label{sec:positioning}
We study episodic reachability problems on contextual, partially observed systems. 
At state $s\in\mathcal{P}\subset\R^m$, 
an action $a \in \mathcal{A} \subset \R^d$ 
changes the system's state through a dynamics
$s' = f(s, a, W)$ depending on
an unobserved \emph{context} $W \in \mathcal{W}$ which is drawn once per episode and stays
fixed while the episode runs.
We assume that $f(\cdot,\cdot, W)$ is smooth for every $W\in\mathcal{W}$ and \emph{driftless}, that
is, $f(s, a, W)\neq s$ if and only if
$a\in\mathcal{A}\setminus\{0\}$, and \emph{reachable}, i.e., for all $s, s' \in \mathcal{P}$ and
$W\in\mathcal{W}$ there is an $a_{1:n}\in\mathcal{A}^n$ with $f(s, a_{1:n}, W) = s'$. 
Moreover, $\mathcal{A}\subset\R^d$ is compact, convex and
symmetric with $0$ in its interior, the canonical case being the box
$\mathcal{A}=[-1,1]^d$. 
Neither $s$ nor $W$ is observed and instead, the agent reads a high-dimensional noisy
observation $O(s,W) \in \mathcal{O}$ together with a
reward $R(s,W)$ that measures how well the system performs at $s$. An episode ends once a
step limit $T$ is reached. Solving such a task is a reinforcement learning problem on a contextual Markov decision
process~\citep{pmlr-v83-modi18a}, in which $W$ is a hidden parameter of dynamics, observation and
reward that stays fixed while the episode runs. No single observation determines $W$, so a policy
$\pi$ draws the action $a_t$ from the observations and actions seen so far,
$a_t\sim\pi(\cdot\mid o_{1:t},a_{1:t-1})$ with $o_i := O(s_i, W)$, and we search for a policy
that maximizes the expected return
$\mathcal{J}(\pi)=\E\left[\textstyle\sum_{t=1}^{T}\gamma^{t-1}R(s_t, W)\right]$,
where the expectation covers the observation noise and the policy as well, and $\gamma\in(0,1]$
discounts later steps. As reward is paid at every step, $\mathcal{J}$ enforces reaching the set
\begin{equation}
    \label{eq:target}
    \mathcal{M}_W := \argmax_{s \in \mathcal{P}} R(s, W)\subset\mathcal{P},
\end{equation}
early and staying there. Maximizing the return is thus the reachability problem we started
from, steering to $\mathcal{M}_W$ in as few steps as possible.

\subsection{Environments}\label{sec:environments}
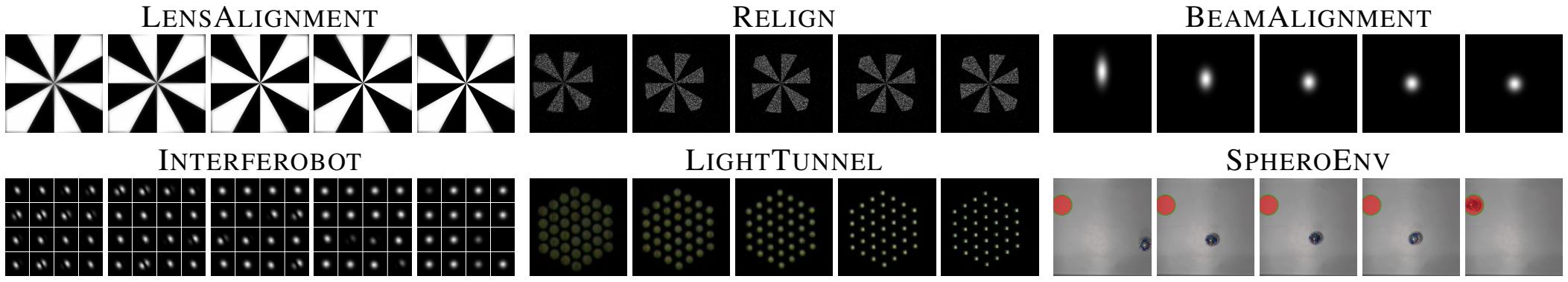
\begin{figure}[ht]
    \centering
    \scalebox{0.98}{
    \begin{tikzpicture}
        \node[] (a) at (0,0) {\includegraphics[width=0.33\textwidth]{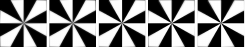}};
        \node[] (b) at (4.75,0) {\includegraphics[width=0.33\textwidth]{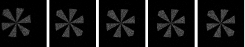}};
        \node[] (c) at (9.5,0) {\includegraphics[width=0.33\textwidth]{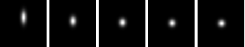}};
        \node[] (d) at (0,-1.3) {\includegraphics[width=0.33\textwidth]{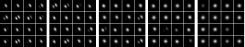}};
        \node[] (e) at (4.75,-1.3) {\includegraphics[width=0.33\textwidth]{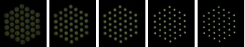}};
        \node[] (f) at (9.5,-1.3) {\includegraphics[width=0.33\textwidth]{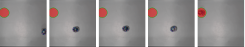}};
        \node[above=-0.15cm of a, scale=0.8] {$\optiland$};
        \node[above=-0.15cm of b, scale=0.8] {$\relign$};
        \node[above=-0.15cm of c, scale=0.8] {$\cheetah$};
        \node[above=-0.15cm of d, scale=0.8] {$\interferobot$};
        \node[above=-0.15cm of e, scale=0.8] {$\lighttunnel$};
        \node[above=-0.15cm of f, scale=0.8] {$\bolt$};

    \end{tikzpicture}
    }
    \caption{Trajectories towards the optimum per environment, read left to right.}

    \label{fig:env-trajectories}
\end{figure}

We use the following environments
which share the structure of
Section~\ref{sec:positioning}: an image as the observation, a reward that is maximal at a target
set displaced by context, and an actuation the same context rescales.
$\optiland$ and $\relign$
are active alignment tasks~\citep{relign}, each moving a lens system, one is a Cooke triplet the
other one inspired by a real-world optical system,
whose individual lenses are decentered and tilted anew in every episode. 
$\cheetah$ steers a
charged-particle beam onto the diagnostic screen of the ARES experimental
area~\citep{particle_accelerator}. $\interferobot$ overlaps the two beams of an optical
interferometer~\citep{interferobot}. $\lighttunnel$ tunes focus, gain and two polarizers of a camera
looking into a light tunnel~\citep{lighttunnel}. $\bolt$ drives a rolling-ball robot to a goal in a
planar arena~\citep{siffl_rlive}. Figure~\ref{fig:env-trajectories} shows example trajectories,
Section~\ref{sec:envs-appendix} the details.
The tasks differ in what that
context is, a manufacturing defect, an incoming beam, an actuator calibration, the color of the
illumination or an unknown action frame, in whether the target set is a point or a line, as for
$\cheetah$, where $5$ magnets steer $4$ beam parameters, and in where they run: $\lighttunnel$ is
a physical device and $\bolt$ has a hardware twin, the others are simulators. Some also expose a
low-dimensional vector observation, which separates perception from control.
Two properties make this class hard. First, $W$ has to be inferred from few
high-dimensional observations, and unseen contexts occur at test time. Second, $R$ changes
abruptly near $\mathcal{M}_W$ (see Figure~\ref{fig:reward-landscapes}), so only precise movements reach the target, and the attainable
value of $R(\cdot,W)$ is unknown, leaving no absolute scale for progress.

\subsection{Related work}\label{sec:related}

Planning with a learned world model hands the action to an optimizer searching a model trained
for prediction. Descending the gradient of a learned forward model goes back
to~\citet{jordan_rumelhart1992,schmidhuber1990,nguyen_widrow1990} and returns in gradient-based
planning with neural world models~\citep{gbp_worldmodels,dreammpc,dwm_offline} and in policies
trained through the model~\citep{svg,dreamer,shac,diff_mpc}; over long horizons these gradients
explode~\citep{metz2021gradients} or stall in local optima~\citep{psenka2026parallel}, which
sampling planners~\citep{planet,tdmpc2} escape at the cost of many model
evaluations~\citep{bharadhwaj2020cem}. Either optimizer exploits a model trained for prediction
and repurposed as an objective over actions, the \emph{objective
mismatch}~\citep{lambert2020mismatch,parthasarathy2025traintest}, which decision-aware
losses~\citep{vaml,nikishin2022omd} and planner-shaped latents~\citep{upn} reduce while keeping the
search. In contrast, we remove it: in action-coordinates the step to the target is a linear solve
(Section~\ref{sec:inference}), with no horizon to differentiate through and no action objective to
exploit.

Actions acting on a latent by a fixed transformation go back to \citet{are}'s
semidefinite-programming embedding into distance-preserving points. Descendants learn a linear
group representation~\citep{quessard2020,keurti2023hae} or fix known
transformations~\citep{delliaux2025group,higgins2018,casellesdupre2019}. Others linearize the
dynamics: locally with a state-dependent gain and iLQR~\citep{e2c,pcc}; globally in a lifted
Koopman space~\citep{deep_koopman,koopman_mpc,takeishi2017lkis,koopman_inputs,bilinear_koopman};
per episode, as a contextual or hidden-parameter
MDP~\citep{hallak2015cmdp,hipmdp,perez2020ghp,cadm,varibad,forgione2023,solar,neural_fly}; or with
the goal as temporal or quasimetric distance~\citep{hilp,qrl}. Uncalibrated visual
servoing~\citep{uvs_broyden,uvs_experimental,deep_servoing} estimates a state-dependent gain online and steps
through its pseudoinverse, with convergence guaranteed near the goal
(Section~\ref{sec:servoing}). All learn this operator. We
prescribe it instead: translation collapses the representation to one gain, the sole entry point
for context, fitted by ridge regression over a learned delay-embedding
window~\citep{bakarji2023delay} with actions replacing a free lag. The latent is globally linear
and driftless, of the action's dimension rather than lifted, with the target at the origin and its
norm ordered by reward rather than by a learned value.

Offline model-based RL keeps the policy where the model is trusted, by an uncertainty
penalty~\citep{mopo}, a pessimistic MDP~\citep{morel}, or MPC through a model learned from
logs~\citep{mbop}; latent-prediction models plan offline to an observed goal without policy or
reward model~\citep{dinowm,pldm}, whereas our goal is context-displaced and inferred. Partial
coverage needs data covering the competing policy's
occupancy~\citep{xie2021pessimism,uehara2022partial}. Our anchored collection reverses an outward
walk from the optimum physically, as do reverse curricula and backward imagination, online or via
a learned model~\citep{nair2020timereversal,florensa2017reverse,romi}, and this high-quality,
low-coverage data challenges model-free offline learning~\citep{dataset-perspective}. 

Optical and particle-accelerator alignment instantiate this problem physically and are almost
entirely addressed model-free (see Section~\ref{sec:env-optiland} and
Section~\ref{sec:env-cheetah}); the classical fixed linear map from misalignment to aberration is
the gain we learn per context from data. In~\cite{lift}, augmentations for model-free offline RL are
studied for positioning tasks.

\section{Action-coordinate systems}\label{sec:acs}

\begin{figure}[ht!]
    \refstepcounter{figure}
    \centering
    \begin{subfigure}[t]{0.42\textwidth}
        \centering
        \resizebox{\linewidth}{!}{\input{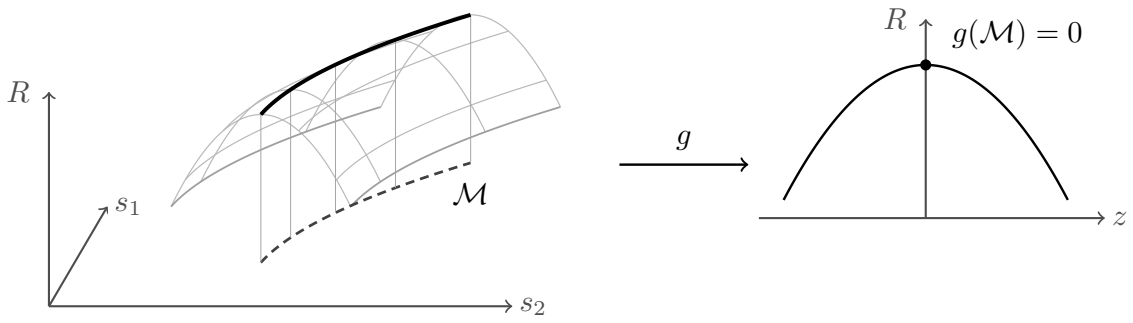}}
        \subcaption{Dynamics $f(s,a) = e^{a_1}\mathrm{Rot}(a_2)\cdot s$ with $\mathrm{Rot}(t)$ 
            rotation matrix by $t$ and log-polar $g$.}\label{fig:action-coordinates}
    \end{subfigure}
    \hfill
    \begin{subfigure}[t]{0.54\textwidth}
        \centering
        \resizebox{\linewidth}{!}{\begin{tikzpicture}[
    scale=1.25,
    x={(0.34cm,0.58cm)}, y={(0.88cm,0cm)}, z={(0cm,0.95cm)},
    mesh/.style={gray!55, line width=0.4pt},
    rim/.style={gray!75, line width=0.6pt},
    crest/.style={black, line width=1.3pt},
    slice/.style={black, line width=0.8pt},
    target/.style={black!75, line width=0.9pt, densely dashed},
    drop/.style={black!35, line width=0.3pt},
    axis/.style={->, black!70, line width=0.7pt},
    dot/.style={circle, fill=black, inner sep=1.3pt},
    lab/.style={fill=white, inner sep=1.5pt},
  ]
  \def\cl{0.6}
  \def\fl{-1.45}

  \begin{scope}
    \foreach \q in {0.2,0.6,1.4,1.8}{
      \draw[mesh] plot[variable=\z, domain=-0.95:0.95, samples=41, smooth]
        ({\q}, {0.5*\q*\q+\cl+\z}, {-\z*\z});
    }
    \foreach \z in {-0.8,-0.4,0.4,0.8}{
      \draw[mesh] plot[variable=\t, domain=0.2:1.8, samples=41, smooth]
        ({\t}, {0.5*\t*\t+\cl+\z}, {-\z*\z});
    }
    \foreach \z in {-0.95,0.95}{
      \draw[rim] plot[variable=\t, domain=0.2:1.8, samples=41, smooth]
        ({\t}, {0.5*\t*\t+\cl+\z}, {-\z*\z});
    }

    \draw[target] plot[variable=\t, domain=0.2:1.8, samples=61, smooth]
      ({\t}, {0.5*\t*\t+\cl}, {\fl});
    \foreach \t in {0.2,0.6,1.0,1.4,1.8}{
      \draw[drop] ({\t},{0.5*\t*\t+\cl},{\fl}) -- ({\t},{0.5*\t*\t+\cl},{0});
    }
    \draw[crest] plot[variable=\t, domain=0.2:1.8, samples=61, smooth]
      ({\t}, {0.5*\t*\t+\cl}, {0});

    \coordinate (O) at (-0.5,-1.35,\fl);
    \draw[axis] (O) -- ++(1.6,0,0) node[lab, anchor=west, inner sep=2pt] {$s_1$};
    \draw[axis] (O) -- ++(0,4.9,0) node[lab, anchor=west, inner sep=2pt] {$s_2$};
    \draw[axis] (O) -- ++(0,0,2.1) node[lab, anchor=east, inner sep=2pt, xshift=-4pt] {$R$};

    \node[lab, anchor=north, inner sep=2pt] at (1.8,2.22,-1.59) {$\mathcal{M}$};
  \end{scope}

  \begin{scope}[xshift=6.8cm, yshift=0.15cm, x={(1.15cm,0cm)}, y={(0cm,0.95cm)}]
    \def\rs{0.45}
    \def\zl{-1.05}
    \draw[axis] (-1.35,\zl) -- (1.45,\zl) node[anchor=west, inner sep=2pt] {$z$};
    \draw[axis] (0,\zl) -- (0,0.9) node[lab, anchor=east, inner sep=2pt, xshift=-4pt] {$R$};
    \draw[slice] plot[variable=\z, domain=-1.15:1.15, samples=61, smooth]
      ({\z}, {\rs-\z*\z});
    \node[dot] at (0,\rs) {};
    \node[lab, anchor=west, inner sep=2pt] at (0.16,\rs+0.3) {$g(\mathcal{M})=0$};
  \end{scope}

  \begin{scope}[x={(1cm,0cm)}, y={(0cm,1cm)}]
    \draw[->, line width=0.8pt] (3.95,-0.35) -- (5.15,-0.35)
      node[midway, above=1pt] {$g$};
  \end{scope}
\end{tikzpicture}}
        \subcaption{Reward anchoring of dynamics from
            Example~\ref{ex:ramp-anchored}.}\label{fig:ramp-reward}
    \end{subfigure}
    \caption{Action-coordinate systems and reward anchoring.}
\end{figure}

In this section, we formulate and study coordinate systems in which the dynamics $f$ becomes
easier to control with respect to a task specified by a reward $R$.
For a sequence $a_{1:n} \in \mathcal{A}^n$ we write $f(s, a_{1:n}, W) := f(\ldots
f(f(s,a_1, W),a_2, W)\ldots,a_n, W)$ for the position it steers $s$ to.
Throughout, the position space $\mathcal{P}\subseteq\R^m$ is open and simply connected.
The
\emph{actuation Jacobian} is the smooth map $J_W\colon\mathcal{P}\to\R^{m\times d}$ whose columns
$J_{W,i} := \partial_i f(\cdot, 0, W)$ are the partial derivatives with respect to the $i$-th action
dimension. The dynamics $f$ is \emph{fully
actuated} if $m=d$ and $J_W(s)$ is invertible for every $s\in\mathcal{P}$. All proofs are in
Section~\ref{sec:acs-appendix}, and Section~\ref{sec:real-world} discusses when our assumptions
are violated in real-world systems.

\subsection{Definition and properties}
We start by studying under which conditions a dynamics $f$ admits a coordinate change where movement
becomes linear and additive in the actions.
For simplicity, the context $W$ is fixed and dropped from the notation, so $f(s,a) := f(s,a,W)$ and
$J_W=J$.

\begin{defn}[Action-coordinates]\label{def:chart}
    Let $1 \leq \ell \leq d$. An \emph{action-coordinate system of rank $\ell$} is a
    pair $(g, B)$ of a map $g\colon\mathcal{P}\to\R^\ell$ and a matrix $B\in\R^{\ell\times d}$ of
    rank $\ell$ satisfying
    \begin{equation}
        \label{eq:chart}
        g(f(s,a)) = g(s) + B\cdot a \quad \text{for all } (s,
        a)\in\mathcal{P}\times\mathcal{A} .
    \end{equation}
    We call $g$ the \emph{chart} and $B$ the \emph{gain} of the action-coordinate system and it is
    \emph{full} if $\ell = d$.
\end{defn}

On a real-world system, an action-coordinate system can be seen as the inverse kinematics of its
mechanism. A mechanism whose position is a function of its actuator coordinate $q\in\R^d$ alone has
a forward kinematics $s=\kappa(q)$ with a diffeomorphism $\kappa\colon\R^d\to\mathcal{P}$, and a
command $a$ that advances $q$ by $\Gamma a$ for a fixed invertible gain $\Gamma\in\R^{d\times d}$
moves the position to $f(s,a) = \kappa\left(\kappa^{-1}(s)+\Gamma a\right)$. The pair
$(\kappa^{-1},\Gamma)$ is then a full action-coordinate system, however non-linear $\kappa$ is, so
the chart an encoder learns is the inverse kinematics. Section~\ref{sec:real-world} says what
$\kappa$ and $\Gamma$ are on industrial hardware. 

Action-coordinate systems ask the raw action to enter linearly. A wider notion replaces
$B\cdot a$ by $B\cdot\phi_\eta(g(s), a)$ for a learned feature map $\phi_\eta$, as in Koopman
realizations~\citep{koopman_inputs,bilinear_koopman} (Section~\ref{sec:lifted}). Our formulation
is more restrictive but allows for telescoping latent increments.
A policy sees only observations and rewards, and a system with a chart responds to every action
sequence exactly like the linear system it charts to. 
In Section~\ref{sec:flow}, we study a more general class of non-linear dynamics admitting
action-coordinates.
Definition~\ref{def:chart} fixes neither origin nor basis: if $(g,B)$ is an action-coordinate
system, then so is $(Lg + v, LB)$ for every $L\in\R^{\ell'\times\ell}$ of rank $\ell'$ and every
$v\in\R^{\ell'}$ (Proposition~\ref{prop:gauge}). For fully actuated dynamics, a smooth $g$ is
coupled with $B$ by the differential equation $Dg(s)=B\cdot J^{-1}(s)$
(Proposition~\ref{prop:dchart}).

\begin{defn}[Reversible dynamics]\label{def:reversible}
    The dynamics $f$ is \emph{reversible} if
    $f(f(s,a_1, W),a_2,W) = f(s,a_1+a_2, W)$ for all $s\in\mathcal{P}$, all 
    $a_1,a_2\in\mathcal{A}$ with $a_1+a_2\in\mathcal{A}$, and all $W\in\mathcal{W}$.
    \end{defn}

Applying first $a_1$ and then $a_2$ in a reversible dynamics is the same as
applying $a_1 +a_2$ in one step provided it is in $\mathcal{A}$, so in particular an action $a$ is
undone by $-a$. The environments from
Section~\ref{sec:environments} are, at least to some extent, reversible and hence admit
action-coordinates:

\begin{theorem}[Reversibility]\label{thm:reversible}
    A fully actuated dynamics is reversible if and only if it admits a full action-coordinate system.
\end{theorem}

Note that Theorem~\ref{thm:reversible} is not a complete characterization of the existence of
action-coordinate systems, as non-reversible dynamics can still admit them
(Example~\ref{ex:full-but-not-fully-actuated}).

\subsection{Reward anchoring}\label{sec:anchoring}

So far the coordinates carry no information about the task. Ideally, the chart $g$
normalizes the target in the sense that $g(s)=0$ exactly for the $s$ in the target set. We
analyze such anchors for general sets $\mathcal{M}\subset\mathcal{P}$ and for $\mathcal{M}_W$
from~\eqref{eq:target}. If $\mathcal{M}_W$ is a single point, we write $\mathcal{M}_W = \{s_W\}$.

\begin{defn}[Anchored coordinates]\label{def:ranchored}
    Let $\mathcal{M}\subseteq\mathcal{P}$. A map $g\colon\mathcal{P}\to\R^\ell$ is \emph{anchored at
    $\mathcal{M}$} if $g^{-1}(0)=\mathcal{M}$.
    An action-coordinate system $(g,B)$ is \emph{anchored at
    $\mathcal{M}$} if $g$ is anchored at $\mathcal{M}$. 
    It is \emph{$R$-anchored} for the context $W$ if it is anchored
    at $\mathcal{M}_W$.
\end{defn}

For a singleton $\mathcal{M}=\{s_0\}$, anchoring is a translation of $g$ by $-g(s_0)$
(Proposition~\ref{prop:gauge}), and it forces the action-coordinate system to be full
(Lemma~\ref{lem:singleton}). For a larger $\mathcal{M}$ it is a genuine demand, and the
action-coordinate system needs to be \emph{separating} (see Section~\ref{sec:separability}).
Intuitively, if $g(s)=g(s')$ for two different $s,s'\in\mathcal{M}$, then the coordinates cannot
tell the two states apart, and the system is separating if the actions in $\ker B$, which leave $g$
where it is, lead from one state to the other. Thus, a target set $\mathcal{M}$ larger than a single
point that is sent to $0$  by $g$, as for $\cheetah$, forces an
action-coordinate system of rank $\ell < d$.
Example~\ref{ex:ramp-anchored}, illustrated in Figure~\ref{fig:ramp-reward}, anchors an
action-coordinate system at a non-trivial set $\mathcal{M}$.
We want to emphasize that the restriction to driftless dynamics is crucial here: Although
action-coordinate systems for dynamics with drifts can exist (Remark~\ref{rem:drift}), anchoring
them at $\mathcal{M}_W$ at the same time may be impossible. 

Given an $R$-anchored action-coordinate system $(g, B)$ for a context $W$, maximizing the reward
is equivalent to steering to $0$ in action-coordinates. To define the optimal action, we need a
norm on the latent space. One action step moves the
coordinates by an element of $B\cdot\mathcal{A} = \{Ba : a \in \mathcal{A}\}\subset\R^\ell$, a
compact convex symmetric set with $0$ in its interior because $\mathcal{A}$ is and $B$ has rank
$\ell$. For $z\in\R^\ell$, the Minkowski gauge $\|z\|_B := \inf\{t > 0 : z \in
t\,B\cdot\mathcal{A}\}$ is a norm on $\R^\ell$ whose closed unit ball is $B\cdot\mathcal{A}$,
and $\lceil\|z\|_B\rceil$ is the minimal number of action steps needed to reach $z$ in the latent space.
This proves that the following policy is step-optimal:
\begin{equation*}
    \pi^\ast_B(z)\in\argmin_{a\in\mathcal{A}} \|z+Ba\|_B .
\end{equation*}

\begin{theorem}[Step-optimality]\label{thm:optpolicy}
    Let $(g_W,B_W)$ be an $R$-anchored action-coordinate system for the context $W$. Then
    $\pi^\ast_{B_W}$ reaches the target $\mathcal{M}_W$ in the minimal number
    of steps from every $s\in\mathcal{P}$.
\end{theorem}

Steering $g$ to $0$ through $B$ is closely related to image-based visual servoing~\citep{servo_tutorial}
with $g$ as image features and $B$ as interaction matrix, except that here,
step-optimality holds on all of $\mathcal{P}$ and not only near the target. This connection is
discussed in more detail in Section~\ref{sec:servoing}.
Although $R$-anchored action-coordinate systems are only unique up to a linear transformation $L$,
Theorem~\ref{thm:optpolicy} is invariant to these transformations: replacing
$(g,B)$ by $(Lg, LB)$ replaces $B\cdot\mathcal{A}$ by $L\,B\cdot\mathcal{A}$ and leaves
$\|Lg(s)\|_{LB} = \|g(s)\|_B$. Evaluating $\pi^\ast_B$ means solving the convex problem
$\min_{a\in\mathcal{A}} \|z + Ba\|_B$ at every step. A closed-form alternative uses the
Tikhonov-regularized pseudoinverse of $B$,
\begin{equation}
\label{eq:plan}
\pi_{B,\varepsilon}(z) =\scale_{\mathcal{A}}\left( -\left(B^\top B + \varepsilon I\right)^{-1}B^\top
z\right)\in\mathcal{A}
\end{equation}
which is the Moore--Penrose pseudoinverse for $\varepsilon \to 0$ and where
$\scale_{\mathcal{A}}$ scales the vector into $\mathcal{A}$ along its own ray
(see also Section~\ref{sec:scaleA} for implementation details).
If $B$ is not invertible, $\pi_{B,0}$
is not guaranteed to be step-optimal (Remark~\ref{rem:attain}), but for full systems it is.

\begin{corollary}[Closed-form policy for full systems]\label{cor:timeopt}
    Let $(g_W,B_W)$ be an $R$-anchored action-coordinate system for the context $W$ which is full.
    Then $\pi_{B_W,0}$ reaches the target $\mathcal{M}_W$ in the minimal number
    of steps from every $s\in\mathcal{P}$.
\end{corollary}

Note that $\mathcal{M}_W$ need not be a singleton in Corollary~\ref{cor:timeopt}
(Example~\ref{ex:full-but-not-fully-actuated}), and Remark~\ref{rem:closedform} gives further
conditions under which closed-form policies are step-optimal. 

In practice, the tasks of Section~\ref{sec:environments} relax this termination criterion to a
tolerance $C$: reaching $\mathcal{T}_C := \{s\in\mathcal{P} : R(s, W)\ge C\}$ suffices. The
direction from which the latent approaches the target then matters, as $\mathcal{T}_C$ need not be
a ball of $\|\cdot\|_B$.

\begin{defn}[Radiality]\label{def:radial}
    The reward $R$ is \emph{radial} in an action-coordinate system $(g, B)$ for $W\in\mathcal{W}$ if there is a strictly
    decreasing $\rho_W\colon [0,\infty) \to \R$ with
        $R(s, W) = \rho_W\big(\|g(s)\|_B\big)$ for all $s \in \mathcal{P}$.
\end{defn}

Intuitively, radiality asks the reward to fall off equally fast in every direction of the
action-coordinates, measured in $\|\cdot\|_B$ rather than the Euclidean norm
(Remark~\ref{rem:tolerance-numbers}), and it implies $R$-anchoring
(Lemma~\ref{lem:radial-anchored}). Example~\ref{ex:radial-reward} shows a task whose reward is
highly asymmetric in the original coordinates but radial in a suitable action-coordinate system,
and Figure~\ref{fig:reward-landscapes} shows that the environments of
Section~\ref{sec:environments} satisfy the definition up to a small defect. For a threshold $C < \rho_W(0)$ and the radius $r :=
\rho_W^{-1}(C)$, radiality gives $\mathcal{T}_C = g^{-1}(\{y \in \R^\ell : \|y\|_B \le r\})$, and
$\pi^\ast_B$ reaches this set step-optimally. For $C = \rho_W(0)$ this is a special case of
Theorem~\ref{thm:optpolicy}.

\begin{corollary}\label{cor:tolerance}
    Let $R$ be radial in an action-coordinate system $(g,B)$ for $W\in\mathcal{W}$ with profile $\rho_W$. Then $\pi^\ast_B$ reaches
    $\mathcal{T}_C$ from every $s\in\mathcal{P}$ in the minimal number of steps for all $C <
    \rho_W(0)$.
\end{corollary}

\section{Learning action-coordinates}\label{sec:learning}

While the previous section deals with the existence of action-coordinates, this section asks
whether an encoder $e_\theta$ can output them from a stacked window of $k$ observations and
actions. For $W\in\mathcal{W}$, $s\in\mathcal{P}$, and actions
$a_{1:k-1}\in\mathcal{A}^{k-1}$ we set
$s_1=s$ and $s_{i+1}=f(s_{i}, a_{i}, W)$ for $1\le i<k$ and define
\begin{align*}
    h(W, s, a_{1:k-1}) &:= \big(O(s_1, W), \ldots, O(s_k, W)\big)\times \big(a_1, \ldots,
    a_{k-1}\big)\in\mathcal{O}^k\times\mathcal{A}^{k-1}.
\end{align*}

\subsection{Realizability and identifiability}
Section~\ref{sec:realizability} studies under which conditions an encoder $e$ realizes the charts
$(g_W)_{W\in\mathcal{W}}$ of a family of action-coordinate systems, that is, $e\big(h(W, s,
a_{1:k-1})\big) = g_W(s_k)$ (Definition~\ref{def:realizable}), and which history length $k$ this
requires. Simple examples show that $k=1$ can be insufficient because of symmetries in the
observations (Example~\ref{ex:history}). Moreover, action-coordinate systems that are equivalent
up to a linear transformation (Proposition~\ref{prop:gauge}) may require different horizons, and
the gap can be as large as $d$ (Proposition~\ref{prop:fitb}). Proposition~\ref{prop:sandwich} makes this
precise: realizing a system with the \emph{simpler} gain
$B_W=I$ requires a history which is at most $d$ observations longer than realizing one with a more complex
$B_W$. At test time, a memoryless encoder ($k=1$) can hence rely on action-coordinates whose gain
$B_W$ is estimated from $d$ transitions \emph{once} per episode, while an encoder for a system
with $B=I$ needs $d$ past observations in \emph{every prediction}. 
Proposition~\ref{prop:fitb} establishes this for observations that are an injective function of the offset to
the target. At training time, on the other
hand, a memoryless encoder has to satisfy more involved constraints, leading to a potentially more brittle
and inefficient training (see Section~\ref{sec:abl-history}).

\subsection{A latent world model formulation}\label{sec:latent}
\begin{figure}[ht]
    \centering
    \resizebox{\linewidth}{!}{\input{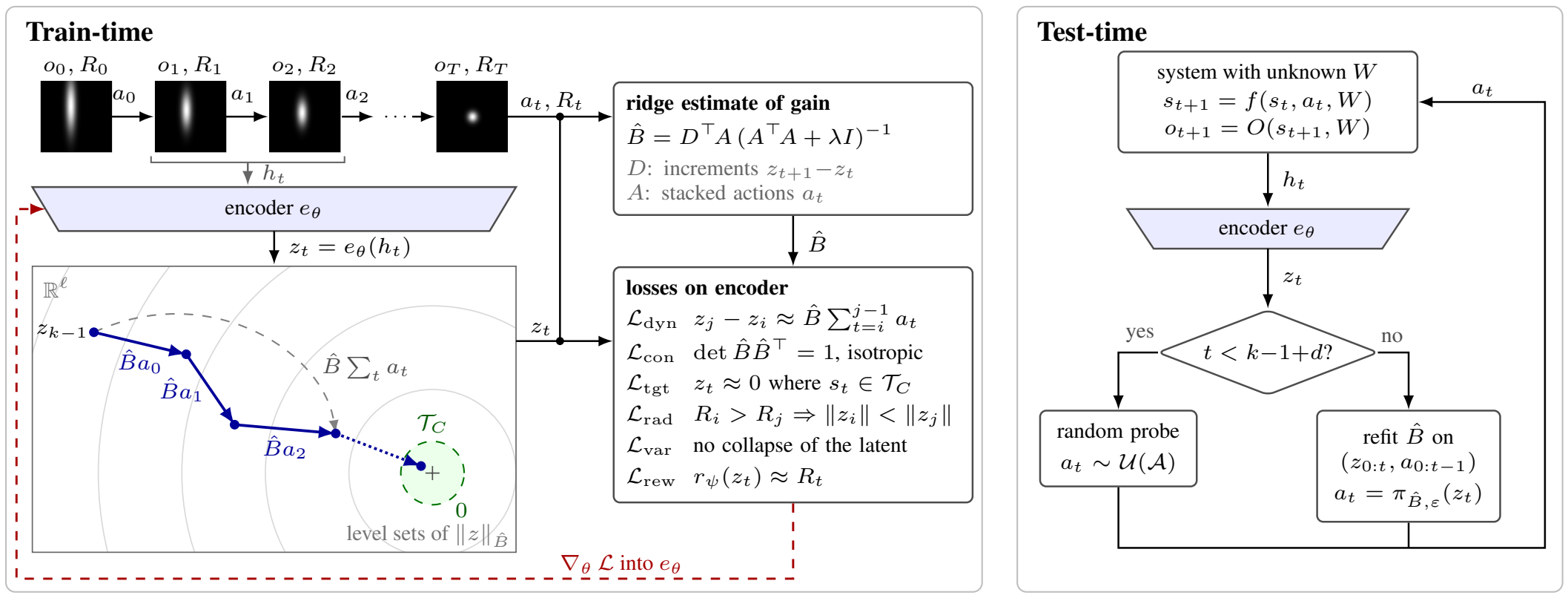}}
    \caption{AC-WM at train- and test-time with fitted gain $\hat B$.}
\end{figure}

The core idea is an action-coordinate world model, \emph{AC-WM}, that learns an action-coordinate system for all contexts
$W\in\mathcal{W}$ simultaneously: an encoder $e_\theta$ is constrained in a way so that it imitates the chart
$g_W$ of an action-coordinate system $(g_W, B_W)$. Its rank $\ell$ and the history length $k$ are
hyperparameters. The target set essentially decides $\ell$: an $R$-anchored system is full
whenever $\mathcal{M}_W$ is a singleton (Lemma~\ref{lem:singleton}), while a separating
system anchored at larger $\mathcal{M}_W$ has $\ell<d$ (Section~\ref{sec:separability}).
Let $\tau = (o_0, a_0, R_0), \ldots, (o_{T-1}, a_{T-1}, R_{T-1}), (o_T, R_{T})$ be a trajectory for a fixed
but unobserved context $W$, so that $o_t = O(s_t, W)$ and $s_{t+1} = f(s_t, a_t, W)$, and let $z_t
:= e_\theta(h_t) \in \R^{\ell}$ be the latent of the window $h_t := (o_{t-k+1}, a_{t-k+1}, \ldots,
a_{t-1}, o_t)$, defined for $k-1 \leq t \leq T$. If $e_\theta$ realizes an action-coordinate
system, there is a $B_W\in\mathbb{R}^{\ell\times d}$ with $z_{t+1} = z_t + B_W\, a_t$, and
telescoping along $\tau$ gives $z_j - z_i = B_W\cdot \textstyle\sum_{t=i}^{j-1} a_t$ for all $k-1
\leq i < j \leq T$. Although $B_W$ is context-dependent, it is not a parameter or output of our
model: at test time we estimate it from data in a rolling fashion (Section~\ref{sec:inference}),
and at train time the embedding is constrained to admit a $B_W$ for every $W\in\mathcal{W}$
through the ridge estimate
\begin{align}
    \label{eq:bhat}
    \hat B_{i,n}(\theta) &:= D_{i:n}(\theta)^\top\cdot A_{i:n} \left(A_{i:n}^\top\cdot A_{i:n} + \reg
    I\right)^{-1}\in\R^{\ell\times d},
\end{align}
with a regularization parameter $\reg>0$,
stacked actions $A_{i:n} := \left(a_i, \ldots, a_{i+n-1}\right)^{\!\top} \in \R^{n\times d}$,
and latent increments
\begin{align*}
    D_{i:n}(\theta) :=& \left(e_\theta(h_{i+1})-e_\theta(h_{i}), \ldots,
e_\theta(h_{i+n})-e_\theta(h_{i+n-1})\right)^{\!\top}\\
        =&(z_{i+1}-z_{i},\ldots,z_{i+n}-z_{i+n-1})^{\!\top} \in
\R^{n\times \ell}.
\end{align*}
Then, we get
$D_{i:n}(\theta)^\top \approx \hat B_{i,n}(\theta)\cdot A_{i:n}^\top$. 
We write $\hat B(\theta,\tau) := \hat B_{k-1,T-k+1}(\theta)$ for
the estimate of the full trajectory, and as $\hat B(\theta, \tau)$ is differentiable in $\theta$, it
back-propagates into the encoder $e_\theta$:
\begin{equation}
    \Ls_{\mathrm{dyn}}(\theta) = \frac{1}{\binom{T-k+2}{2}}\textstyle\sum_{k-1 \leq i < j \leq T}
    \big\| e_\theta(h_j) - e_\theta(h_i) - \hat B(\theta,\tau) \sum_{t=i}^{j-1} a_t \big\|^2.
\end{equation}
The term $\Ls_{\mathrm{dyn}}$ allows the trivial solution $e_\theta = 0$, for which
$D_{i:n}(\theta)=0$ and $\hat B(\theta)=0$. To avoid this collapse, we keep $\hat B(\theta)$ at
rank $\ell$ with a loss that works reliably across dimensions $\ell\times d$:
\begin{align}
    \label{eq:con}
    \Ls_{\mathrm{con}}(\theta) &= \big(\log \det(\hat B(\theta) \hat B(\theta)^\top)^{1/2}\big)^2
    + \mathrm{ReLU}\left( \frac{\|\hat B(\theta)\|_F^2}{\ell\, \det(\hat B(\theta) \hat B(\theta)^\top)^{1/\ell}} - \nu \right)
\end{align}
for a threshold $\nu \geq 1$. Both terms of $\Ls_{\mathrm{con}}$ read $\hat B$ through its $\ell$ singular values,
whose product is $\det(\hat B \hat B^\top)^{1/2}$. The first term forces that product to $1$, so
a smaller dynamics residual cannot be bought by shrinking. The second bounds the anisotropy of
$\hat B$, as the quotient is at least $1$ by the inequality of arithmetic and geometric means,
with equality exactly for equal singular values, and is scale-invariant. As the ridge term shrinks $\hat B$ to zero wherever
$A_{i:n}^\top A_{i:n}$ is near-singular, $\Ls_{\mathrm{dyn}}$ pins $\hat B$ only along the
directions the actions explore, so the training data needs sufficiently random actions. 
In full systems we can pin
$\hat B(\theta,\tau)=I\in\R^{\ell\times \ell}$ making $\Ls_{\mathrm{dyn}}$ easier, but
requiring larger $k$ (Proposition~\ref{prop:sandwich}).
The term $\Ls_{\mathrm{dyn}}$ is invariant to latent translations $z\mapsto z+v$, which reward
anchoring fixes: Definition~\ref{def:ranchored} asks $g_W^{-1}(0) = \mathcal{M}_W$, so ideally
$e_\theta(h_t)=0$ exactly when $s_t\in\mathcal{M}_W$. As the target in high-fidelity reachability tasks
often is to reach $\mathcal{T}_C\supseteq\mathcal{M}_W$, we relax this to
\begin{equation}
    \label{eq:tgt}
    \Ls_{\mathrm{tgt}}(\theta) = \textstyle\frac{1}{|\tau\cap\mathcal{T}_C|} \sum_{h_t \in \tau\cap\mathcal{T}_C}
    \| e_\theta(h_t) \|^2 .
\end{equation}
As $\Ls_{\mathrm{tgt}}$ is only defined for trajectories that visit the target set, it imposes
requirements on the data collection, too (Section~\ref{sec:experiments}). To use all collected data, we
derive a further term from the reward signal. Radiality (Definition~\ref{def:radial}) makes
$R(\cdot, W) = \rho_W(\|g_W(\cdot)\|_{B_W})$ for a strictly decreasing profile $\rho_W$, so $R_i > R_j$
forces $\|z_i\|_{B_W} < \|z_j\|_{B_W}$ within an episode, and a latent that respects this ordering
on every pair is radial for the profile the data defines. As $\rho_W$ is unknown, we constrain
the ordering alone, which is invariant to every strictly monotone reparametrization of the
reward:
\begin{align}
    \label{eq:rad}
    \Ls_{\mathrm{rad}}(\theta) &= \frac{\sum_{i \neq j} |R_i - R_j|\cdot
    \mathrm{ReLU}\Big( \sign(R_i - R_j)\big( \|e_\theta(h_i)\|^2 - \|e_\theta(h_j)\|^2 \big)
\Big)}{\sum_{i \neq j} |R_i - R_j|+\varepsilon}
\end{align}
with $\varepsilon>0$ for numerical stability.
We use $\|\cdot\|^2$ instead of $\|\cdot\|_{\hat B(\theta)}$ in $\Ls_{\mathrm{rad}}$ to preserve
differentiability and to avoid couplings with the terms relying on the gain. The anisotropy bound
of $\Ls_{\mathrm{con}}$ keeps the two norms comparable, and radial systems with $B=I$ exist
(Example~\ref{ex:radial-reward}). On flat reward landscapes $\Ls_{\mathrm{rad}}$ imposes no sharp
constraint, and an independent reward predictor $r_\psi$ with $\Ls_{\mathrm{rew}}(\theta, \psi) :=
\frac{1}{T-k+2}\sum_{t=k-1}^{T} \left(r_\psi(z_t) - R_t\right)^2$ helps. 
Finally, to prevent a
collapse of the latent onto a constant or a proper subspace of $\R^\ell$, which
Lemma~\ref{lem:forced} rules out for a chart, we add a variance and decorrelation term: with
$\sigma_{pq}$ the covariance of the coordinates $p$ and $q$ of the latents $z_t$ pooled over a
batch, $\sigma_p := \sqrt{\sigma_{pp}}$, and a floor $\sigma_{\min} > 0$,
$\Ls_{\mathrm{var}}(\theta) = \textstyle\frac{1}{\ell}\sum_{p=1}^\ell (\sigma_{\min} - \sigma_p)_+
    + \frac{1}{\ell} \sum_{p \neq q} \sigma_{pq}^2.$
All terms constrain the same encoder against one another,
$$\Ls(\theta, \psi) = \lambda_{\mathrm{dyn}} \Ls_{\mathrm{dyn}}(\theta) + \lambda_{\mathrm{con}}
\Ls_{\mathrm{con}}(\theta) + \lambda_{\mathrm{tgt}} \Ls_{\mathrm{tgt}}(\theta) +
\lambda_{\mathrm{rad}} \Ls_{\mathrm{rad}}(\theta) + \lambda_{\mathrm{var}}
\Ls_{\mathrm{var}}(\theta) + \lambda_{\mathrm{rew}} \Ls_{\mathrm{rew}}(\theta, \psi),$$
and Section~\ref{sec:tensions} discusses the tensions between them and the weights we use.

\subsection{Control and identification at test time}\label{sec:inference}

At test time the encoder stands in for the chart $g_W$ and the batch estimate $\hat B$ for the gain
$B_W$. Before suggesting actions at test time for context $W\in\mathcal{W}$, the encoder needs $k$
observations to fill its window and $d$ transitions, the algebraic minimum needed to
determine $\hat B$ with~\eqref{eq:bhat}. Thus, 
an episode opens with $n_{\mathrm{probe}}\ge k - 1 + d$ random actions and plans from then on.
Drawing those actions at random makes the estimate of $\hat B$ well-posed, since $A_{i:n}$ then has
full rank with probability $1$. Either part of the budget vanishes on its own: a memoryless encoder
needs no window, a gain pinned to $\hat B = I$ needs no identification. At every step, $\hat B$ is
refitted on the full history so far if $\hat B$ is not pinned to $I$. The action applied at latent $z_t=e_\theta(h_t)$ is
$a_t:=\pi_{\hat B,\varepsilon}(z_t)$ from~\eqref{eq:plan}, where $\pi_{\hat B,\varepsilon}$
is the closed-form policy from Corollary~\ref{cor:timeopt} read in the learned
coordinates. Recall that when $\ell<d$, $\pi_{\hat B, \varepsilon}$ serves as a closed-form heuristic
approximation rather than the exact step-optimal policy of Corollary~\ref{cor:timeopt} and
for $\mathcal{A}$ a box, the true optimal policy would require solving a low-dimensional linear
program at every step (Remark~\ref{rem:closedform}).

\section{Experiments}\label{sec:experiments}

\paragraph{Data collection} Good data for offline RL covers $\mathcal{P}\times\mathcal{A}$ and
contains trajectories solving the task~\citep{dataset-perspective}. We therefore use an
\emph{anchored} data collection: each
episode starts in $\mathcal{M}_W$, walks outward for $T$ steps with actions drawn uniformly from
$\alpha\cdot\mathcal{A}$, $0<\alpha\le 1$, and is stored in reversed order with negated actions. By
reversibility (Definition~\ref{def:reversible}), this is a random-action trajectory that ends in
$\mathcal{M}_W$. More details on collection, training, and evaluation are in Section~\ref{sec:experiment-details}. 

\begin{figure}[ht!]
    \centering
    \includegraphics[width=\textwidth]{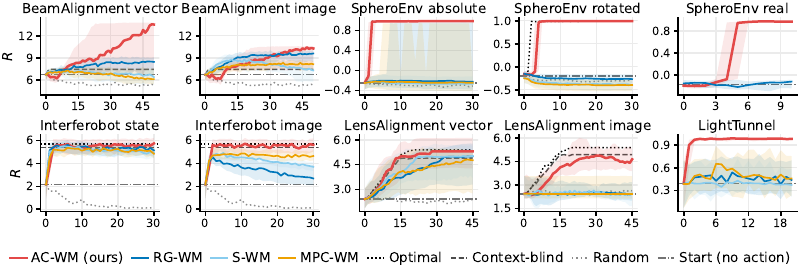}
    \caption{Reward against the evaluation step, best configuration per method
    (Section~\ref{sec:experiment-details}).}
    \label{fig:main-grid}
\end{figure}

\paragraph{Comparison against existing planner-based offline world model schemes} 
We compare AC-WM against \emph{vanilla} world model
schemes consisting of an encoder $e_\phi$, a latent dynamics $g_\phi$ and a reward head $r_\phi$
of the same architecture, trained jointly. All three maximize over $\mathcal{A}$ the model's
own one-step estimate $J(a) := r_\phi(g_\phi(e_\phi(h_t), a)) - \rho\|a\|_1$, damped by an
$\ell_1$ penalty, and differ only in how: RG-WM by projected gradient ascent, S-WM by
cross-entropy sampling, and MPC-WM by that sampler on the sum of $J$ over a sequence of length
$5$. 
We also compare against three baseline policies: \emph{Random} executes uniform actions from
$\mathcal{A}$, \emph{context-blind} drives to $s^\ast=\argmax_{s\in\mathcal{P}}\mathbb{E}_W[R(s,
W)]$, a nominal setting that maximizes the expected
reward over the context distribution without reading the context, and \emph{optimal} is the
optimal policy for each context.
Figure~\ref{fig:main-grid} shows the result: AC-WM outperforms the other world models, and on most environments it is
close to step-optimal once the probing steps are done. The exception is $\cheetah$, which needs
more steps to reach the target because the policy $\pi_{\hat B,\varepsilon}$ is not guaranteed to
be step-optimal here. Why vanilla world models fail so often, above all on the image-based tasks,
is not the encoder: on the $\bolt$ frames both models read the image through the same
encoder, and the task has only $d = 2$ actions. The reason is that a vanilla world model needs more
data before its planner starts working (Figure~\ref{fig:bolt-data-regime} in
Section~\ref{sec:experiment-details}). There, we also compare the learned embedding of AC-WM to
that of RG-WM and find that AC-WM learns a robust representation of the
ground-truth positions (Figure~\ref{fig:latent-geometry-bolt} and
Figure~\ref{fig:latent-geometry-cheetah}).
For AC-WM, an analysis of the influence of $k$ and whether the gain should be
fitted or pinned can be found in Section~\ref{sec:experiment-details} for each environment.

\begin{figure}[ht!]
    \centering
    \includegraphics[width=0.9\textwidth]{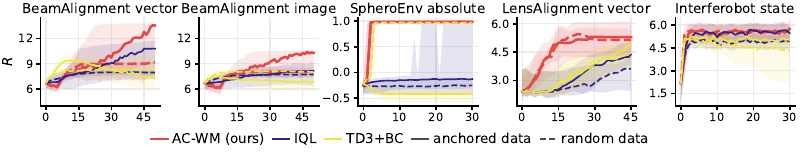}
    \caption{Reward against the evaluation step on anchored and random data.}
    \label{fig:main-offline-grid}
\end{figure}

\paragraph{Comparison against offline model-free RL}
We compare AC-WM against IQL~\citep{iql} and TD3+BC~\citep{td3bc} on anchored and random data of the
same size (Figure~\ref{fig:main-offline-grid}). Both baselines are tuned to the task, and on random
data AC-WM anchors on the $50$ states of highest reward. AC-WM ends highest on every panel on either
dataset. While also baselines may benefit from anchored data,  AC-WM is on all tasks at least as
good on anchored as on random data.

\begin{figure}[ht!]
    \begin{subfigure}[t]{\textwidth}
        \centering
        \includegraphics[width=\textwidth]{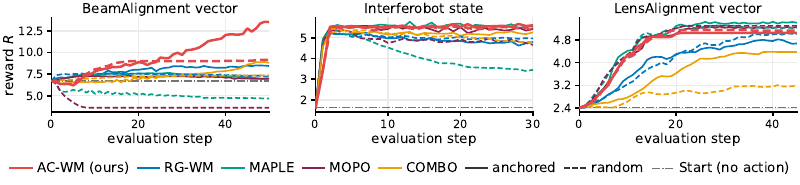}
        \caption{Trained on $n=1500$ episodes.}\label{fig:main-mb-n1500}
    \end{subfigure}
    \begin{subfigure}[t]{\textwidth}
        \centering
        \includegraphics[width=\textwidth]{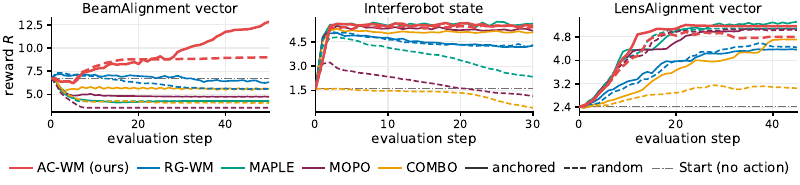}
        \caption{Trained on $n=500$ episodes.}\label{fig:main-mb-n500}
    \end{subfigure}
    \caption{Reward against the evaluation step on vector observations, for training on anchored
        (solid) and on random data (dashed). Curves are the median over the evaluation episodes of
        three seeds.}
    \label{fig:main-mb}
\end{figure}

\paragraph{Comparison against offline model-based RL on vector observations}
We compare AC-WM and RG-WM against the offline model-based methods MOPO~\citep{mopo},
COMBO~\citep{combo} and MAPLE~\citep{maple} on the vector observations of $\cheetah$,
$\interferobot$ and $\optiland$ (Figure~\ref{fig:main-mb}). All methods are trained on the same
anchored and random datasets, at two fixed sizes of $n\in\{500, 1500\}$ episodes.
MOPO, COMBO and MAPLE train for $10^5$ gradient steps with their settings searched on one seed at
the larger size. 

\begin{figure}[ht!]
    \centering
    \hfill
    \begin{subfigure}[t]{0.49\linewidth}
        \centering
        \includegraphics[width=\textwidth]{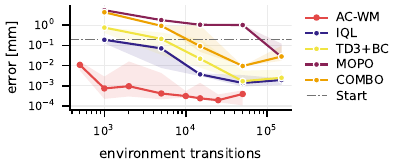}
        \subcaption{Offline comparison.}\label{fig:sota-beam}
    \end{subfigure}
    \hfill
    \begin{subfigure}[t]{0.49\textwidth}
        \centering
        \includegraphics[width=\linewidth]{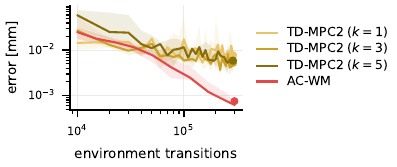}
        \subcaption{Online comparison.}\label{fig:online-beam}
    \end{subfigure}
    \hfill
    \caption{Final beam error on $\cheetah$ against the number of transitions.}
\end{figure}

\paragraph{Offline and online sample-efficiency}
We train AC-WM under varying amounts of data on $\cheetah$ with vector observations.
Offline (Figure~\ref{fig:sota-beam}, Table~\ref{tab:offline-baselines}), no dataset size lets IQL,
TD3+BC, MOPO~\citep{mopo} or COMBO~\citep{combo} reach what AC-WM has with $10^3$ transitions.
Although not primarily designed for the online regime, we let AC-WM collect its own training data
(Figure~\ref{fig:online-beam}): from $500$ random-walk episodes on, the controller collects in
rounds, a tenth of its steps random, and a fresh model is trained after every round with the
frames of highest reward as its anchors. TD-MPC2~\citep{tdmpc2}, a state-of-the-art online
model-based method, runs over the same budget with windows $k\in\{1,3,5\}$. From $10^5$ transitions
on, AC-WM lies below every TD-MPC2 curve.
However, AC-WM trained offline on $1.5\cdot 10^4$ anchored transitions ends below what it reaches
after $3\cdot 10^5$ online transitions (Figure~\ref{fig:sota-beam}).

\paragraph{Effect of anchoring on random data}

\begin{figure}[ht!]
    \centering
    \includegraphics[width=\textwidth]{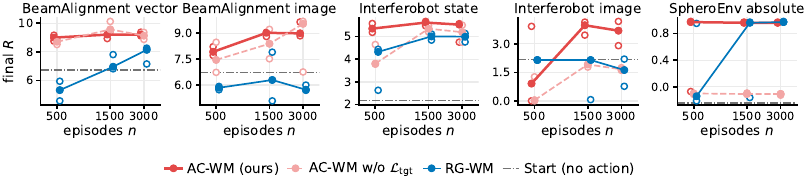}
    \caption{Final reward of the controller against the number of episodes $n$.}\label{fig:main-anchoring-reward}
\end{figure}

We compare AC-WM to another world model scheme on random data only, where $\Ls_{\mathrm{tgt}}$
provides almost no signal and the anchoring mechanism thus relies on $\Ls_{\mathrm{rad}}$. We train
AC-WM with and without $\Ls_{\mathrm{tgt}}$. When using it, we again anchor on the $50$ states of
highest reward in the dataset. These states need not lie in $\mathcal{M}_W$, so
$\Ls_{\mathrm{tgt}}$ provides an anchoring signal, but possibly a biased one.
Figure~\ref{fig:main-anchoring-reward} shows that, in principle, AC-WM can learn from datasets
collected by a random policy. Crucially, a small dataset already suffices: its performance increases
only slightly with more data, while RG-WM benefits more from additional data. In
Section~\ref{sec:abl-anchor}, we analyze in more detail how well the anchor mechanism works for
these models.

\paragraph{Ablations on assumptions and design choices} 
Section~\ref{sec:abl-theory} ablates the theoretical assumptions and design choices of
Sections~\ref{sec:acs} and~\ref{sec:learning}. AC-WM still works if the dynamics does not admit an
action-coordinate system (Section~\ref{sec:abl-nocoords}) or changes within an episode
(Section~\ref{sec:abl-violations}), and it handles non-symmetric and non-convex action spaces
(Section~\ref{sec:abl-actuators}). The closed-form controller from Equation~\eqref{eq:plan} is
comparable to the box program from Remark~\ref{rem:closedform} even where it is not optimal
(Section~\ref{sec:abl-controler}).
However, its performance relies on a good choice of $\ell$ (Section~\ref{sec:abl-ell}) and $k$
(Section~\ref{sec:abl-history}). We also analyze the contributions to the anchor mechanism
(Section~\ref{sec:abl-anchor}) and the sensitivity to sensor noise
(Section~\ref{sec:abl-noise}).

\section{Conclusion and limitations}
We present a mathematically grounded, highly efficient, and effective offline model-based RL method
for high-fidelity and high-dimensional reachability tasks.
Where the theory of our method applies, it applies in the interior, and
Section~\ref{sec:real-world} discusses violations in real environments. Our experiments cover the
reachability tasks of Section~\ref{sec:positioning}, which come with special assumptions: the
closed-form policy steers a latent to the origin, so a task whose solution is a trajectory rather
than a target set, or one that needs credit assignment over a horizon, lies outside both the
theory and the architecture. As for other offline methods, the performance relies on trajectories
that solve the task, and creating such data can be resource-intensive. We saw a particularly good
performance of our method when anchored data was used, which may be infeasible for some tasks. 
Our mathematical foundation, specifically the anchoring mechanism (Remark~\ref{rem:drift}), is
restricted to driftless and reversible kinematics. Continuous control systems governed by non-zero
autonomous drift, second-order momentum, non-holonomic velocity constraints, or mechanical
hysteresis lie outside the formulation. Extending and generalizing our ideas to these systems is an
interesting direction for future work.

\subsubsection*{Acknowledgments}

This research was funded by the German Federal Ministry of Research, Technology and Space (BMFTR)
under grant number 13FH605KX2. TW is funded by the Hightech Agenda Bavaria. We thank Martin Wenzel
and Johannes B{\"u}ttner for helpful comments on early versions of the manuscript. 

\subsubsection*{AI use statement}

The present work is the result of an iterative process in which the authors have checked,
strengthened, streamlined and steered the output of generative AI tools. We used these tools to
formulate mathematical claims, provide critical ingredients for proving mathematical claims, assist
in the writing of proofs, and to create and edit software code to run our experiments. We used them to
search for examples and counter-examples for our hypotheses, in order to sharpen our statements and
to find the right level of generality.
We take responsibility for the final content of this work, including text, claims or
artifacts produced with the aid of generative AI.

\subsection*{Ethics statement}
This paper presents work whose goal is to advance the field of Machine Learning. There are many
potential societal consequences of our work, none of which we feel must be specifically highlighted
here. Our study involves no human subjects and no personal data. All environments but two are simulators;
the exceptions are $\lighttunnel$ and $\bolt$, two physical setups whose cameras record no
persons. Every dataset is collected by us from these systems, and none contains third-party
content.

\subsection*{Reproducibility statement}

At \url{https://github.com/hs-kempten/ac_world_model}, the code to reproduce our work is
available. We fully describe the experimental details and hyperparameters to reproduce the results
for our method and baselines in the appendix.

\bibliography{ac_wm}
\bibliographystyle{iclr2027_conference}

\appendix

\section{Mathematical details for Section~\ref{sec:acs}}\label{sec:acs-appendix}

This section provides proofs and helper statements to prove the statements of Section~\ref{sec:acs}.

\subsection{Separability and anchoring}\label{sec:separability}

In this section, we study what anchoring at larger target sets $\mathcal{M}$ requires of an
action-coordinate system $(g,B)$.
An action $a \in \ker B$ moves the state like any other, but~\eqref{eq:chart} leaves $g$ where
it is, so the motion happens inside a level set of $g$. The states such actions reach from $s$
form a set that a full system shrinks to $\{s\}$ and a system of rank $\ell < d$ does not. To
anchor the chart $g$ on a target set later, we need to understand which states null actions
reach.

\begin{defn}[Separating coordinates]
    \label{def:separating}
    Let $(g,B)$ be an action-coordinate system.  
    Then 
    $\mathcal{N}_B(s) := \{f(s, a_{1:n}) : n \geq 0,\ a_{1:n} \in (\mathcal{A}\cap\ker B)^n\}$
    is the \emph{null orbit} of $s$ under $B$. The action-coordinate system 
    is \emph{separating} if 
    for all $s, s' \in \mathcal{P}$,
    $g(s) = g(s')$ implies $s' \in
    \mathcal{N}_B(s)$.
\end{defn}

A first easy consequence is that action-coordinate systems that are anchored at a single point must be full systems:

\begin{lemma}[Anchored systems at singletons are full]\label{lem:singleton}
    Let $(g,B)$ be an action-coordinate system anchored at $\mathcal{M}\subset\mathcal{P}$
    with $|\mathcal{M}|=1$. Then $(g,
    B)$ is full.
\end{lemma}
\begin{proof}
Assume that $(g, B)$ is not full, then $\dim(\ker(B))>0$.
Because $0$ is in the interior of $\mathcal{A}$ by our basic assumptions, the set $\ker(B)\cap\mathcal{A}\setminus\{0\}$ is non-empty. 
Let $a\in\ker(B)\cap\mathcal{A}\setminus\{0\}$ and write $\mathcal{M}=\{s\}$, then $g^{-1}(0)=\{s\}$. 
Moreover, $g(f(s,a)) =
g(s) + Ba = 0$ because $g(s)=0$ and $Ba=0$. Hence, $f(s,a) \in g^{-1}(0) = \{s\}$. Particularly $f(s, a)=s$
and thus $a$ stands still, which contradicts the general assumption on $f$ that only the zero action
stands still.
\end{proof}

\begin{proposition}[Anchoring]
    \label{prop:collapse}
    Let $(g,B)$ be a separating action-coordinate system of rank $\ell$ and let
    $\emptyset\subsetneq\mathcal{M}\subseteq\mathcal{P}$. Then some translate of $(g,B)$ is
    anchored at $\mathcal{M}$ if and only if $\mathcal{M} = \mathcal{N}_B(s)$ for some, and then
    every, $s \in \mathcal{M}$. In particular, if $(g,B)$ is full, such a translate exists only
    for $|\mathcal{M}|=1$.
\end{proposition}
\begin{proof}
    Write $\mathcal{M} = g^{-1}(c)$ for the translate $(g-c, B)$ and fix $s_\ast \in
    \mathcal{M}$. Let $\mathcal{M} = \mathcal{N}_B(s_\ast)$. Every chain out of $s_\ast$ with its
    actions in $\ker B$ has its sum there too, so $g$ is constant on~$\mathcal{M}$ by
    Lemma~\ref{lem:forced}, and $\mathcal{M}\subseteq g^{-1}(c)$ for $c := g(s_\ast)$; conversely
    $g(s') = c$ puts $s'$ in $\mathcal{N}_B(s_\ast) = \mathcal{M}$ by
    Definition~\ref{def:separating}. For the other direction, let $\mathcal{M} = g^{-1}(c)$. Every
    $s'\in\mathcal{M}$ has $g(s') = g(s_\ast)$ and hence lies in $\mathcal{N}_B(s_\ast)$ by
    separation, while $\mathcal{N}_B(s_\ast) \subseteq g^{-1}(c)$ by Lemma~\ref{lem:forced}. The
    choice of $s_\ast$ is immaterial because $\mathcal{N}_B$ is constant along its own orbits.
    For the last statement, a full $(g,B)$ has $\ker B = \{0\}$, which makes
    $\mathcal{N}_B(s) = \{s\}$ and collapses $\mathcal{M}$ to that one point.
\end{proof}

\begin{example}[Separation is strictly weaker than reversibility]\label{ex:separation-not-reversible}
    Let $\mathcal{P} = \R^2$, $\mathcal{A}=[-1,1]^2$ and
    $$f(s,a) = \left(s_1 + a_1,\ (1+a_1^2)\,s_2 + a_2\right) ,$$
    a carriage on the first axis that stretches the second one by however far it travels in a step.
    Then $J \equiv I$, so $f$ is fully actuated, and $(g, B)$ with $g(s) := s_1$ and $B := (1\ \ 0)$
    is a separating system of rank $1$: its level sets are the vertical lines, which the null actions
    $(0,a_2)$ already sweep out. But $f$ is not reversible, since at $s=(0,1)$ and
    $a = b = (\tfrac12, 0)$ the
    second coordinate of $f(f(s,a),b)$ is $\tfrac{25}{16}$ while that of $f(s,a+b)$ is $2$.
\end{example}

Checking Definition~\ref{def:separating} directly asks for the null orbits of $B$.
Reversibility avoids that and makes every action-coordinate system of the dynamics
separating at once.

A full system separates exactly when $g$ is injective, since $\ker B = \{0\}$ makes
$\mathcal{N}_B(s) = \{s\}$. Reversibility is sufficient for separation, but strictly stronger
(Example~\ref{ex:separation-not-reversible}), as the next statement shows:

\begin{proposition}[Reversibility implies separation]\label{prop:separating}
    Every action-coordinate system of a reversible dynamics is separating.
\end{proposition}
\begin{proof}
    Let $f$ be reversible and write $\phi_a := f(\cdot,a)$ for $a\in\mathcal{A}$. Reversibility at
    $b=-a$, which is admissible because $\mathcal{A}$ is symmetric, gives
    $\phi_{-a}\circ\phi_a =
    \phi_0 = \operatorname{id}$ in both orders, so each $\phi_a$ is a bijection with inverse
    $\phi_{-a}$, and $\phi_b\circ\phi_a = \phi_{a+b} = \phi_a\circ\phi_b$ whenever
    $a,b,a+b\in\mathcal{A}$.
    We first show that an action sequence summing to zero returns every state to itself. Let
    $\sum_{i=1}^n a_i = 0$. Because $0$ is interior to $\mathcal{A}$, there is an $N$ for which
    every sum of at most $n$ of the vectors $a_1/N,\ldots,a_n/N$ lies in $\mathcal{A}$. Convexity
    puts $ka_i/N$ in $\mathcal{A}$ for every $k\le N$, so reversibility applied $N-1$ times
    gives $\phi_{a_i} = \phi_{a_i/N}^{\,N}$ and hence
    $$\phi_{a_n}\circ\cdots\circ\phi_{a_1} = \phi_{a_n/N}^{\,N}\circ\cdots\circ\phi_{a_1/N}^{\,N} .$$
    The $nN$ factors on the right commute pairwise by the choice of $N$, so they may be regrouped
    into $N$ copies of $\phi_{a_n/N}\circ\cdots\circ\phi_{a_1/N}$, and each of those merges
    by reversibility, its partial sums lying in $\mathcal{A}$ for the same reason, into
    $\phi_{(\sum_i a_i)/N} = \phi_0$. The composition is therefore the identity.

    Now let $g(s) = g(s')$. Lemma~\ref{lem:fiber} gives an $a_{1:n}$ with $f(s,a_{1:n}) = s'$ and
    $\sum_i a_i \in \ker B$. Since $0$ is interior to $\mathcal{A}$ and $\ker B$ is a subspace,
    there is an $N$ for which $w := \frac{1}{N}\sum_i a_i$ lies in $\mathcal{A}\cap\ker B$. The
    chain $a_{1:n}$ and the $N$ copies of $w$ have the same sum, so concatenating the first with the
    reverse of the second yields a chain summing to zero, which is the identity by the previous
    paragraph. Inverting its $N$ trailing factors gives $\phi_{a_n}\circ\cdots\circ\phi_{a_1} =
    \phi_w^{\,N}$, hence $s' = \phi_w^{\,N}(s) \in \mathcal{N}_B(s)$, which is separation.
\end{proof}

\subsection{Proofs}

This section provides proofs of the statements of Section~\ref{sec:acs}.
Note that if $\mathcal{A}$ is convex, then $\left\{\textstyle\sum_{i=1}^n a_i \ :\
a_{1:n}\in\mathcal{A}^n\right\} = n\mathcal{A}$. This identity is used throughout this section.

\paragraph{Proofs of properties of action-coordinate systems}

\begin{lemma}\label{lem:fiber}
    Let $(g,B)$ be an action-coordinate system and let $s, s' \in \mathcal{P}$. Then $g(s) = g(s')$
    if and only if $f(s, a_{1:n}) = s'$ for some $a_{1:n}\in\mathcal{A}^n$ with $\sum_{i=1}^n a_i
    \in \ker B$.
\end{lemma}
\begin{proof}
    If such an $a_{1:n}$ exists, Lemma~\ref{lem:forced} gives $g(s') = g(s) + B\sum_i a_i = g(s)$.
    Conversely, reachability provides an $a_{1:n}$ with $f(s,a_{1:n}) = s'$, and
    Lemma~\ref{lem:forced} turns $g(s) = g(s')$ into $B\sum_i a_i = 0$.
\end{proof}

\begin{lemma}
    \label{lem:forced}
    Let $(g,B)$ be an action-coordinate system. Then $g(f(s,a_{1:n})) = g(s) + B\sum_{i=1}^n a_i$
    for every $s\in\mathcal{P}$ and every $a_{1:n}\in\mathcal{A}^n$, and $g(\mathcal{P}) = \R^\ell$.
\end{lemma}
\begin{proof}
    The identity is~\eqref{eq:chart} applied $n$ times. For the image, fix $s\in\mathcal{P}$. Every
    $a_{1:n}\in\mathcal{A}^n$ has $f(s, a_{1:n})\in\mathcal{P}$, so the identity and convexity of
    $\mathcal{A}$ put $g(s) + n\,B\cdot\mathcal{A}$ inside $g(\mathcal{P})$ for every $n$. As $0$ is
    interior to $\mathcal{A}$ and $B$ has rank $\ell$, the set $B\cdot\mathcal{A}$ contains a ball
    around $0$, and the union of $g(s) + n\,B\cdot\mathcal{A}$ over $n$ is all of $\R^\ell$.
\end{proof}

\begin{proposition}\label{prop:gauge}
    Let $(g,B)$ and $(g',B')$ be action-coordinate systems of rank $\ell$ and $\ell'$. Then $\ker B
    \subseteq \ker B'$ if and only if there are $L \in \R^{\ell'\times\ell}$ and $v\in\R^{\ell'}$
    with $g' = Lg + v$ and $B' = LB$. Conversely, $(Lg + v, LB)$ is an
    action-coordinate system of rank $\ell'$ for all $L\in\R^{\ell'\times\ell}$ of rank $\ell'$
    and all $v \in \R^{\ell'}$.
\end{proposition}
\begin{proof}
    Let $\ker B \subseteq \ker B'$ and let $B^{+}$ be the pseudoinverse of $B$. Then $B^{+}B$ is
    the orthogonal projection onto $(\ker B)^\perp$, on which $B'$ and $B'B^{+}B$ agree, while both
    vanish on $\ker B$, so $L := B'B^{+}$ satisfies $LB = B'$ and is the only such matrix because
    $B$ is surjective. Fix $s_0\in\mathcal{P}$ and put $v := g'(s_0) - Lg(s_0)$. For
    $s\in\mathcal{P}$, reachability gives an $a_{1:n}$ with $f(s_0,a_{1:n}) = s$, and
    Lemma~\ref{lem:forced} applied to both systems gives $g(s) = g(s_0) + B\sum_i a_i$ and $g'(s)
    = g'(s_0) + B'\sum_i a_i = g'(s_0) + LB\sum_i a_i$, hence $g' = Lg + v$. The other direction follows from
    $\ker B \subseteq \ker LB$, and the converse is immediate from~\eqref{eq:chart}.
\end{proof}

\begin{proposition}\label{prop:dchart}
    Let $f$ be fully actuated and let $(g,B)$ be an action-coordinate system of rank $\ell$. Then
    $g$ is smooth with $Dg(s)= B\cdot J^{-1}(s)$ for every $s\in\mathcal{P}$.
\end{proposition}
\begin{proof}
    Fix $s\in\mathcal{P}$. The map $a\mapsto f(s,a)$ is smooth on $\mathcal{A}$, sends $0$ to~$s$,
    and has derivative $J(s)$ there, which is invertible under full actuation. Since $0$ lies in
    the interior of $\mathcal{A}$, the inverse function theorem restricts it to a diffeomorphism
    from an open $V\subseteq\mathcal{A}$ containing $0$ onto an open neighborhood of~$s$.
    On that neighborhood~\eqref{eq:chart} reads $g = g(s) + B\,f(s,\cdot)^{-1}$, so $g$ is
    smooth at $s$, and differentiating $g(f(s,a)) = g(s) + Ba$ at $a=0$ gives $Dg(s)J(s) = B$.
    As $B$ has rank $\ell$ and $J(s)$ is invertible, $Dg(s) = BJ^{-1}(s)$ has rank $\ell$.
\end{proof}

\begin{proof}[Proof of Theorem~\ref{thm:reversible}]
    Let $f$ be reversible and fully actuated and write $\phi_a := f(\cdot,a)$ for
    $a\in\mathcal{A}$, so that
    Proposition~\ref{prop:reversibility} makes it flow-generated. Smoothness of $J$ makes the
    solution of~\eqref{eq:ode} and~\eqref{eq:init} unique, and $\phi_{(t+h)a} =
    \phi_{ha}\circ\phi_{ta}$ makes $t\mapsto\phi_{ta}(s)$ solve both, so $\phi_{ta}$ is the
    time-$t$ flow of $J(\cdot)a$. Reversibility gives $\phi_b\circ\phi_a = \phi_{a+b} =
    \phi_a\circ\phi_b$ whenever $a,b,a+b\in\mathcal{A}$, so two of these flows commute, and flows
    of smooth vector fields commute if and only if their Lie bracket
    vanishes~\citep[Chapter~9]{lee_smooth_manifolds}, so $[J(\cdot)a,J(\cdot)b] = 0$ for all
    $a,b\in\mathcal{A}$. As $0$ is interior to $\mathcal{A}$, bilinearity turns this
    into~\eqref{eq:commute}, and Proposition~\ref{prop:existence} provides a full
    action-coordinate system.

    For the converse, let $(g,B)$ be a full action-coordinate system,
    so that $B\in\R^{d\times d}$ is invertible and, by Proposition~\ref{prop:dchart}, $g$ is smooth
    with $Dg(s) = BJ^{-1}(s)$ invertible for every $s\in\mathcal{P}$. Write $D_sf$ and $D_af$ for
    the derivatives of $f$ in its first and in its second argument. The remaining argument
    reads~\eqref{eq:chart} twice: differentiated in $a$ it makes $t\mapsto f(s,ta)$ follow the
    field $J(\cdot)a$, differentiated in $s$ it makes $f$ carry that field along, and together the
    two turn $t\mapsto f(f(s,ta),tb)$ into a solution of the same initial value problem as
    $t\mapsto f(s,t(a+b))$. Both derivatives are taken in the interior of $\mathcal{A}$ and extend
    to its boundary by continuity, which suffices below, since convexity of $\mathcal{A}$ puts $ta$
    in that interior for every $a\in\mathcal{A}$ and every $t\in[0,1)$.

    Differentiating~\eqref{eq:chart} with respect to $a$ gives $Dg(f(s,a))\,D_af(s,a) = B$ and
    hence
    \begin{equation}
        \label{eq:daf}
        D_af(s,a) = Dg(f(s,a))^{-1}B = J(f(s,a)) ,
    \end{equation}
    where the second equality is $Dg = BJ^{-1}$ at $f(s,a)$. Differentiating~\eqref{eq:chart} with
    respect to $s$ gives $Dg(f(s,a))\,D_sf(s,a) = Dg(s)$ and hence
    \begin{equation}
        \label{eq:dsf}
        D_sf(s,a)\,J(s)b = J(f(s,a))\,b \qquad\text{for all } b\in\R^d ,
    \end{equation}
    because both sides have the image $Bb$ under the invertible $Dg(f(s,a))$, by $Dg(s)J(s) = B$ on
    the left and by $Dg(f(s,a))J(f(s,a)) = B$ on the right.

    Let now $s\in\mathcal{P}$ and let $a,b\in\mathcal{A}$ with $a+b\in\mathcal{A}$. The curves
    $\sigma(t) := f(s,t(a+b))$, $q(t) := f(s,ta)$ and $\Psi(t) := f(q(t),tb)$ are defined on $[0,1]$
    because $\mathcal{A}$ is convex with $0\in\mathcal{A}$, and $\sigma(0) = \Psi(0) = s$.
    By~\eqref{eq:daf}, $\dot\sigma(t) = D_af(s,t(a+b))(a+b) = J(\sigma(t))(a+b)$ and
    $\dot q(t) = J(q(t))a$, so that $f$ is flow-generated in the sense of Definition~\ref{def:flow}.
    The chain rule, \eqref{eq:dsf} at the position $q(t)$ and~\eqref{eq:daf} then give
    $$\dot\Psi(t) = D_sf(q(t),tb)\,\dot q(t) + D_af(q(t),tb)\,b = J(\Psi(t))\,a + J(\Psi(t))\,b =
    J(\Psi(t))(a+b) .$$
    The field $J(\cdot)(a+b)$ is smooth, so $\sigma$ and $\Psi$ solve the same initial value
    problem and agree on $[0,1)$, and at $t=1$ by continuity. This is $f(f(s,a),b) = f(s,a+b)$,
    which is reversibility.
\end{proof}

\paragraph{Proofs of step-optimality statements}

\begin{proof}[Proof of Theorem~\ref{thm:optpolicy}]
    First, let
$$N(s, W)=\min\{n \ge 0 : \exists\, a_{1:n} \in \mathcal{A}^n \text{ with } f(s, a_{1:n}) \in
    \mathcal{M}_W\}$$
    be the minimal number of steps
    needed to reach the target $\mathcal{M}_W$ from $s\in\mathcal{P}$.
    As $N(s,W)$ is a minimum over \emph{all} action sequences, it is the optimal number of steps.
    Write $g := g_W$, $B := B_W$ and $z := g(s)$, and note that the minimum defining
    $\pi^\ast_B$ is attained because $\mathcal{A}$ is compact and $a \mapsto \|z + Ba\|_B$ is
    continuous.
    We first compute $N(s,W)$. Lemma~\ref{lem:forced} gives $g(f(s,a_{1:n})) = z + B\sum_i a_i$,
    whose cumulative actions run over $n\mathcal{A}$ as $\mathcal{A}$ is convex, so the latents
    reachable in $n$ steps are exactly $z + n\,B\cdot\mathcal{A}$. As $\mathcal{M}_W = g^{-1}(0)$ by
    Definition~\ref{def:ranchored}, a chain of length $n$ steers $s$ into $\mathcal{M}_W$ if and only
    if $0 \in z + n\,B\cdot\mathcal{A}$, which by symmetry of $B\cdot\mathcal{A}$ and homogeneity of
    $\|\cdot\|_B$ holds if and only if $\|z\|_B \le n$. Hence $N(s,W) = \lceil\|z\|_B\rceil$.
    We next show that one step of $\pi^\ast_B$ reduces the norm by one,
    \begin{equation}
        \label{eq:greedystep}
        \min_{a \in \mathcal{A}} \|z + Ba\|_B = \max\{0, \|z\|_B - 1\} .
    \end{equation}
    By definition of the gauge, $B\cdot\mathcal{A}$ is the closed unit ball of $\|\cdot\|_B$, so
    $Ba$ ranges over $\{u : \|u\|_B \le 1\}$ as $a$ ranges over $\mathcal{A}$. The triangle
    inequality gives $\|z + u\|_B \ge \|z\|_B - 1$ for every such $u$, and the value is attained by
    $u = -z/\|z\|_B$ when $\|z\|_B \ge 1$ and by $u = -z$ otherwise, which also settles the
    case $\|z\|_B < 1$.
    Writing $z_k$ for the latent after $k$ steps of $\pi^\ast_B$ from $z_0 := z$,
    repeated use of~\eqref{eq:greedystep} gives $\|z_k\|_B = \max\{0, \|z\|_B - k\}$, so
    $z_k = 0$ for $k = \lceil\|z\|_B\rceil$. The policy therefore reaches $g^{-1}(0) =
    \mathcal{M}_W$ in $N(s,W)$ steps, and by the first paragraph no action sequence reaches it
    sooner.
\end{proof}

\begin{lemma}\label{lem:minaction}
    Let $B\in\R^{\ell\times d}$ be of rank $\ell$ and $z\in\R^\ell$, then
 $\|z\|_B = \min\{\|a\|_I : a \in \R^d,\ Ba = z\}$.
\end{lemma}
\begin{proof}
    The set $\{a \in \R^d : Ba = z\}$ is a non-empty closed affine subspace because $B$ has rank
    $\ell$, and the sublevel sets of the norm $\|\cdot\|_I$ are compact, so the infimum $m$ of
    $\|\cdot\|_I$ over that set is attained and the right hand side of the equation of the statement is a
    minimum.
    First, let $t > 0$ with $z \in t\,B\cdot\mathcal{A}$, so that $z = t\,Ba$ for an
    $a \in \mathcal{A}$. Then $ta$ solves $B(ta) = z$ and has $\|ta\|_I = t\|a\|_I \le t$, since
    $\mathcal{A}$ is the closed unit ball of $\|\cdot\|_I$. Taking the infimum over all such $t$
    gives $m \le \|z\|_B$.
    Second, let $a \in \R^d$ with $Ba = z$ and put $t := \|a\|_I$. For $t > 0$, the same unit ball
    gives $a/t \in \mathcal{A}$, hence $z = t\,B(a/t) \in t\,B\cdot\mathcal{A}$ and
    $\|z\|_B \le t$. For $t = 0$, the action is $a = 0$ and so is $z$. Taking the minimum over all
    such $a$ gives $\|z\|_B \le m$.
\end{proof}

\begin{proof}[Proof of Corollary~\ref{cor:timeopt}]
    Write $B := B_W$. It suffices to show that $\pi_{B,0}(z)$ attains the minimum
    defining $\pi^\ast_B(z)$ for every latent $z$, since Theorem~\ref{thm:optpolicy} then applies
    to it. The minimizer need not be unique, because $B\cdot\mathcal{A}$ is a polytope whenever
    $\mathcal{A}$ is one and $\|\cdot\|_B$ is then not strictly convex.
    A full system has $B$ invertible, so $\pi_{B,0}(z) = \scale_{\mathcal{A}}(-B^{-1}z)$ and
    $-B^{-1}z$ is the only solution of $Ba = -z$, which by Lemma~\ref{lem:minaction} and the
    symmetry of $\|\cdot\|_B$ gives $\|{-B^{-1}z}\|_I = \|{-z}\|_B = \|z\|_B$.
    The scaling therefore divides $-B^{-1}z$ by $\max\{1,\|z\|_B\}$, and the latent it reaches is
    $$z + B\,\pi_{B,0}(z) = z - \frac{z}{\max\{1,\|z\|_B\}} = z\Big(1 -
    \frac{1}{\max\{1,\|z\|_B\}}\Big) ,$$
    whose norm is $\|z\|_B - 1$ for $\|z\|_B \ge 1$ and $0$ otherwise, which
    is~\eqref{eq:greedystep}.
\end{proof}

\begin{lemma}\label{lem:radial-anchored}
    Every action-coordinate system where $R$ is radial is $R$-anchored. 
\end{lemma}
\begin{proof}
    Recall that we assume $\mathcal{P}$ to be open and thus $g$ is surjective onto $\R^\ell$ by
    Lemma~\ref{lem:forced}. 
    Let $(g, B)$ be an action-coordinate system for $W$ in which $R$ is radial with profile
    $\rho_W$. 
    Particularly, there is an $s_0 \in \mathcal{P}$ with
    $g(s_0) = 0$, and every $s \in \mathcal{P}$ has $\|g(s)\|_B \ge 0 = \|g(s_0)\|_B$. The profile
    is strictly decreasing, so $R(s_0, W) = \rho_W(0)$ is the maximum of
    $R(\cdot, W) = \rho_W(\|g(\cdot)\|_B)$, and an $s$ attains it if and only if
    $\|g(s)\|_B = 0$, which for a norm is $g(s) = 0$. Hence
    $\mathcal{M}_W = g^{-1}(\{0\})$ and it is non-empty.
\end{proof}

\begin{proof}[Proof of Corollary~\ref{cor:tolerance}]
    Fix a threshold $C \le \rho_W(0)$ and $s \in \mathcal{P}$, write $z := g(s)$, and let
    $$N_C(s, W) := \min\{n \ge 0 : \exists\, a_{1:n} \in \mathcal{A}^n \text{ with } f(s, a_{1:n})
    \in \mathcal{T}_C\}$$
    be the minimal number of steps from $s$ into $\mathcal{T}_C$. As it is a minimum over
    \emph{all} action sequences, it is the optimal number of steps, and we show that
    \begin{equation}
        \label{eq:tolerance}
        N_C(s, W) = \big\lceil\max\{0, \|z\|_B - r\}\big\rceil
    \end{equation}
    and that $\pi^\ast_B$ attains it.
    As in the proof of Theorem~\ref{thm:optpolicy}, Lemma~\ref{lem:forced} and convexity of
    $\mathcal{A}$ make the latents reachable from $z$ in $n$ steps exactly
    $z + n\,B\cdot\mathcal{A} = \{y \in \R^\ell : \|y - z\|_B \le n\}$, so $n$ steps steer $s$ into
    $\mathcal{T}_C$ if and only if $\|z + u\|_B \le r$ for some $u$ with $\|u\|_B \le n$. Such a
    $u$ exists if and only if $\|z\|_B \le n + r$: the triangle inequality gives one direction, and
    $u := -z$ for
    $\|z\|_B \le n$, respectively $u := -n\,z/\|z\|_B$ otherwise, the other. As the number of steps
    is a non-negative integer, this is~\eqref{eq:tolerance}.
    Writing $z_k$ for the latent after $k$ steps of $\pi^\ast_B$ from $z_0 := z$, repeated use
    of~\eqref{eq:greedystep}, which every selection of $\pi^\ast_B$ attains, gives
    $\|z_k\|_B = \max\{0, \|z\|_B - k\}$. This first drops to $r$ at $k = N_C(s, W)$, where
    $\pi^\ast_B$ therefore reaches $\mathcal{T}_C$, and by the first part no action sequence
    reaches it sooner.
\end{proof}

\subsection{Remarks}

\begin{remark}[$\pi_{B,0}$ not optimal if $B$ not full]\label{rem:attain}
    Clearly, the policy $\pi_{B,\varepsilon}$ exists even if $B$ is not full, but it is not
    guaranteed to be step-optimal in that case.
    Consider $B=(1\ \ 3)$ and $\mathcal{A} = [-1,1]^2$.
    At the latent $z=4$, the action $a=(-1,-1)$ reaches the target $0$ in precisely one step.
    On the other hand, $\pi_{B,0}$
    applies $\scale_{\mathcal{A}}(-0.4,-1.2)$ which costs two steps due to the rescaling to the box
    $\mathcal{A}$.
    The difference comes from the fact that $\pi_{B,0}$ takes the Euclidean-smallest solution of
    $Ba=-z$ and scales it to $\mathcal{A}$, which is not necessarily the $\|\cdot\|_I$-smallest
    solution. For a full system, the solution set is the single point $-B^{-1}z$, on which
    every norm agrees.
\end{remark}

\begin{remark}[Closed-forms of $\pi^\ast_B$]\label{rem:closedform}
    If $B$ is invertible, then $\pi^\ast_B$ admits the closed-form $\pi_{B,0}$ of
    Corollary~\ref{cor:timeopt}. If $B$ is not invertible, no closed-form expression is guaranteed a
    priori. This is because an optimal action is a $\|\cdot\|_I$-smallest solution of $Ba = -z$
    rescaled to $\mathcal{A}$: that solution has norm $\|z\|_B$ by Lemma~\ref{lem:minaction}, so the
    rescaled action lies in $\mathcal{A}$ and attains~\eqref{eq:greedystep}. The solutions of
    $Ba = -z$ form an affine subspace of dimension $d-\ell$, and which of its points is
    $\|\cdot\|_I$-smallest is decided by~$\mathcal{A}$.
    For an ellipsoid
    $\mathcal{A} = \{a \in \R^d : a^\top Q a \le 1\}$ with $Q$ positive definite, we have
    $\|a\|_I = \sqrt{a^\top Q a}$ and Lagrange multipliers give the $Q$-weighted pseudoinverse
    $$\pi^\ast_B(z) = \scale_{\mathcal{A}}\left(-Q^{-1}B^\top\big(BQ^{-1}B^\top\big)^{-1}z
        \right) ,$$
    which for $Q = I$ is $\pi_{B,0}$, so a Euclidean ball of actions makes the pseudoinverse policy
    step-optimal at every rank. For the box $\mathcal{A} = [-1,1]^d$, we have
    $\|a\|_I = \|a\|_\infty$ and computing $\pi^\ast_B$ 
    essentially requires computing a solution of the linear program
    $\min_{a \in \R^d,\ t \in \R}\{t : Ba = -z,\ -t\mathbf{1} \le a \le t\mathbf{1}\}$. For
    $\ell \ge 2$ the program has no closed-form solution in general.
\end{remark}

\begin{remark}[Mismatched termination sets]\label{rem:tolerance-numbers}
    Radiality in $\|\cdot\|_B$ is what makes $\mathcal{T}_C$ a ball of the norm that counts steps.
    A reward radial in another norm gives a termination set of a different shape, and only a
    bracket survives: if
    $r_-\,B\cdot\mathcal{A} \subseteq g(\mathcal{T}_C) \subseteq r_+\,B\cdot\mathcal{A}$, the same
    two steps of the proof give
    $$\big\lceil\max\{0, \|z\|_B - r_+\}\big\rceil \;\le\; N_C(s, W) \;\le\;
    \big\lceil\max\{0, \|z\|_B - r_-\}\big\rceil ,$$
    whose upper bound $\pi^\ast_B$ again attains, so it spends at most $\lceil r_+ - r_-\rceil$
    steps over the optimum. A Euclidean profile against $B\cdot\mathcal{A} = [-1,1]^\ell$ is the
    canonical mismatch, where $r_+/r_- = \sqrt\ell$. 
\end{remark}

\begin{remark}[Dynamics with drift]\label{rem:drift}
    Let $f(s,a) := f'(s,a) + b$ for a driftless $f'$ and a fixed $b\in\R^m\setminus\{0\}$, the model
    of a system that keeps moving when no command is sent, such as an axis under a gravity load.
    Since $0$ lies in the interior of $\mathcal{A}$, putting $a=0$ in~\eqref{eq:chart} gives
    $$g(s + b) = g(f(s,0)) = g(s) \qquad \text{for all } s\in\mathcal{P} ,$$
    so a chart of $f$ is blind along the drift and constant on the orbit $s + n\,b$, $n\geq 0$,
    which the zero action walks.
    This does not forbid a chart, it forces the drift into the kernel of the gain. On
    $\mathcal{P}=\R^d$ with the canonical $f'(s,a) = s + Wa$ of Example~\ref{ex:canonical} for an
    invertible $W\in\R^{d\times d}$, that periodicity turns~\eqref{eq:chart} into
    $g(s + Wa) = g(s) + B\cdot a$, so $(g,B)$ is an action-coordinate system for $f'$ as well and
    Proposition~\ref{prop:gauge} gives $g = BW^{-1}(\cdot - s_0) + v$ for some $s_0\in\mathcal{P}$
    and $v\in\R^\ell$. The condition then reads $W^{-1}b\in\ker B$, which lower ranks satisfy: for
    $W = I$ and $b = (0,1)^\top$ on $\R^2$, the pair $g(s) := s_1$ and $B := (1\ \ 0)$ is a
    rank-$1$ action-coordinate system of a drifted dynamics.
    What a drift does rule out is a full system, where $\ker B = \{0\}$ forces $b = 0$, and, for any
    drifted $f$, an anchored one: $g^{-1}(0)$ is invariant under $s\mapsto s+b$ and hence unbounded
    as soon as it is non-empty, so it is never a bounded target set $\mathcal{M}_W$
    (Definition~\ref{def:ranchored}). A drifted dynamics therefore has charts only where they are
    useless for control, with $\pi^\ast_B$ holding the latent at $0$ while the position leaves along
    $b$ at every step. The environments of Section~\ref{sec:environments} are all driftless: with
    the zero action sent, every one of them stays where it is.
\end{remark}

\subsection{Examples}

\begin{example}[Undistorted movements]\label{ex:canonical}
    Let $f(s,a) = s + Wa$ be the canonical example of Section~\ref{sec:positioning}, with an
    invertible $W\in\R^{d\times d}$, and let $s_0 \in \mathcal{P}$. Then $(g,B)$ with
    $g(s) := s - s_0 , \qquad B := W$
    is a full action-coordinate system, since
    $g(f(s,a)) = s + Wa - s_0 = g(s) + B\cdot a$
    for all $s$ and $a$. Composing it with a $C\in\R^{\ell\times d}$ of rank $\ell$ gives the
    rank-$\ell$ system $(C(\cdot - s_0), CW)$, which reads $\ell$ linear combinations of the
    position and ignores the rest.
\end{example}

\begin{example}[Multiplicative movements]\label{ex:multiplicative}
    Let $\mathcal{P} = (0,\infty)$, let $f(s,a) = s\,e^{a}$ and let $s_0 > 0$. The pair
    $(g, B)$ with
    $g(s) := \log\frac{s}{s_0}$ and $B := 1$
    is a full action-coordinate system, since
    $g(f(s,a)) = \log\frac{s\cdot e^{a}}{s_0} = g(s) + B\cdot a$
    for all $s$ and $a$.
\end{example}

\begin{example}[$L_f=0$ with non-linear $f$]\label{ex:ramp}
    Let $\mathcal{P} = \R^2$, let $h\colon\R\to\R$ be smooth and let
    $$f(s,a) = \left(s_1+a_1,\ s_2 + a_2 + h(s_1+a_1) - h(s_1)\right) .$$
    This can be interpreted as a carriage that carries a tool, where the carriage travels along the
    first axis with state $s_1$ controlled by $a_1$ and the tool has height $s_2$ along the second
    axis that is raised by $a_2$ relative to
    the carriage. Now, the
    carriage rides a ramp described by $h$, so advancing it by $a_1$ lifts the
    tool by $h(s_1+a_1) - h(s_1)$ in addition to what $a_2$ contributes. For a base
    point $s_0 = (p,q)$, the pair $(g,B)$ with
    $$g(s) := \left(s_1 ,\ s_2 - h(s_1) + h(p)\right)-s_0$$
    and $B=I$ is a full action-coordinate system, since the two copies of $h(s_1+a_1)$ cancel in
    $g(f(s,a)) = g(s) + a$. It is easy to see that $g$ is injective and hence $L_f = 0$ by Corollary~\ref{prop:lpe}.
    However, for $h(t) = t^2/2$ the dynamics is
    $f(s,a) = \left(s_1+a_1,\ s_2+a_2+s_1a_1+\tfrac{a_1^2}{2}\right)$
    which is affine in neither $s$ nor $a$.
\end{example}

\begin{example}[A one-dimensional target $\mathcal{M}_W$]\label{ex:ramp-anchored}
    Reconsider the dynamics from Example~\ref{ex:ramp} and assume the reward penalizes the
    deviation of the tool's height above the ramp from a desired clearance $c>0$. Specifically, 
    $R(s_1, s_2) := -(s_2-h(s_1)-c)^2$. The set of maximizers of $R$ is
    $$\mathcal{M} := \{(s_1, s_2) \in \R^2 : s_2 = h(s_1) + c\} ,$$
    which is a connected $1$-manifold, and $(g,B)$ with
    $g(s) := s_2 - h(s_1) - c$ and $B := (0\ \ 1)$
    is an action-coordinate system of rank $\ell = 1$ anchored at $\mathcal{M}$. It is separating, because
    $\ker B = \R\times\{0\}$ and the carriage actions $f(s,(t,0)) = (s_1+t,\ s_2 + h(s_1+t) -
    h(s_1))$ already sweep out the preimage through $s$. They move the state at every step, as the standing
    assumptions require, and they move it along $\mathcal{M}$, which is therefore the whole
    $\ker B$-orbit of each of its points and anchored in the sense of
    Proposition~\ref{prop:collapse}. Figure~\ref{fig:ramp-reward} shows the reward in both
    coordinate systems.
\end{example}

\begin{example}[Radial reward]\label{ex:radial-reward}
    Consider a $d$-dimensional version of $f$ from Example~\ref{ex:multiplicative}, that is:
    $\mathcal{P} = (0,\infty)^d$ and $f(s,a) = (s_1e^{a_1}, \ldots, s_de^{a_d})$ with the reward
    $$R(s, W) := \exp\Big(- \max_{i=1,\ldots,d} \log^2 \tfrac{s_i}{s_{W,i}}\Big),$$
    which is maximal at $s_W$.
    It is clearly not symmetric with respect to $s_W$.
    Example~\ref{ex:multiplicative} gives the action-coordinates $g(s) = \big(\log(s_1/s_{W,1}),
    \ldots, \log(s_d/s_{W,d})\big)$ with $B = I$, so that $\|\cdot\|_B = \|\cdot\|_\infty$ for the
    box $\mathcal{A} = [-1,1]^d$. Substituting it into $R$ yields
    $\hat R(z) = \exp\big(-\|z\|_\infty^2\big)$,
    i.e., a radial reward in $(g, I)$ with $\rho(t) := e^{-t^2}$.
\end{example}

\begin{example}[Full but not fully actuated]\label{ex:full-but-not-fully-actuated}
    Let $\mathcal{P}=\R^3$ and $\mathcal{A}=[-1,1]^2$ and let
    $$f(s,a) := \left(s_1+a_1,\ s_2+a_2,\ s_3+s_1a_2-s_2a_1\right).$$
    The pair $(g,B)$ with $g(s) := (s_1,s_2)$ and $B := I$ is an
    action-coordinate system, since
    $$g(f(s,a)) = \left(s_1+a_1,\ s_2+a_2\right) = g(s) + Ba$$
    for all $s\in\mathcal{P}$ and $a\in\mathcal{A}$, and it is full, as $B$ has rank $\ell = 2 = d$.
    The dynamics is not fully actuated, however, since its actuation Jacobian
    $$J(s) = \begin{pmatrix} 1 & 0 \\ 0 & 1 \\ -s_2 & s_1 \end{pmatrix}$$
    has $m=3$ rows and $d=2$ columns and hence is not invertible although its rank is $d$ everywhere. Being full is a
    property of the rank of $B$ and leaves $m$ free, and the two notions meet only for $m=d$.
    Consequently, $(g,B)$ is not separating, as $g$ identifies the whole line
    $\{(s_1,s_2)\}\times\R$ while $\ker B=\{0\}$ makes the null orbit $\mathcal{N}_B(s)$ the
    singleton $\{s\}$. Proposition~\ref{prop:separating} is not contradicted, since $f$ is not reversible,
    $$f(f(s,a),b)-f(s,a+b) = \left(a_1b_2-a_2b_1\right)e_3 ,$$
    even though a single action is still undone by its negative, $f(f(s,a),-a)=s$. 
\end{example}

\subsection{Connection to linear placement errors}\label{sec:lpe}

The definition of reversibility given in Definition~\ref{def:reversible} is a special case of
\cite[Definition~3.4]{lift}. There, a dynamics has \emph{linear
placement-errors}, or LPE, if there is a constant
    $L \geq 0$ with
        $\left\|f\left(s, \textstyle\sum_{i=1}^n a_i\right) - f(s, a_{1:n})\right\|
        \ \leq\ L \sum_{i=1}^n \|a_i\|$
    for every $s\in\mathcal{P}$ and every $a_{1:n}\in\mathcal{A}^n$ with
    $\sum_{i=1}^n a_i \in \mathcal{A}$. We write $L_f$ for the smallest such constant.

Intuitively, $L_f$ bounds how far the endpoint of a chain drifts from the endpoint of its summed
action, relative to the length of the chain. As LPE with $L_f=0$ for $n=2$ is exactly reversibility,
it follows from Proposition~\ref{prop:separating} that if $L_f=0$ every action-coordinate system
is separating. For full action-coordinate systems, the converse is also true.
The condition $L_f=0$ should not be confused with $f$ being linear, instead still can cover
arbitrarily complex non-linearities (see Example~\ref{ex:ramp}).

\begin{corollary}[LPE and separation]\label{prop:lpe}
    Let $f$ have LPE and let $(g, B)$ be a full action-coordinate system. 
    Then $L_f=0$ if and only if $(g,B)$ is separating.
\end{corollary}
\begin{proof}[Proof of Corollary~\ref{prop:lpe}]
    The condition
    $L_f = 0$ for a sequence of length $n=2$ makes $f$ reversible in the sense of Definition~\ref{def:reversible},
    so Proposition~\ref{prop:separating} gives the first claim. For a full system, separation is the
    injectivity of $g$, and Lemma~\ref{lem:forced} together with~\eqref{eq:chart} gives
    $g(f(s,a_{1:n})) = g(s) + B\sum_i a_i = g(f(s,\sum_i a_i))$ whenever
    $\sum_i a_i \in \mathcal{A}$, which injectivity turns into
    $f(s,a_{1:n}) = f(s,\sum_i a_i)$, that is, $L_f = 0$.
\end{proof}

\subsection{Lifted variant}\label{sec:lifted}

The lifted variant $z_{t+1} = z_t + B_W \phi_\eta(z_t, a_t)$, in which a learned feature map
$\phi_\eta$ replaces the raw action, is the residual form of a model both lines already study:
\citet{koopman_inputs} lift state and input jointly into the dictionary, and the bilinear
realization of \citet{bilinear_koopman} lets the input multiply the lifted state. Leaving the
features to a network and the coefficients that multiply them to a per-context fit is equally
standard in learning-based adaptive control, where \citet{neural_fly} adapt such coefficients online
on top of a basis shared across conditions. We keep $\phi_\eta(z_t, a_t) = a_t$ nonetheless. The
lifted variant leaves the ridge estimate~\eqref{eq:bhat} intact, regressing the latent increments on
$\phi_\eta(z_t, a_t)$ instead of on $a_t$, but it costs the two properties the construction rests
on. The gain keeps its shape only if $\phi_\eta$ maps into $\R^d$, which the determinant
in~\eqref{eq:con} and the inversion in~\eqref{eq:plan} presuppose; even for a square gain, planning has
to invert $\phi_\eta(z, \cdot)$ numerically. Since $\phi_\eta$ reads the latent, the increments no
longer telescope, so the all-pairs identity
\begin{equation*}
    z_j - z_i = B_W\cdot \textstyle\sum_{t=i}^{j-1} a_t, \qquad k-1 \leq i < j \leq T ,
\end{equation*}
holds only along a rollout.

\subsection{Connection to visual servoing}\label{sec:servoing}

The test-time controller of Section~\ref{sec:inference} is a form of uncalibrated visual servoing.
Image-based visual servoing drives image features $s$ to the features $s^\ast$ of a goal image with
the damped least-squares step $-\lambda \hat L^{+}(s - s^\ast)$, where $\hat L$ estimates the
interaction matrix that maps actuator motion to feature motion~\citep{servo_tutorial}. Its
uncalibrated variant estimates $\hat L$ online instead of deriving it from a camera and robot
model~\citep{uvs_broyden,
uvs_experimental}. With $z_t$ in place of $s - s^\ast$, $\hat B$ in place of $\hat L$, and the
probing actions and the ridge refit~\eqref{eq:bhat} in place of the Jacobian estimator, the
policy~\eqref{eq:plan} is exactly this step. The difference to AC-WM is where the linearity comes from. The
interaction matrix $\hat L$ depends on the state, for instance through the depth of a feature, so its
estimate holds only locally, has to be tracked along the trajectory, and convergence is guaranteed
only near the goal. Action-coordinates make the gain constant on all of $\mathcal{P}$, so $d$
transitions determine $\hat B$, later transitions only average out noise, which is optimal where
full systems exist from every state (Corollary~\ref{cor:timeopt}).
Moreover, visual
servoing needs designed features and a goal image to fix $s^\ast$, whereas reward anchoring places
the target at the origin of learned coordinates, so the optimum need not be visible in the
observation. \citet{deep_servoing} also servo on learned features, but their feature dynamics
depend on the state, so the servoing policy is learned by fitted Q-iteration instead of being read
off in closed form.

\section{Realizability of action-coordinate systems}\label{sec:realizability}
This section provides insights into when encoders can realize action-coordinate systems.
We take a mathematical perspective and for simplicity, we remove stochasticity in the observation
function $O$ here.
Moreover, we assume that $\mathcal{M}_W = \{s_W\}$ is a singleton for every $W\in\mathcal{W}$. 
In that case, 
it follows automatically that $B_W$ of every $R$-anchored action-coordinate system $(g_W, B_W)$
is square and invertible (see Lemma~\ref{lem:singleton}). The next definition formalizes the notion of realizability of action-coordinate systems, which is
the main object of study in this section. 

\begin{defn}[Realizable action-coordinates]\label{def:realizable}
    A family $(g_W)_{W\in\mathcal{W}}$ of $R$-anchored maps $\mathcal{P}\to\R^d$ is \emph{realizable at horizon
    $k$} if there are a map $e$ and an open dense $U\subseteq\mathcal{A}^{k-1}$ such that
    $$e\big(h(W, s, a_{1:k-1})\big) = g_W(s_k)$$
    for every $W\in\mathcal{W}$, every $s\in\mathcal{P}$ and every $a_{1:k-1}\in U$, and an
    action-coordinate family $(g_W, B_W)_{W\in\mathcal{W}}$ is \emph{$k$-realizable} if
    $(g_W)_{W\in\mathcal{W}}$ is. We define the minimal such $k$ as  
    $$k_{\mathrm{rel}} := \min\{k \geq 1 : (g_W, B_W)_{W\in\mathcal{W}}
    \text{ is $k$-realizable}\} .$$
    In addition, define the minimal horizons
    \begin{align*}
        k_{\mathrm{fit}} &:= \min\{k \geq 1 : \exists (g_W)_{W\in\mathcal{W}}\text{ of some
                action-coordinate family is $k$-realizable}\} ,\\
                k_{\mathrm{pin}} &:= \min\{k \geq 1 : \exists(g_W)_{W\in\mathcal{W}}\text{ of an
                action-coordinate family with $B_W=I$ is $k$-realizable}\} ,
    \end{align*}
    all $\infty$ if no such $k$ exists.
\end{defn}

The reason for the open dense $U$ in Definition~\ref{def:realizable} is that the encoder can only
see the actions through their effect on the observations, and some actions may not move the system
at all. For instance, in the extreme case that $a_i=0$ for $1\le i<k$, the same observation
repeats $k$ times. However, requiring $U=\mathcal{A}^{k-1}\setminus\{0\}$ does not suffice, as we
show in Example~\ref{ex:history}, where $U$ has to satisfy algebraic constraints.
The example also shows that a history of $k>1$ is necessary already in fairly
simple dynamics.

\begin{example}[Why $k=1$ does not suffice in general]\label{ex:history}
    Consider a $1$-dimensional space $\mathcal{P} = \R$ with context
    $W=\begin{pmatrix}w_1 & w_2\end{pmatrix}$, $w_1 \neq 0$, $f(s, a, W)=s+w_1\cdot a$ and $s_W=w_2$.
    Moreover, assume that $O(s, W)=(s-w_2)^2$, which is the
    same symmetry that we expect of $O$ in the environments of Section~\ref{sec:environments},
    where a misalignment of either sign degrades the image in nearly the same way.
    A pair of action-coordinates $(g_W, B_W)$ is given by $g_W(s) = (s-w_2)/w_1$ and $B_W = 1$
    and because the actuation Jacobian $J \equiv w_1$ is constant,
    Proposition~\ref{prop:existence} gives that the action-coordinate systems of $W$ anchored at
    $\{w_2\}$ are the pairs $(b\cdot g_W, b\cdot B_W)$ with $b \neq 0$.
    Reading the observation in action-coordinates and substituting $z := b\cdot g_W(s)$ gives
    $$O(s, W) = O((b\cdot g_W)^{-1}(z), W)=\left(\frac{zw_1}{b}\right)^2 .$$
    Thus, mathematically, it is impossible to learn the action-coordinate $z$ from $O(s, W)$ alone and
    hence this system is not realizable at horizon $k=1$.
    For $k=3$, however, the encoder can identify the action-coordinates, for instance the pair for
    $b=1$. To see this, write
    $o_i := O(s_i, W)$ for the three observations of a window $h(W, s_1, a_{1:2})$, whose
    positions are $s_2 = s_1 + w_1 a_1$ and $s_3 = s_2 + w_1 a_2$. The observed increments are
    quadratic in the context but linear in the pair $u := w_1(s_1 - w_2)$ and $v := w_1^2$,
    \begin{align*}
        o_2 - o_1 &= 2 a_1\, u + a_1^2\, v, \\
        o_3 - o_2 &= 2 a_2\, u + \left(2 a_1 a_2 + a_2^2\right) v ,
    \end{align*}
    a system with determinant $2 a_1 a_2 (a_1 + a_2)$. Whenever the two actions and their sum are
    non-zero it identifies $u$
    and $v$ and these can be analytically derived from $h(W, s_1, a_{1:2})$, for instance with Cramer's
    rule. Thus,
    $$e(h(W, s_1, a_{1:2})):= \frac{u}{v} + a_1 + a_2= \frac{w_1(s_1-w_2)}{w_1^2}+a_1+a_2=g_W(s_1)
    + a_1+a_2=g_W(s_3)$$
    returns the action-coordinates of the state the window ends at.
In the language of Definition~\ref{def:realizable}, the action-coordinate system has $k_{\mathrm{rel}} = 3$.
\end{example}

The gap between $k_{\mathrm{fit}}$ and $k_{\mathrm{pin}}$ is what a window pays for carrying the gain
along with the position. That price is at most $d$ observations, and the argument is the ridge
estimate~\eqref{eq:bhat} of the method itself, evaluated inside a single window instead of once per
episode.

\begin{proposition}\label{prop:sandwich}
    Let $k_{\mathrm{fit}}<\infty$. Then $k_{\mathrm{fit}} \leq k_{\mathrm{pin}} \leq
    k_{\mathrm{fit}} + d$.
\end{proposition}
\begin{proof}
    The family with $B_W=I$ is one of the families the minimum defining $k_{\mathrm{fit}}$ ranges
    over, which gives $k_{\mathrm{fit}} \leq k_{\mathrm{pin}}$.

    To show $k_{\mathrm{pin}}\le k_{\mathrm{fit}}+d$, let the action-coordinate family $(g_W,
    \tilde B_W)_{W\in\mathcal{W}}$ be realizable at horizon $k_{\mathrm{fit}}$ by a map $e$ and an open dense
    $U\subseteq\mathcal{A}^{k_{\mathrm{fit}}-1}$. Fix a window $h := h(W,s,a_{1:k_{\mathrm{fit}}+d-1})$, with positions
    $s_1,\ldots,s_{k_{\mathrm{fit}}+d}$ and observations $o_1,\ldots,o_{k_{\mathrm{fit}}+d}$. For $0\leq j\leq d$, the entries
    $(o_{1+j},\ldots,o_{k_{\mathrm{fit}}+j})$ and $a_{1+j:k_{\mathrm{fit}}+j-1}$ of $h$ are the window
    $h(W,s_{1+j},a_{1+j:k_{\mathrm{fit}}+j-1})$, so
    $$e_j(h) := e(o_{1+j},\ldots,o_{k_{\mathrm{fit}}+j},a_{1+j:k_{\mathrm{fit}}+j-1}) = g_W(s_{k_{\mathrm{fit}}+j})$$
    whenever the $j$-th block lies in $U$. By~\eqref{eq:chart} the consecutive differences are
    $e_{j+1}(h)-e_j(h) = \tilde B_W a_{k_{\mathrm{fit}}+j}$ for $0\leq j\leq d-1$, so, writing $A(h)$ for the
    matrix with columns $a_{k_{\mathrm{fit}}},\ldots,a_{k_{\mathrm{fit}}+d-1}$ and $D(h)$ for the matrix of those differences,
    $D(h) = \tilde B_W A(h)$ and hence $\tilde B_W = D(h)A(h)^{-1}$ wherever $A(h)$ is invertible.
    The map
    $$h \mapsto \big(D(h)A(h)^{-1}\big)^{-1}e_d(h) = \tilde B_W^{-1}g_W(s_{k_{\mathrm{fit}}+d})$$
    is therefore defined on the windows whose $d+1$ blocks lie in $U$ and whose $A(h)$ is
    invertible, an open dense subset of $\mathcal{A}^{k_{\mathrm{fit}}+d-1}$ as a finite intersection of open
    dense sets. By Proposition~\ref{prop:gauge} its value is $B_W^{-1}g_W(s_{k_{\mathrm{fit}}+d})$ for any
    $R$-anchored action-coordinate system $(g_W,B_W)$ of $W$, and the converse of that proposition
    makes $(B_W^{-1}g_W, I)$ one as well, so the value is the action-coordinate of $s_{k_{\mathrm{fit}}+d}$ in
    the anchored system with gain $I$. That family is thus realizable at horizon
    $k_{\mathrm{fit}}+d$. As $k_{\mathrm{pin}}$ is the minimum of all such horizons,
    $k_{\mathrm{pin}}\le k_{\mathrm{fit}}+d$.
\end{proof}

The next proposition establishes that when the observation is an injective derived quantity of the
offset to the target, then $k_{\mathrm{fit}}$ and $k_{\mathrm{pin}}$ attain the widest possible gap
Proposition~\ref{prop:sandwich} allows. In these cases, particularly, fitting $B$ \emph{in every
episode} allows the encoder to be memoryless.

\begin{proposition}\label{prop:fitb}
    Let $d\geq 1$ and let $f(s, a, W) := s + A_W a$  with context $(A_W,
    s_W)$ consisting of an invertible $A_W\in\R^{d\times d}$ and a target $s_W\in\R^d$. Moreover,
    let $O(s, W) := \iota(s - s_W)$
    with $\iota\colon\R^d\to\mathcal{O}$ be injective.
    Then $k_{\mathrm{fit}} = 1$ and $k_{\mathrm{pin}} = d+1$.
\end{proposition}
\begin{proof}
    Clearly, the pair $(g_W, B_W)$ with $g_W(s) := s - s_W$ and $B_W := A_W$
    is an action-coordinate system for every context, and it is $R$-anchored because $g_W^{-1}(0) =
    \{s_W\} = \mathcal{M}_W$. A window of length $1$ is the single observation $o_1 = \iota(s -
    s_W)$, from which the inverse $\iota^{-1}$ on the image of $\iota$ recovers that coordinate, so
    the encoder $e(o_1) := \iota^{-1}(o_1)$ realizes $(g_W)_{W\in\mathcal{W}}$ at horizon $1$ and
    gives $k_{\mathrm{fit}} = 1$.
    The remaining claim concerns the family
    $$g'_W(s) := A_W^{-1}(s - s_W) ,$$
    which satisfies $g'_W(s + A_W a) = g'_W(s) + a$ and is anchored at $\{s_W\}$, so $(g'_W, I)$ is
    an $R$-anchored action-coordinate system with gain $I$. Its chart carries all the context and
    its gain none. It is the only one: if $(\tilde g_W, I)$ is another, then $\tilde g_W(s_W) = 0$
    by anchoring, and every $s\in\mathcal{P}$ is reachable from $s_W$, as $a_i := A_W^{-1}(s -
    s_W)/n$ lies in $\mathcal{A}$ for $n$ large and steers $s_W$ to $s$ in $n$ steps.
    Lemma~\ref{lem:forced} then gives $\tilde g_W(s) = \sum_i a_i = A_W^{-1}(s - s_W)$, that is,
    $\tilde g_W = g'_W$. Hence $k_{\mathrm{pin}}$ is the smallest horizon at which
    $(g'_W)_{W\in\mathcal{W}}$ is realizable.

    Our strategy for the lower bound $k_{\mathrm{pin}}\geq d+1$ is to exhibit, for every horizon
    $k\leq d$, two contexts that produce one and the same window but disagree on the coordinate of
    the state it ends at, which no map can return. Let $1\le k\leq d$, let $e$ be a map and let
    $U\subseteq\mathcal{A}^{k-1}$ be open dense. Density makes $U$ non-empty, so fix
    $a_{1:k-1}\in U$ and a context $W = (A_W, s_W)$, and consider
    $$S := \mathrm{span}(a_1, \ldots, a_{k-1}) .$$
    Being spanned by $k-1\leq d-1$ vectors, $S$ is a proper subspace, so there is a $v\neq 0$ with
    $v\perp S$, and $A_W^{-\top}v\neq 0$ gives an $s\in\mathcal{P}$ with $v^\top A_W^{-1}(s -
    s_W)\neq 0$. Fix any $u\neq 0$ and put $A_\epsilon := A_W + \epsilon\, uv^\top$. For small
    $\epsilon>0$ it inherits the invertibility of $A_W$, so $W_\epsilon := (A_\epsilon, s_W)$ is a
    context.

    The window $h := h(W, s, a_{1:k-1})$ consists of the actions and of the observations $o_i =
    \iota(s_i - s_W)$ of the positions $s_i = s + A_W\sum_{j<i}a_j$. The partial sums of the
    actions lie in $S$, on which $A_\epsilon$ agrees with $A_W$, and $W_\epsilon$ carries the same
    target, so it produces the same positions and hence the same observations, that is,
    $h(W_\epsilon, s, a_{1:k-1}) = h$. The two contexts disagree on $s_k$, however: the
    Sherman--Morrison formula gives
    $$g'_{W_\epsilon}(s_k) - g'_W(s_k)
      = -\frac{\epsilon\, v^\top A_W^{-1}(s_k - s_W)}{1 + \epsilon\, v^\top A_W^{-1}u}\, A_W^{-1}u ,$$
    which is non-zero whenever $v^\top A_W^{-1}(s_k - s_W)\neq 0$, because $A_W^{-1}u\neq 0$ and the
    denominator is non-zero for small $\epsilon$. Now $s_k - s_W = (s - s_W) + A_W\sum_{i<k}a_i$
    gives $A_W^{-1}(s_k - s_W) = A_W^{-1}(s - s_W) + \sum_{i<k}a_i$, whose second summand $v$
    annihilates, so $v^\top A_W^{-1}(s_k - s_W) = v^\top A_W^{-1}(s - s_W)\neq 0$ by the choice of
    $s$. One window therefore carries two coordinates, so $e$ fails
    Definition~\ref{def:realizable} at horizon $k$ on $U$. As $e$ and $U$ were arbitrary,
    $(g'_W)_{W\in\mathcal{W}}$ is not realizable at any $k\leq d$.

    For the upper bound, let $U\subseteq\mathcal{A}^d$ be the set of $a_{1:d}$ with $\det(a_1,
    \ldots, a_d)\neq 0$. It is open as the complement of the zero set of a polynomial, that
    polynomial does not vanish identically because $a_i := \alpha e_i$ lies in $\mathcal{A}$ and
    has determinant $\alpha^d$, and a zero set with empty interior leaves $U$ dense. On $U$ the
    window determines the distortion: its observations give the offsets $\iota^{-1}(o_i) = s_i -
    s_W$, whose differences are $A_W a_i = \iota^{-1}(o_{i+1}) - \iota^{-1}(o_i)$ for $1\le
    i\leq d$, where the unknown target cancels, so $A_W$ is known on the basis $a_1, \ldots, a_d$
    of $\R^d$. The map $e$ that recovers $A_W$ this way and returns $A_W^{-1}\iota^{-1}(o_{d+1})$
    hence realizes $(g'_W)_{W\in\mathcal{W}}$ at horizon $d+1$, and $k_{\mathrm{pin}} = d+1$
    follows. The target is never recovered on the way.
\end{proof}

Dropping injectivity can raise both horizons above $d+1$, as in Example~\ref{ex:history}, where $d = 1$ and the squared observation forces $k_{\mathrm{fit}} = k_{\mathrm{pin}} = 3$. Both bounds are attained (see Remark~\ref{rem:sharp}).

\begin{remark}[Sharp bounds of Proposition~\ref{prop:sandwich}]\label{rem:sharp}
    Proposition~\ref{prop:fitb} attains the upper bound with $k_{\mathrm{fit}}=1$ and
    $k_{\mathrm{pin}}=d+1$. Example~\ref{ex:history} attains the lower bound with
    $k_{\mathrm{fit}} = k_{\mathrm{pin}} = 3$. To prove it, the system given there has $B_W=1$, so
    $k_{\mathrm{pin}}\le 3$. On the other hand, it is easy to see that no $k<3$ can realize any
    family due to symmetries of the observation function $O(s, W) = (s-w_2)^2$. Hence,
    $k_{\mathrm{fit}}\ge 3$.
\end{remark}

\section{Flow-generated dynamics}\label{sec:flow}

In this section, we seek to understand more general conditions of dynamics where action-coordinates that disentangle the movement
exist. A first class of functions $f$ are those generated by flows. Again, we omit the context $W$
in this section for simplicity, but the results hold for every $W\in\mathcal{W}$.

\begin{defn}[Flow-generated dynamics]
    \label{def:flow}
    For $s\in\mathcal{P}$ and $a\in\mathcal{A}$, consider the conditions
    \begin{align}
        \label{eq:ode}
        \dot\sigma(t) &= J\left(\sigma(t)\right)\cdot a , \\
        \label{eq:init}
        \sigma(0) &= s , \\
        \label{eq:term}
        \sigma(1) &= f(s,a)
    \end{align}
    on a curve $\sigma\colon[0,1]\to\mathcal{P}$. The dynamics $f$ is \emph{flow-generated} if for
    all such $s$ and $a$ there is a $\sigma_{s,a}$ satisfying~\eqref{eq:ode}--\eqref{eq:term}.
\end{defn}

\begin{figure}
    \centering
\scalebox{0.7}{
    \begin{tikzpicture}[
    scale=1.35,
    field/.style={->, gray!55, line width=0.4pt},
    frameline/.style={black!70, line width=0.7pt},
    flow/.style={->, black, line width=1.1pt},
    dot/.style={circle, fill=black, inner sep=1.4pt},
    tick/.style={circle, draw=black, fill=white, line width=0.5pt, inner sep=1.0pt},
    lab/.style={fill=white, inner sep=1.2pt},
    leader/.style={black!55, line width=0.3pt},
  ]
  \def\fs{0.13}
  \def\zo{-1.6115}

  \begin{scope}
    \begin{scope}
      \clip (-2,-2) rectangle (2,2);
      \foreach \gx in {-1.5,-0.5,0.5,1.5}{
        \foreach \gy in {-1.5,-0.5,0.5,1.5}{
          \draw[field] (\gx,\gy) -- ({\gx+\fs*(0.6+2.38*\gy)},{\gy+\fs*3.4});
        }
      }
    \end{scope}
    \draw[frameline] (-2,-2) rectangle (2,2);

    \draw[flow] plot[variable=\t, domain=0:1, samples=60, smooth]
      ({\zo+0.6*\t+0.35*(-1.7+3.4*\t)*(-1.7+3.4*\t)}, {-1.7+3.4*\t});
    \foreach \tq in {0.25,0.5,0.75}
      \node[tick] at ({\zo+0.6*\tq+0.35*(-1.7+3.4*\tq)*(-1.7+3.4*\tq)},
                      {-1.7+3.4*\tq}) {};
    \node[dot] at (-0.6,-1.7) {};

    \node[lab] at (-1.06,-1.70) {$s$};
    \draw[leader] (0.55,1.32) -- (0.13,1.60);
    \node[lab] at (0.95,1.20) {$f(s,a)$};
    \node[lab] at (-0.55,0.15) {$\sigma_{s,a}$};
    \node[lab] at (-1.70,1.72) {$\mathcal{P}$};
    \draw[leader] (1.20,-1.62) -- (1.42,-1.40);
    \node[lab] at (1.15,-1.80) {$J(\cdot)\,a$};
  \end{scope}

  \begin{scope}[shift={(5.2,0)}]
    \begin{scope}
      \clip (-2,-2) rectangle (2,2);
      \foreach \gx in {-1.5,-0.5,0.5,1.5}{
        \foreach \gy in {-1.5,-0.5,0.5,1.5}{
          \draw[field] (\gx,\gy) -- ({\gx+\fs*(2.2+1.54*\gy)},{\gy+\fs*2.2});
        }
      }
    \end{scope}
    \draw[frameline] (-2,-2) rectangle (2,2);

    \draw[flow] plot[variable=\t, domain=0:1, samples=60, smooth]
      ({\zo+2.2*\t+0.35*(-1.7+2.2*\t)*(-1.7+2.2*\t)}, {-1.7+2.2*\t});
    \foreach \tq in {0.25,0.5,0.75}
      \node[tick] at ({\zo+2.2*\tq+0.35*(-1.7+2.2*\tq)*(-1.7+2.2*\tq)},
                      {-1.7+2.2*\tq}) {};
    \node[dot] at (-0.6,-1.7) {};

    \node[lab] at (-1.06,-1.70) {$s$};
    \node[lab] at (0.88,1.16) {$f(s,a')$};
    \node[lab] at (-1.22,-0.85) {$\sigma_{s,a'}$};
    \node[lab] at (-1.70,1.72) {$\mathcal{P}$};
    \draw[leader] (1.20,-1.62) -- (1.49,-1.40);
    \node[lab] at (1.15,-1.80) {$J(\cdot)\,a'$};
  \end{scope}
\end{tikzpicture}
}
    \caption{Flow-generated dynamics on a two-axis stage whose second axis rides on a pivoting
        arm, so that driving it also displaces the first axis by a gain that grows with how far
        the arm stands out. The vector field
        $J(\cdot)a$ on $\mathcal{P}$ is displayed in gray.}
    \label{fig:flow}
\end{figure}
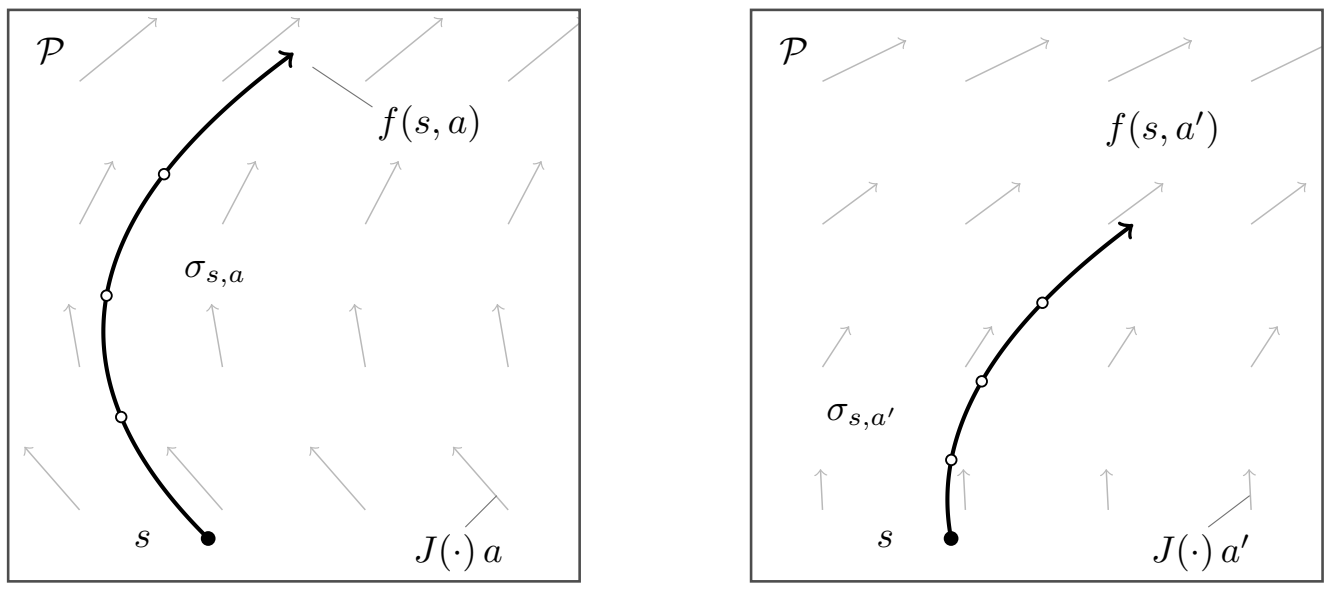

In real-world systems, what an actuator receives is a rate, not a destination: a piezo stage driven
at constant speed, or a screw advanced by a fixed number of motor increments (see
Section~\ref{sec:real-world}). Actuators whose
response depends on where they currently stand, such as a lever whose gain grows with its extension,
are covered as well. 

First, we see that reversibility is sufficient for a dynamics to be flow-generated.
\begin{proposition}[Reversibility and existence]\label{prop:reversibility}
    Let $f\colon\mathcal{P}\times\mathcal{A}\to\mathcal{P}$ be smooth, fully actuated and reversible. Then $f$ is flow-generated.
\end{proposition}
\begin{proof}
    Fix $s\in\mathcal{P}$ and $a\in\mathcal{A}$ and let $\sigma(t) := f(s,ta)$, which is defined on
    $[0,1]$ because $\mathcal{A}$ is convex and symmetric. For $t,t+h\in[0,1]$, reversibility of
    $f$ 
    (Definition~\ref{def:reversible}) gives 
    $$\sigma(t+h) =f(s,(t+h)a)=f(f(s,ta), ha)=f(\sigma(t),ha),$$ so
    $\dot\sigma(t) = \partial_h f(\sigma(t),ha)|_{h=0} = J(\sigma(t))a$ and $\sigma$
    solves~\eqref{eq:ode}--\eqref{eq:term}, which makes $f$ flow-generated.
\end{proof}

For flow-generated dynamics, a single condition on the actuation Jacobian decides whether
\emph{full} action-coordinates exist. Its proof can be made very short by borrowing machinery of
differential geometry, but we give a more constructive and self-contained proof here.

\begin{proposition}[Existence of full action-coordinates]
    \label{prop:existence}
    Let $f$ be flow-generated and fully actuated. Then $f$ admits a full
    action-coordinate system if and only if
    \begin{equation}\label{eq:commute}
        DJ_i(s)\,J_j(s)=DJ_j(s)\,J_i(s)  \qquad \text{for all }s\in\mathcal{P},\ i,j \in[d].
    \end{equation} 
    In that case, for a given $s_0\in\mathcal{P}$, every invertible $B\in\R^{d\times
    d}$ admits exactly one $g$ with $Dg = BJ^{-1}$ and $g(s_0)=0$, the pair $(g, B)$ is a full
    action-coordinate system, and every full action-coordinate system is a translate of such a pair.
\end{proposition}
\begin{proof}
    Full actuation gives $m=d$ and makes $J(s)$ invertible for every $s\in\mathcal{P}$, so the
    inverse $J^{-1}$ is defined on all of $\mathcal{P}$ and, by Cramer's rule, smooth. Throughout
    this proof, $\partial_k$ is the partial derivative in the $k$-th state coordinate, so that
    $(DJ_m)_{jk} = \partial_kJ_{jm}$ for the Jacobian of the $m$-th column $J_m$ of $J$.
    The strategy of the proof is to turn~\eqref{eq:commute} into the integrability condition
    \begin{equation}
        \label{eq:closed}
        \partial_k\big(J^{-1}\big)_{ij} = \partial_j\big(J^{-1}\big)_{ik}
        \qquad\text{for all } s\in\mathcal{P},\ i,j,k\in[d] ,
    \end{equation}
    that is, every row of $J^{-1}$ has a symmetric Jacobian, and then to build the chart with the
    Poincar\'e lemma. To see the equivalence, collect the difference of the two sides
    of~\eqref{eq:closed} in the matrices $T_i(s)\in\R^{d\times d}$ with entries
    $(T_i)_{jk} := \partial_k\big(J^{-1}\big)_{ij} - \partial_j\big(J^{-1}\big)_{ik}$
    and fix $i,m,n\in[d]$. The $(i,m)$-th entry of $J^{-1}J=I$ reads $\sum_j(J^{-1})_{ij}J_{jm} =
    \delta_{im}$ and is constant in $s$, so differentiating it along the $n$-th column of $J$, that
    is applying $\sum_kJ_{kn}\partial_k$, gives
    $$\sum_{j,k} J_{jm}J_{kn}\,\partial_k\big(J^{-1}\big)_{ij}
      = -\sum_j \big(J^{-1}\big)_{ij}\sum_k \big(\partial_kJ_{jm}\big)J_{kn}
      = -\big(J^{-1}\,DJ_m\,J_n\big)_i .$$
    Exchanging $m$ and $n$ and renaming the summation indices $j$ and $k$ turns the left hand side
    into $\sum_{j,k}J_{jm}J_{kn}\,\partial_j(J^{-1})_{ik}$, so subtracting the two identities gives
    \begin{equation}
        \label{eq:contract}
        \big(J^\top T_i\,J\big)_{mn} = -\Big(J^{-1}\big(DJ_m\,J_n - DJ_n\,J_m\big)\Big)_i .
    \end{equation}
    As both $J$ and $J^{-1}$ are invertible, the left hand side of~\eqref{eq:contract} vanishes for
    all $i,m,n$ if and only if all $T_i$ vanish, which is~\eqref{eq:closed}, and the right hand side
    vanishes for all $i,m,n$ if and only if $DJ_mJ_n = DJ_nJ_m$ holds for all $m,n$, which
    is~\eqref{eq:commute}. Read as vector fields, the columns of $J$ have the Lie bracket
    $[J_m,J_n] = DJ_n\,J_m-DJ_m\,J_n$, so~\eqref{eq:commute} states that they commute
    and~\eqref{eq:closed} that the rows of $J^{-1}$ are closed $1$-forms.

    To prove the condition of the proposition, let now $(g,B)$ be a full action-coordinate system. By Proposition~\ref{prop:dchart}, $g$ is
    smooth with $Dg = BJ^{-1}$, that is $\partial_kg_i = \sum_pB_{ip}(J^{-1})_{pk}$. Its second
    derivatives commute, hence
    $$\sum_p B_{ip}\,(T_p)_{kj} = \partial_j\partial_kg_i - \partial_k\partial_jg_i = 0$$
    for all $i,j,k$, and $B$ is invertible, so all $T_p$ vanish, which is~\eqref{eq:closed},
    and~\eqref{eq:commute} follows.

    Conversely, assume~\eqref{eq:commute} and fix an invertible $B\in\R^{d\times d}$. As $B$ is
    constant, $\partial_k(BJ^{-1})_{ij} = \sum_pB_{ip}\,\partial_k(J^{-1})_{pj}$, so the rows of
    $BJ^{-1}$ inherit~\eqref{eq:closed} from those of $J^{-1}$: each of them is a smooth map
    $\mathcal{P}\to\R^d$ with a symmetric Jacobian on the open and simply connected $\mathcal{P}$
    and hence, by the Poincar\'e lemma, the gradient of a function $g_i\colon\mathcal{P}\to\R$,
    unique up to an additive constant because $\mathcal{P}$ is connected. The normalization
    $g(s_0)=0$ fixes these $d$ constants, so there is exactly one $g=(g_1,\ldots,g_d)$ with $Dg =
    BJ^{-1}$ and $g(s_0)=0$. It satisfies~\eqref{eq:chart}: for $s\in\mathcal{P}$ and
    $a\in\mathcal{A}$, the chain rule and~\eqref{eq:ode} give
    $$\frac{d}{dt}g\big(\sigma_{s,a}(t)\big) = Dg\big(\sigma_{s,a}(t)\big)J\big(\sigma_{s,a}(t)\big)a
      = BJ^{-1}\big(\sigma_{s,a}(t)\big)J\big(\sigma_{s,a}(t)\big)a = Ba ,$$
    which does not depend on $t$, so integrating over $[0,1]$ and inserting~\eqref{eq:init}
    and~\eqref{eq:term} gives $g(f(s,a)) = g(s)+Ba$. As $B$ is invertible, $(g,B)$ has rank $d$ and
    hence is full.

    Finally, let $(g',B')$ be any full action-coordinate system. Then $B'\in\R^{d\times d}$ is
    invertible and $Dg' = B'J^{-1}$ by Proposition~\ref{prop:dchart}, so $g'$ and the chart $g$
    constructed above for the gain $B'$ have the same derivative on $\mathcal{P}$.
    Hence $g' = g+g'(s_0)$, which makes $(g',B')$ the translate of $(g,B')$ by $g'(s_0)$.
\end{proof}

\begin{example}[Movement without full action-coordinates]\label{ex:nocoords}
    Let now $m=d=2$ with $J(s) = \operatorname{diag}(1, e^{s_1})$, a system whose second actuator
    acts with a gain that depends on the state of the first. Integrating~\eqref{eq:ode} gives
    $$f(s,a) = \left(s_1+a_1,\ s_2 + a_2e^{s_1}\frac{e^{a_1}-1}{a_1}\right) ,$$
    read as $s_2+a_2e^{s_1}$ at $a_1=0$, which is not affine in $a$. The gain never vanishes, so
    $f$ is fully actuated on $\mathcal{P} = \R^2$ and $f(s,a) = s$ holds only for $a = 0$.
    Here $DJ_2(s)J_1(s) = e^{s_1}e_2$ while $DJ_1(s)J_2(s) = 0$,
    so~\eqref{eq:commute} fails and no \emph{full} action-coordinate system exists by
    Proposition~\ref{prop:existence}. Started
    at the origin, one unit on the first actuator followed by one unit on the second reaches
    $(1,e)$, the reverse order reaches $(1,1)$, and holding both at once reaches
    $(1,e-1)$. No encoder can make that difference disappear. The first coordinate survives
    it, however: the pair $g(s) := s_1$ and $B := e_1^\top$ satisfies~\eqref{eq:chart} and is an
    action-coordinate system of rank $1$, blind to $s_2$ by construction. 
\end{example}

\section{Action-coordinates and real-world systems}\label{sec:real-world}

We emphasize that action-coordinates are a mathematical model of the dynamics. On real-world
systems, saturation effects of actions and states can break the mathematical assumptions we made
here.
For instance, we assume that if $a\neq 0$, then $f(s,a)\neq s$. This is violated if an actuator
is held at a travel limit. It is also why $\mathcal{P}$ is taken open: Lemma~\ref{lem:forced}
has the chart cover all of $\R^\ell$, which a state space clipped to a closed box cannot
support, since a state resting on one of its faces stops moving. Another example is the
reversibility assumption of $f$, which is
violated if the system has backlash, dead zones, or other hysteresis effects.
Such effects are present in the environments of Section~\ref{sec:environments}, specifically in the
physical environments
$\lighttunnel$ and $\bolt$, and although our theory holds only
away from the travel limits of actions and positions, the experiments of
Section~\ref{sec:experiments} show that the learned coordinates still steer these systems to
their targets.

Whether a real actuator admits action-coordinates is decided by its kinematics and by what a command
does to it. A mechanism whose position is a function of the actuator coordinate alone has a forward
kinematics $\kappa\colon\R^d\to\mathcal{P}$, a diffeomorphism if the mechanism is fully actuated, so
that $s=\kappa(q)$ for the actuator coordinate $q\in\R^d$. If a command $a$ advances that coordinate
by $\Gamma a$ for a fixed invertible gain $\Gamma\in\R^{d\times d}$, the position moves to
$$f(s,a) = \kappa\left(\kappa^{-1}(s)+\Gamma a\right) .$$
Particularly, the actuator coordinates are full action-coordinates $(\kappa^{-1}, \Gamma)$ however
non-linear the forward kinematics $\kappa$ is. Over a fraction $t$ of the period the
coordinate advances by $t\Gamma a$, so the curve $t\mapsto f(s,ta)$ has velocity
$\dot s = J(s)\cdot a$ with $J(s) := D\kappa\left(\kappa^{-1}(s)\right)\Gamma$, which makes the
dynamics flow-generated (Definition~\ref{def:flow}).

The gain is what the drive delivers, and both modes in which an industrial drive is commanded
advance the actuator coordinate that way. In \emph{position mode} the drive regulates $q$ against
the reference $q+a$ of a relative command, which is the case $\Gamma=I$. In \emph{velocity mode} it
holds one rate over the control period, and that rate is a linear function $\dot q = \Gamma a$ of
the action, so the coordinate advances by $\Gamma a$ over the period. What produces that rate is a
state-feedback controller: writing $\xi$ for the internal state of the drive, which holds the motor
current, the motor rate and the integrator states of its loops, and $u$ for the motor input, the
linearized drive and its control law are
$$\dot\xi = \drvA\xi + \drvB u , \qquad \dot q = \drvC\xi , \qquad u = -\drvK\xi + \drvV a ,$$
whose closed loop $\dot\xi = (\drvA-\drvB\drvK)\xi+\drvB\drvV a$ has a Hurwitz matrix by design, so
$\xi$ settles at $(\drvB\drvK-\drvA)^{-1}\drvB\drvV a$ and
$\Gamma = \drvC(\drvB\drvK-\drvA)^{-1}\drvB\drvV$ follows,
see~\citet[Chapter~7]{astrom2021feedback}. The rate is $\Gamma a$ only once that loop has settled,
which is why the control period is chosen long against the settling time of $\drvA-\drvB\drvK$.

The chart, on the other hand, is determined by the mechanism. The forward kinematics $\kappa$ composes the travel of
each actuator with the geometry that turns it into a position: for the steering mirrors of
$\interferobot$ it carries their screw turns through the mirror tilts into the position of the beam
on the camera, and for a linear stage it is the pitch of its screw. Where those levers do not change
over the travel that is used, $\kappa$ is affine, $J = D\kappa\,\Gamma\equiv W$ is constant and
$f$ becomes $f(s,a) = s+Wa$. 

\section{Details of experiments in environments}
\label{sec:envs-appendix}\label{sec:experiment-details}\label{sec:baselines-appendix}

This section details the experiments of Section~\ref{sec:experiments} for each environment of
Section~\ref{sec:environments}. Unless stated otherwise, all environments share the same training
and evaluation template. Table~\ref{tab:protocol} lists the default dataset parameters of the
offline comparisons, and Table~\ref{tab:grid-configs} the best configuration per environment,
observation, and world model scheme, which is the one drawn in Figure~\ref{fig:main-grid}. Every
dataset is collected with at least three seeds, which also seed training and evaluation, except on
real hardware or where rendering is too slow.

\begin{table}[ht]
    \centering
    \small
    \begin{tabular}{llrrrrr}
    \toprule
    environment & observation & $n$ & $T$ & step size $\alpha$ & drift & eval. episodes \\
    \midrule
    $\cheetah$       & beam vector    & $1500$ & $10$ & $0.3$ & --    & $100$ \\
    $\cheetah$       & screen image   & $1500$ & $10$ & $0.3$ & --    & $100$ \\
    $\bolt$ sim-abs  & rendered image & $500$  & $10$ & $0.3$ & --    & $100$ \\
    $\bolt$ sim-rot  & rendered image & $500$  & $10$ & $0.3$ & --    & $100$ \\
    $\bolt$ real     & camera image   & $150$  & $10$ & $1.0$ & --    & $20$ \\
    $\interferobot$  & handle state   & $1500$ & $20$ & $0.05$ & --    & $100$ \\
    $\interferobot$  & fringe image   & $1500$ & $20$ & $0.05$ & --    & $100$ \\
    $\optiland$      & MTF vector     & $1000$ & $60$ & $1.0$ & $0.7$ & $20$ \\
    $\optiland$      & rendered image & $400$  & $40$ & $1.0$ & $0.7$ & $12$ \\
    $\lighttunnel$   & camera image   & $150$  & $20$ & $0.5$ & $0.5$ & $12$ \\
    \bottomrule
\end{tabular}

    \caption{Default dataset configurations collected for offline experiments.}
    \label{tab:protocol}
\end{table}

\begin{table}[ht]
    \centering
    \small
    \begin{tabular}{llllll}
    \toprule
    panel & method & window $k$ & gain $B$ & encoder & training \\
    \midrule
    $\cheetah$ vector & AC-WM & $1$ & $B$ fit ($\ell=4$) & MLP & 240 epochs \\
    $\cheetah$ vector & RG-WM & $4$ & -- & -- & 200 epochs \\
    $\cheetah$ vector & S-WM & $4$ & -- & -- & 200 epochs \\
    $\cheetah$ vector & MPC-WM & $4$ & -- & -- & 200 epochs \\
    $\cheetah$ image & AC-WM & $3$ & $B$ fit ($\ell=4$) & keypoint & patience 20 \\
    $\cheetah$ image & RG-WM & $1$ & -- & keypoint & 400 epochs \\
    $\cheetah$ image & S-WM & $1$ & -- & keypoint & 400 epochs \\
    $\cheetah$ image & MPC-WM & $1$ & -- & ae & 400 epochs \\
    $\bolt$ absolute & AC-WM & $1$ & $B=I$ & keypoint & patience 20 \\
    $\bolt$ absolute & RG-WM & $1$ & -- & keypoint & 200 epochs \\
    $\bolt$ absolute & S-WM & $1$ & -- & keypoint & 200 epochs \\
    $\bolt$ absolute & MPC-WM & $1$ & -- & keypoint & 200 epochs \\
    $\bolt$ rotated & AC-WM & $1$ & $B$ fit & keypoint & patience 20 \\
    $\bolt$ rotated & RG-WM & $4$ & -- & keypoint & 200 epochs \\
    $\bolt$ rotated & S-WM & $4$ & -- & keypoint & 200 epochs \\
    $\bolt$ rotated & MPC-WM & $4$ & -- & keypoint & 200 epochs \\
    $\bolt$ real & AC-WM & $1$ & $B$ fit & keypoint & patience 20 \\
    $\bolt$ real & RG-WM & $3$ & -- & keypoint & 600 epochs \\
    $\interferobot$ state & AC-WM & $1$ & $B=I$ & MLP & 800 epochs \\
    $\interferobot$ state & RG-WM & $1$ & -- & -- & 200 epochs \\
    $\interferobot$ state & S-WM & $4$ & -- & -- & 200 epochs \\
    $\interferobot$ state & MPC-WM & $1$ & -- & -- & 200 epochs \\
    $\interferobot$ image & AC-WM & $1$ & $B=I$ & sharpness & 800 epochs \\
    $\interferobot$ image & RG-WM & $4$ & -- & keypoint & 200 epochs \\
    $\interferobot$ image & S-WM & $4$ & -- & keypoint & 200 epochs \\
    $\interferobot$ image & MPC-WM & $4$ & -- & keypoint & 200 epochs \\
    $\optiland$ vector & AC-WM & $1$ & $B=I$ & MLP & 400 epochs \\
    $\optiland$ vector & RG-WM & $1$ & -- & -- & 400 epochs \\
    $\optiland$ vector & S-WM & $1$ & -- & -- & 400 epochs \\
    $\optiland$ vector & MPC-WM & $1$ & -- & -- & 400 epochs \\
    $\optiland$ image & AC-WM & $5$ & $B=I$ & spectral & 400 epochs \\
    $\optiland$ image & RG-WM & $4$ & -- & spectral & 50 epochs \\
    $\optiland$ image & S-WM & $4$ & -- & spectral & 50 epochs \\
    $\optiland$ image & MPC-WM & $4$ & -- & ae & 50 epochs \\
    $\lighttunnel$ & AC-WM & $1$ & $B=I$ & spectral & 400 epochs \\
    $\lighttunnel$ & RG-WM & $1$ & -- & spectral & 400 epochs \\
    $\lighttunnel$ & S-WM & $1$ & -- & spectral & 400 epochs \\
    $\lighttunnel$ & MPC-WM & $1$ & -- & spectral & 400 epochs \\
    \bottomrule
\end{tabular}

    \caption{The best configurations for each world model template per environment used in Figure~\ref{fig:main-grid}.}
    \label{tab:grid-configs}
\end{table}

\begin{figure}[ht!]
    \centering
    \hfill
    \begin{subfigure}[t]{0.42\textwidth}
        \centering
        \includegraphics[width=\linewidth]{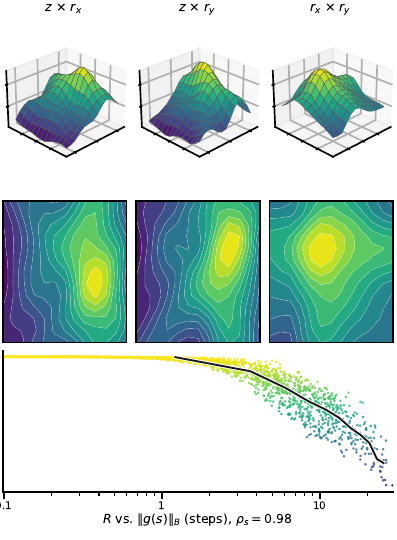}
        \caption{$\optiland$}\label{fig:reward-optiland}
    \end{subfigure}
    \hfill
    \begin{subfigure}[t]{0.42\textwidth}
        \centering
        \includegraphics[width=\linewidth]{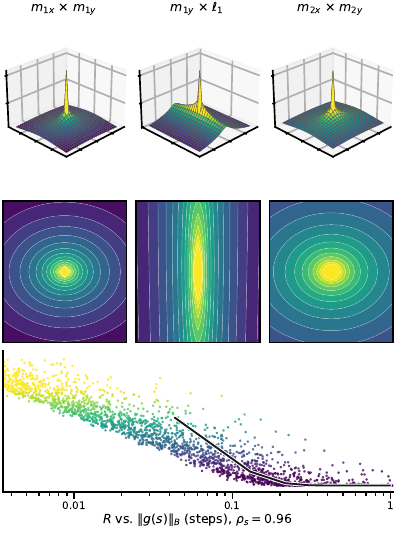}
        \caption{$\interferobot$}\label{fig:reward-interferobot}
    \end{subfigure}
    \hfill\\
    \hfill
    \begin{subfigure}[t]{0.42\textwidth}
        \centering
        \includegraphics[width=\linewidth]{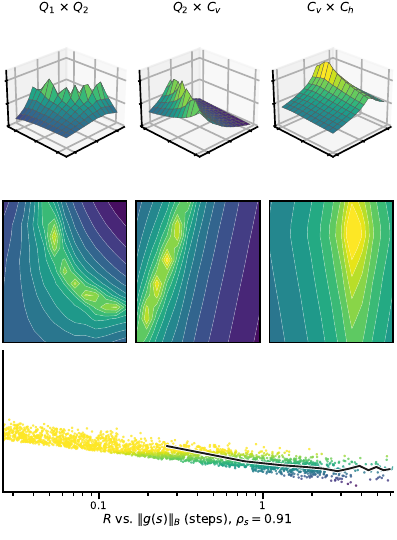}
        \caption{$\cheetah$}\label{fig:reward-cheetah}
    \end{subfigure}
    \hfill
    \begin{subfigure}[t]{0.42\textwidth}
        \centering
        \includegraphics[width=\linewidth]{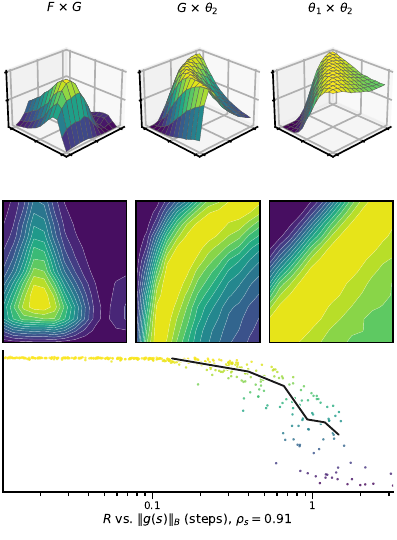}
        \caption{$\lighttunnel$}\label{fig:reward-lighttunnel}
    \end{subfigure}
    \hfill
    \caption{Radiality of the reward of four of the environments at one fixed context $W$. \emph{Top and middle rows:}
    $R(\cdot, W)$ over the position box as a surface and as its contour, one column per pair of
    position coordinates with the remaining ones held at a point from $\mathcal{M}_W$. \emph{Bottom row:} the test of
    Definition~\ref{def:radial}. Each point is a position with its radius $\|g(s)\|_B$ drawn
    log-uniformly and its direction uniformly with $\rho_s$ the rank correlation.}
    \label{fig:reward-landscapes}
\end{figure}

\paragraph{World model templates}
Vector and image observations use different encoder architectures. On the low-dimensional vector observations, AC-WM encodes with a
multilayer perceptron, as the embedding dimension $\ell$ is always smaller than the observation dimension,
while the planner-based schemes take the vector observation itself as their latent. On images, the
encoder is one of four architectures and Table~\ref{tab:grid-configs} lists the best one per
environment. The \texttt{ae} architecture is a convolutional autoencoder. The \texttt{keypoint}
architecture is a spatial soft-argmax: convolutions produce $32$ heat maps and the latent is a
linear image of their spatial expectations. The \texttt{sharpness} trunk consists of strided
convolutions, pooled to a $5\times 5$ grid and flattened instead of averaged, so that it retains
where in the field of view the image structure changes. This is what the experiments on
$\interferobot$ require, where the pattern stays in place and only its local appearance carries
information. The
\texttt{spectral} trunk replaces those convolutions by a parameter-free radial power spectrum per
block, a spatially resolved estimate of the modulation transfer function, followed by a small
multilayer perceptron. With \texttt{ae} on RG-WM, S-WM, or MPC-WM, training adds a reconstruction
loss. RG-WM, S-WM and MPC-WM are trained on the same data as AC-WM with a reconstruction
loss on the encoder, and differ only in how they maximize 
$J(a) := r_\phi(g_\phi(e_\phi(h_t), a)) - \frac{0.01}{d}\|a\|_1$
at test time: RG-WM by $40$
projected Adam steps at learning rate $0.02$, S-WM by the cross-entropy method with $512$ samples,
$64$ elites and $5$ iterations, and MPC-WM by that sampler over a planning horizon of $5$ actions, of which
the first is then applied. Their window is padded with the first frame at the episode start, so they
plan from the first step. In some figures below, we also show their unpadded behavior, where the
first $k-1$ steps are random probes that fill the window with real frames, as AC-WM's history
encoder needs.

\paragraph{Selection of configurations}
All environments follow the same search protocol. Where a vector version exists, we train a grid
over the factors of Table~\ref{tab:grid-configs}, namely the window $k$, the training budget and,
for AC-WM, the gain $B$, and select the best configuration per method. On images, the encoder adds a
further axis to this grid and every run is considerably more expensive, so a full search is out of
reach. We therefore start the search on each image environment from the best vector configuration
and vary only the factors that the image observation affects, foremost the encoder and the window
$k$. By training encoders with corresponding decoders in isolation, we made sure that the encoder
are expressive enough to capture all information in the image observations.

To compare configurations, we evaluate every trained model online in the environment and record its
reward against the evaluation step. For each configuration, we pool the evaluation episodes of all
its seeds, take the median reward at every step, and score the configuration by the area under this
median curve per step, computed with the trapezoidal rule over the steps all candidates share. Per
method, the configuration with the largest area is the one listed in Table~\ref{tab:grid-configs}
and drawn in Figure~\ref{fig:main-grid}. The area accounts for the speed of convergence, the reward
reached, and whether the controller holds that reward. The two obvious alternatives each miss one of
these: the final reward ignores the speed of convergence, and the best reward along the episode
credits a controller that touches the optimum and then drifts off.

\paragraph{Reward signal and target frames}
Every environment returns the reward $R_t$ described in its subsection below, and every method
observes it at each transition. AC-WM additionally selects the frames that $\Ls_{\mathrm{tgt}}$
in~\eqref{eq:tgt} contracts to the origin. Table~\ref{tab:target-frames} lists this selection
per environment, on anchored and on random data.

\begin{table}[ht]
    \centering
    \small
    \begin{tabular}{@{}l c p{0.39\linewidth} p{0.26\linewidth}@{}}
        \toprule
        environment & reward & \raggedright frames of $\Ls_{\mathrm{tgt}}$, anchored data
            & \raggedright frames of $\Ls_{\mathrm{tgt}}$, random data \tabularnewline
        \midrule
        $\cheetah$ & $R_t$ & \raggedright frames with $R_t > \ln 10^5$, i.e.\ weighted beam error
            below $10^{-5}$\,m & \raggedright the $50$ frames of highest $R_t$ \tabularnewline
        $\bolt$ & $R_t$ & \raggedright frames whose $R_t$ carries the success bonus, i.e.\
            $\|s_t-s_W\|\le 15$\,px & \raggedright as on anchored data \tabularnewline
        $\interferobot$ & $R_t$ & \raggedright the frame at $s_W$ each episode is collected from
            & \raggedright the $50$ frames of highest $R_t$ \tabularnewline
        $\optiland$ & $R_t$ & \raggedright the frame at $s_W$ each episode is collected from
            & \raggedright the $50$ frames of highest $R_t$ \tabularnewline
        $\lighttunnel$ & $R_t$ & \raggedright the frame at $s_W$ each episode is collected from
            & \raggedright not run \tabularnewline
        \bottomrule
    \end{tabular}
    \caption{Reward and frames of $\Ls_{\mathrm{tgt}}$ per environment.}
    \label{tab:target-frames}
\end{table}

\paragraph{Model-free baselines}

IQL and TD3+BC run in \texttt{d3rlpy}~\citep{d3rlpy} with its default hyperparameters, except
$\gamma=0.5$, chosen on the $\cheetah$ vector from $\{0.99,0.8,0.5\}$ since an episode has $T=10$
steps, and z-scored rewards for IQL. On images they read the frame through the keypoint encoder of
AC-WM, as the convolutional trunk of \texttt{d3rlpy} does not learn $\bolt$. The window is $k=1$,
on $\optiland$ $k=10$. Training runs for $2\cdot10^5$ gradient steps in Figure~\ref{fig:sota-beam}
and until an in-environment evaluation of $20$ episodes has plateaued in
Figure~\ref{fig:main-offline-grid}; the reported model is the best evaluated checkpoint. On random
data, where no episode starts at the target, $\Ls_{\mathrm{tgt}}$ of AC-WM contracts the $50$
frames of highest reward to the origin.

\begin{table}[ht]
    \centering
    \small
    \begin{tabular}{ll}
    \toprule
    method & setting \\
    \midrule
    IQL & $\gamma=0.5$, reward z-scored \\
    TD3+BC & $\gamma=0.5$ \\
    MOPO & rollout horizon $5$, penalty coefficient $0.5$, $\gamma=0.5$ \\
    COMBO & rollout horizon $5$, conservative weight $5$, $\gamma=0.5$ \\
    \bottomrule
\end{tabular}

    \caption{Settings of the offline baselines of Figure~\ref{fig:sota-beam} that deviate from
    the defaults of their implementations.}
    \label{tab:offline-baselines}
\end{table}

\paragraph{Model-based baselines}

MOPO and COMBO run in
OfflineRL-Kit\footnote{\url{https://github.com/yihaosun1124/OfflineRL-Kit}} with $\gamma=0.5$ for
$3\cdot10^5$ gradient steps; Table~\ref{tab:offline-baselines} lists the settings that deviate
from the defaults.

TD-MPC2 runs with the official code, its $5$M-parameter preset and planning horizon $3$ for
$3\cdot10^5$ transitions on the $k$ most recent frames; its curve is its own evaluation during
training, $10$ episodes every $10^4$ transitions. The online AC-WM starts from $500$ random-walk
episodes and collects in rounds of growing size with the current model as controller and a
random action with probability $0.1$; after every round a fresh model is trained on the whole
buffer with the offline recipe, anchored on the frames with reward at least $C$, that is, with
states in $\mathcal{T}_C$, or on the $50$ frames of highest reward if fewer reach $C$, and
evaluated on $100$ episodes.

\subsection{Active alignments of lens systems (\texorpdfstring{$\optiland$}{LensAlignment})}\label{sec:env-optiland}

\begin{figure}[ht!]
    \centering
    \begin{subfigure}[t]{0.333\textwidth}
        \centering
        \includegraphics[height=0.14\textheight]{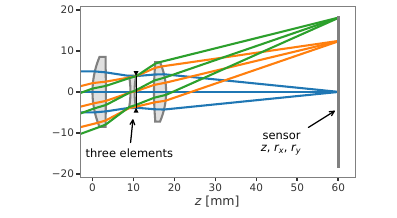}
        \subcaption{The undisturbed system.}
    \end{subfigure}%
    \hfill
    \begin{subfigure}[t]{0.666\textwidth}
        \centering
        \begin{tikzpicture}
            \node[inner sep=0pt] (w1)
                {\includegraphics[height=0.14\textheight]{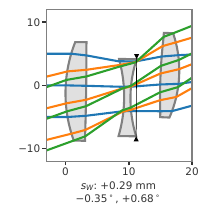}};
            \node[inner sep=0pt, anchor=west] (w2) at ([xshift=0.04\linewidth]w1.east)
                {\includegraphics[height=0.14\textheight]{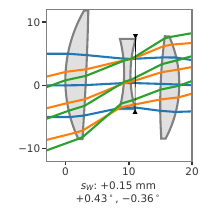}};
        \end{tikzpicture}
        \subcaption{Two contexts with random defects.}
    \end{subfigure}
    \caption{The Cooke triplet of $\optiland$, ray-traced at three field angles: (a) the
    undisturbed system and (b) two random defects.}
    \label{fig:optiland-triplet}
\end{figure}

This environment is an alignment task of a Cooke triplet, built with the \texttt{optiland}
library~\citep{optiland}. Every episode decenters and tilts the three lens elements by a small
random amount, and the latent context $W$ encodes that defect
(Figure~\ref{fig:optiland-triplet}). The task is to reposition the sensor in the three degrees of
freedom that affect the image, defocus and two tilts, towards a context-dependent optimal pose $s_W$ that the defect displaces. The reward $R(s,W)$ is the \emph{modulation transfer function} (MTF), summed over $18$ field points.
Two observation maps share this reward: those MTF values and a rendered image of a resolution
target. Rendering runs on GPU, but one transition still costs far more time than in the other
simulated environments, so the image observation uses fewer evaluation episodes and fewer datasets.
Learning-based alignment of optics and
accelerators is almost entirely model-free and trained in simulation with a randomized
context~\citep{kain2020cern,relign} or directly on the experiment~\citep{richtmann2025fibre}; the
exceptions that learn a dynamics model and plan with it are an ensemble model for beam
steering~\citep{hirlaender2020} and a model of the adaptive-optics loop that absorbs a
mis-registration between mirror and sensor~\citep{nousiainen2021ao}. Classical active alignment
inverts a \emph{sensitivity table}, a linear map from misalignment to aberration derived from the
nominal design~\citep{kim2007mfr}, and recent work infers the hidden lens tolerances first and then
plans with a known optical model~\citep{hu2025alignment}. 

\begin{figure}[ht!]
    \centering
    \includegraphics[height=0.15\textheight]{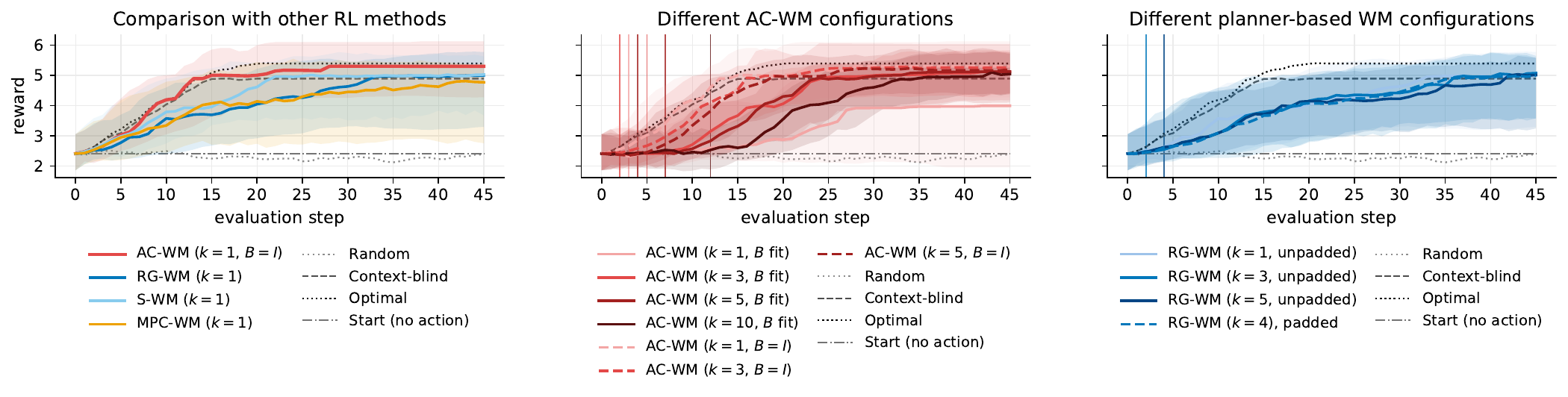}
    \caption{Reward against the evaluation step for $\optiland$ with vector observations.}
    \label{fig:main-convergence-optiland-mtf}
\end{figure}

\begin{figure}[ht!]
    \centering
    \includegraphics[height=0.15\textheight]{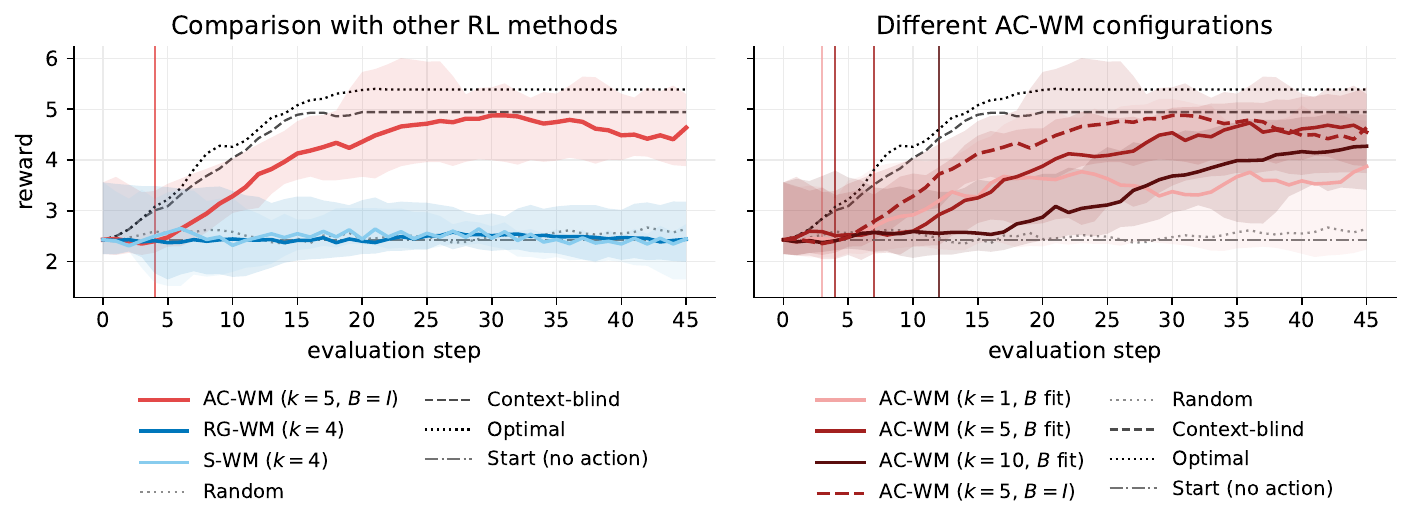}
    \caption{Reward against the evaluation step for $\optiland$ with image observations.}
    \label{fig:main-convergence-optiland-image}
\end{figure}

A disadvantage of datasets anchored at $s_W$ is that they cover little of the position space, even for long trajectories with
$T=60$. We therefore add a drift to the anchored walk, whose direction is resampled every five
steps. The target set $\mathcal{M}_W$ is a single point. Figure~\ref{fig:reward-optiland} shows the reward
landscape, Figure~\ref{fig:main-convergence-optiland-image} the convergence for the image
observation and Figure~\ref{fig:main-convergence-optiland-mtf} for the vector case.
On the MTF vector, AC-WM is best with $k=1$ and $B$ pinned to $I$, and RG-WM and S-WM also beat the
context-blind policy. On the image, no world model scheme other than AC-WM works at all, and AC-WM
itself only barely matches the context-blind policy on average.
The burden this environment puts on the encoder is visible in $k$: the MTF vector
needs only $k=1$ for a policy above context-blind, the image needs $k=5$ and the \texttt{spectral}
encoder with FFT layers.

\begin{figure}[ht!]
    \centering
    \includegraphics[height=0.15\textheight]{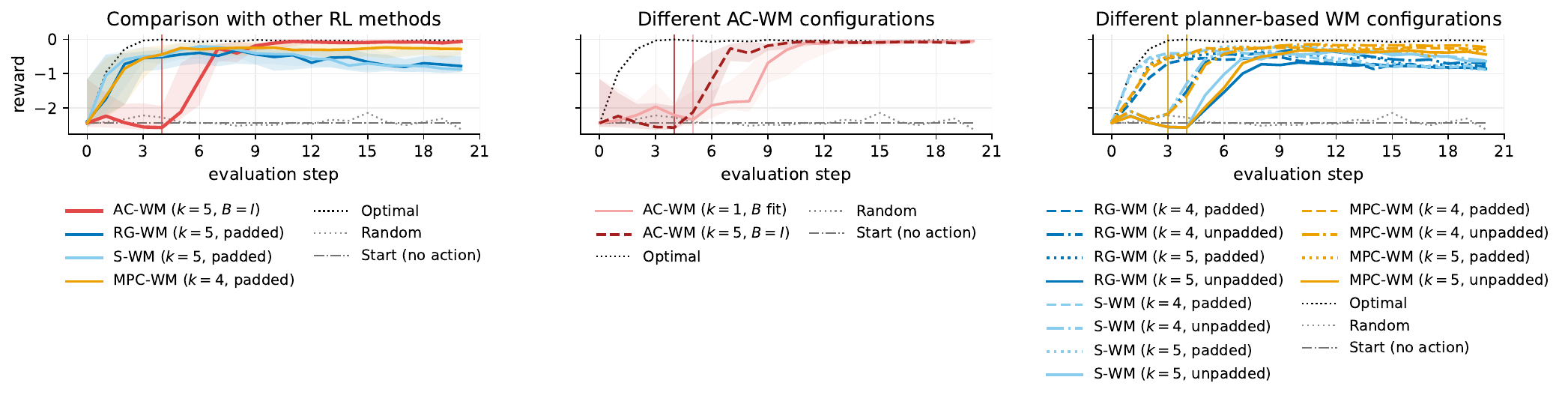}
    \caption{Reward against the evaluation step for $\relign$.}
    \label{fig:main-convergence-relign-image}
\end{figure}

Next, we test our method in another environment modeling lens alignments, which builds on
\texttt{relign}~\citep{relign}. Here, a high-dimensional sensor image
of collimated light sent through a real-world lens system is
rendered with a ray-tracing engine. The actions move the lens in all five
degrees of freedom that affect the image: two decenters $x$ and $y$, the defocus $z$, and two tilts
$R_x$ and $R_y$.
The lens geometry itself is not perturbed in this experiment, so the optimal pose $s_W$ is the same
for every context and $\mathcal{M}_W$ is a single point. The context only distorts the actuation
through the dynamics function $f$,
which is sampled anew in each episode. Additionally, each episode randomizes the latent start
position.
The observation is the rendered $400\times 400$ sensor image, and the reward is built from
slanted-edge MTF values at $4$ field positions and the offset of the target from the image center, with maximum
$0$.
We collect an anchored dataset of $800$ trajectories, where half of the
trajectories
have step size $\alpha=0.5$ and length $T=40$ and the other half $\alpha=0.1$ and $T=10$.
All world models use the \texttt{spectral} encoder.
Unlike AC-WM, the planner-based schemes cannot cope with the two action regimes in the dataset, and their
offline training is highly unstable. Only adding a parameter-free layer normalization stabilizes the training.
Figure~\ref{fig:main-convergence-relign-image} shows the convergence, where every configuration is
trained with three seeds and evaluated on the same $12$ seeded episodes.

\subsection{Particle accelerator beam alignment (\texorpdfstring{$\cheetah$}{BeamAlignment})}\label{sec:env-cheetah}

This environment is the ARES Experimental-Area transverse beam-tuning task, a simplified port
of~\cite{particle_accelerator} simulated with the differentiable beam-dynamics library
\texttt{cheetah}~\citep{cheetah}. The agent steers quadrupole magnets and steering correctors along
a short beamline to focus and center an incoming charged-particle beam on a diagnostic screen. The
context $W$ encodes that incoming beam's centroid and width, drawn fresh every episode and observed
only through their effect on the measured beam.
\citet{kaiserReinforcementLearningtrainedOptimisers2024} compare reinforcement learning against
Bayesian optimization on this task.
The reward is built from the beam vector, the measured beam's centroid and width in the two
transverse axes. It is a weighted sum of the logarithm of the beam's width and the logarithm of the
distance between its centroid and the desired beam. That distance is the \emph{beam error} and is
measured in millimeters. In this environment, episodes do not terminate on success and thus we
additionally measure the capability to hold on target, denoted \emph{final beam error}.

As the positions of $5$ magnets are evaluated on $4$ beam parameters, the target set
$\mathcal{M}_W$ is one-dimensional and an $R$-anchored action-coordinate system must have rank
$\ell=d-1=4$. We nevertheless test several settings: $\ell=5$ with fitted and with pinned $B$, and
$\ell=4$ with a fitted $\hat B\in\R^{4\times 5}$. The observation is either the rendered screen image or the
vector of magnet settings and measured beam parameters.

\begin{figure}[ht!]
    \centering
    \includegraphics[height=0.15\textheight]{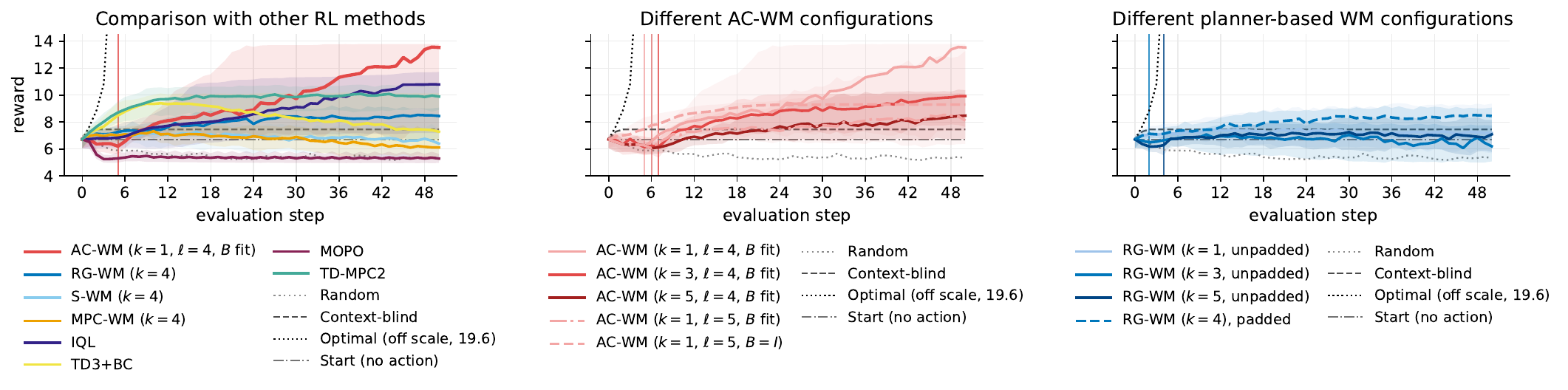}
    \caption{Reward against the evaluation step for $\cheetah$ with vector observations.}
    \label{fig:main-convergence-cheetah-beam}
\end{figure}

\begin{figure}[ht!]
    \centering
    \includegraphics[height=0.15\textheight]{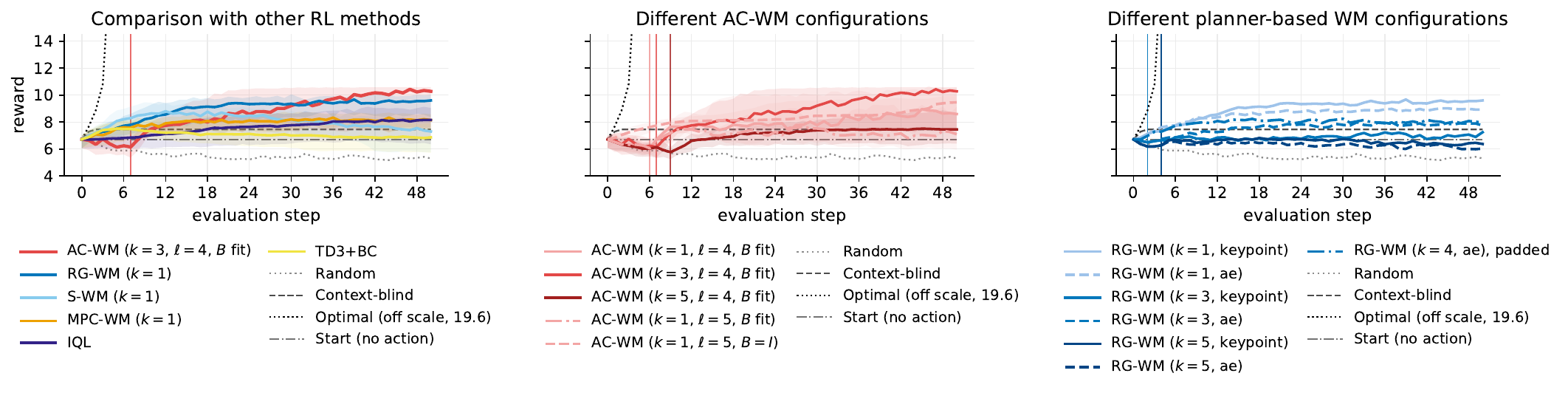}
    \caption{Reward against the evaluation step for $\cheetah$ with image observations.}
    \label{fig:main-convergence-cheetah-image}
\end{figure}

Figure~\ref{fig:main-convergence-cheetah-beam} and Figure~\ref{fig:main-convergence-cheetah-image}
show the results for vector and image observations, respectively. In both plots, the theoretical
optimal reference lies above the plotted range due to the logarithmic scale.

We further ablate the step size $\alpha$ of the anchored data collection by training the best
AC-WM configuration on datasets collected at varying $\alpha$ (Table~\ref{tab:cheetah-afix}), and
we vary the dimensionality of the target set $\mathcal{M}_W$ (Table~\ref{tab:cheetah-wide}) in a
controlled way by
freezing one actuator at an optimal value, which turns $\mathcal{M}_W$ from a one-dimensional curve
into a single point.

\begin{figure}[ht!]
    \centering
    \includegraphics[width=\linewidth]{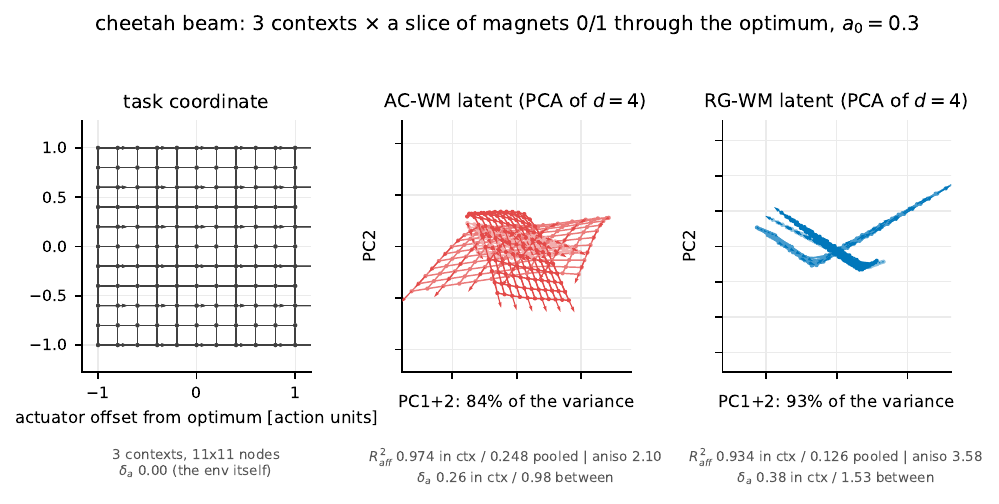}
    \caption{Visualizations of learned embeddings of AC-WM and RG-WM for different contexts in $\cheetah$.}\label{fig:latent-geometry-cheetah}
\end{figure}

Finally, Figure~\ref{fig:latent-geometry-cheetah} shows, for AC-WM and RG-WM, the learned embedding
of a two-dimensional slice of magnet settings through the optimum, for three contexts. The AC-WM
panels are consistent with a $4$-dimensional lattice centered at the origin, which the PCA
embedding projects onto a plane.

\begin{table}[ht!]
    \centering
    \small
    \begin{tabular}{rrrr}
        \toprule
                step $\alpha$ & seeds & final [mm] & best [mm] \\
        \midrule
                0.1 & 3 & 0.0639 & 0.0299 \\
                0.3 & 3 & 0.0024 & 0.0023 \\
                0.6 & 3 & 0.0041 & 0.0026 \\
                1.0 & 3 & 0.0330 & 0.0210 \\
        \bottomrule
    \end{tabular}
    \caption{Ablation for step size $\alpha$ at $n=1500$ episodes ($30$ evaluation steps).}
    \label{tab:cheetah-afix}
\end{table}

\begin{table}[h]
    \centering
    \small
    \begin{tabular}{llccccc}
        \toprule
        observation & actuators & latent $\ell$ & $\hat B$ & final [mm] & best [mm] & $\sigma_{\min}(\hat B)$ \\
        \midrule
        beam  & $5$ & $5$ & $5\times5$ & $0.110$ & $0.038$ & $0.10$ \\
        beam  & $4$ (one frozen) & $4$ & $4\times4$ & $0.015$ & $0.013$ & $0.23$ \\
        beam  & $5$ & $4$ & $4\times5$ & $0.011$ & $0.007$ & $0.26$ \\
        image & $5$ & $5$ & $5\times5$ & $0.089$ & $0.035$ & $0.10$ \\
        image & $4$ (one frozen) & $4$ & $4\times4$ & $0.023$ & $0.013$ & $0.17$ \\
        image & $5$ & $4$ & $4\times5$ & $0.040$ & $0.021$ & $0.24$ \\
        \bottomrule
    \end{tabular}
    \caption{Ablation on target set dimensionality. No-action reference $0.185$\,mm.}
    \label{tab:cheetah-wide}
\end{table}

\subsection{Interferometer alignments (\texorpdfstring{$\interferobot$}{Interferobot})}

This environment is \texttt{gym\_interf}~\citep{interferobot}, which implements the
interferometer-alignment task of~\citet{makarenkoAligningOpticalInterferometer2022}. The task is to
overlap a reference beam with a second beam on a camera by controlling two mirrors, with one $x$
and one $y$ screw each, and one telescope lens mount $m$.
The image observation comes from a piezo scan over the relative phase in $[0, 2\pi]$, yielding a stack of $16$
interference images at different phases. The scan starts at a random phase, so the fringes shift from
scan to scan, while the local fringe contrast, spacing and direction are invariant to that shift.
The vector observation holds $s$ together with hand-engineered geometric properties of the fringe
pattern, among them beam radius and curvature.

For a position $s=(x_1, x_2, y_1, y_2, m)$, the fringe \emph{visibility} $V(s)\in[0,1]$ of that
scan states how completely the two beams interfere, with $V(s)=1$ for perfect alignment. The reward
is $R(s,W) := V(s) - \log(1-V(s))$ as in~\citet[Equation~4]{interferobot}.
The target set $\mathcal{M}_W$ is a single point $s_W$, the position where the two beams overlap
perfectly.
The logarithmic term rewards only a high-quality final alignment and concentrates the reward mass
in a small region around the optimum (Figure~\ref{fig:reward-interferobot}), which makes this task
a particularly hard one. Data collection therefore uses actions from $\alpha\cdot\mathcal{A}$ with
$\alpha=0.05$.
The per-episode context $W$ is a calibration of the actuators, which rescales how far a given
action moves the optics and shifts $s_W$.

\begin{figure}[ht!]
    \centering
    \includegraphics[height=0.15\textheight]{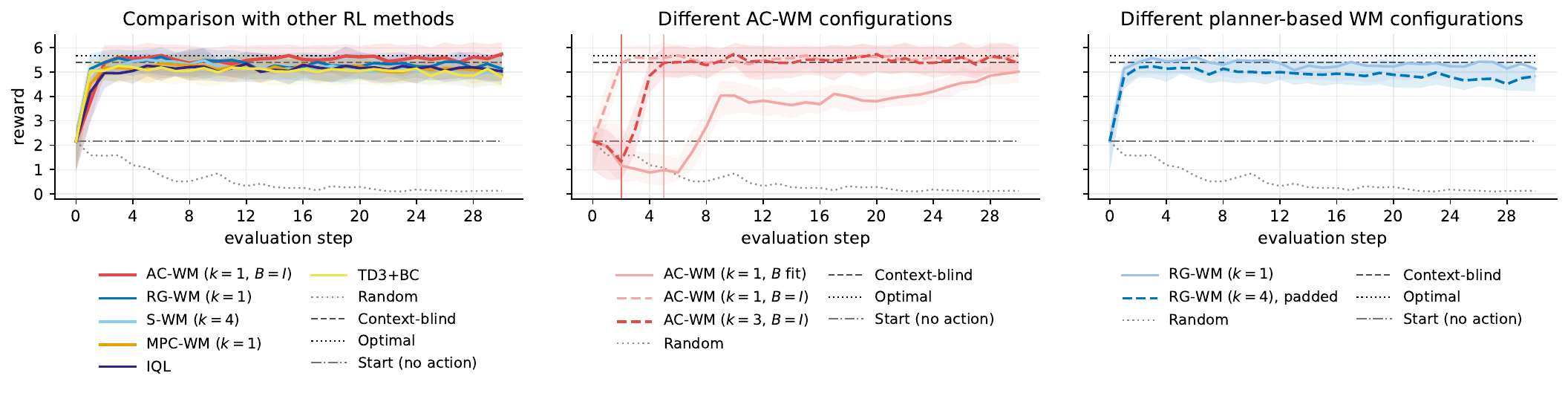}
    \caption{Reward against the evaluation step for $\interferobot$ with vector observations.}
    \label{fig:main-convergence-interferobot-state}
\end{figure}

\begin{figure}[ht!]
    \centering
    \includegraphics[height=0.15\textheight]{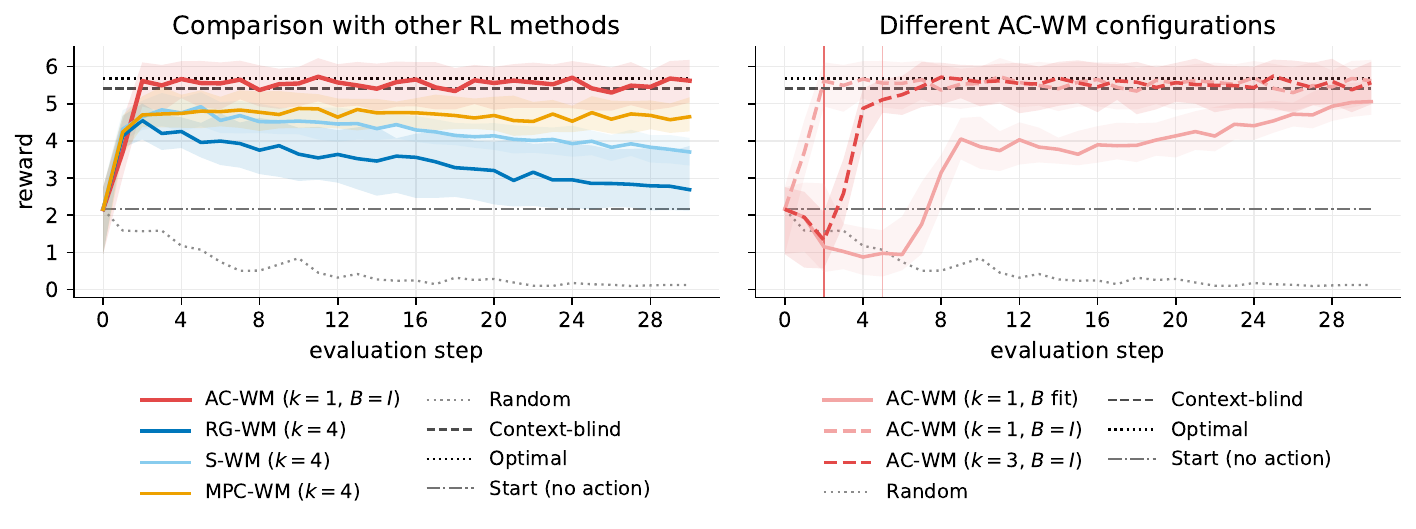}
    \caption{Reward against the evaluation step for $\interferobot$ with image observations.}
    \label{fig:main-convergence-interferobot-image}
\end{figure}

Figure~\ref{fig:main-convergence-interferobot-state} and
Figure~\ref{fig:main-convergence-interferobot-image} show the results for vector and image
observations, respectively. In both figures, context-blind and optimal policies are
represented by their median final performance over $100$ episodes,
due to high fluctuations in the reward from step to step. AC-WM uses $\ell=5$ and is best
with $k=1$ and $B$ pinned to $I$, where it reaches the optimum on the vector observation and on the
image alike.

The dimension and the shape of the observation invite encoders beyond those of
Table~\ref{tab:grid-configs}, and we also test one built on the parameter-free demodulation
standard in phase-shifting interferometry. It improves individual configurations, in particular
AC-WM with fitted $B$, but never reaches the best results. On the image observation, the
\texttt{sharpness} encoder is best for AC-WM and the \texttt{keypoint} encoder for the other
planners.
The best planner-based world models come close to the optimum on the vector observation, though
they stay below context-blind. On the image, they improve on the starting reward, but all stay
below context-blind.
They improve when the optimization over the prediction horizon is restricted to
$\alpha\cdot\mathcal{A}$ with $\alpha=0.05$, the action set of the data collection.

\subsection{Camera tuning in a light tunnel (\texorpdfstring{$\lighttunnel$}{LightTunnel})}\label{sec:env-lighttunnel}

\begin{figure}[ht!]
    \centering
    \begin{subfigure}[t]{0.49\textwidth}
        \centering
        \includegraphics[width=\linewidth]{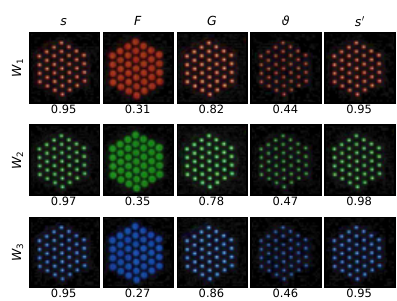}
        \subcaption{Effect of actions and context.}
        \label{fig:lighttunnel-coordinates}
    \end{subfigure}
    \hfill
    \begin{subfigure}[t]{0.49\textwidth}
        \centering
        \includegraphics[width=\linewidth]{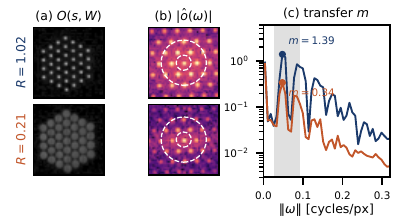}
        \subcaption{How $R$ is read off a single frame.}
        \label{fig:lighttunnel-recipe}
    \end{subfigure}
    \caption{Mechanics within $\lighttunnel$.}
\end{figure}

This environment is implemented within the light tunnel of the Causal Chambers~\citep{lighttunnel}, a physical device in
which a camera looks down a tube at a hexagonal array of light-emitting diodes, through two linear
polarizers. All experiments run on that device. The task is to image the array sharply at a
prescribed brightness. The state is the camera focus $F$, the sensor gain $G$, both discretized
into $64$ steps, and the angles $\theta_1$ and $\theta_2$ of the two polarizers. Actions apply
increments to each of these four axes, so the dynamics is fully actuated and reversible with $d=4$.
The context $W$ is the color of the LED array, drawn every episode and set at the diodes. The
observation is a single camera frame $O(s, W)\in\{0,\ldots,255\}^{N\times N\times 3}$.
Figure~\ref{fig:lighttunnel-coordinates} shows the effect of each action for three contexts.

Every episode draws a random color and sets the actuators to a uniformly random position
$s=(F, G,\theta_1,\theta_2)$. The reward $R(s, W)$ is computed from $O(s,W)$ alone. Let
$o := O(s, W)$, let $\bar o\in \R^{N\times N}$ be its average over the three color channels and
let $\hat o$ be the discrete Fourier transform of $\bar o$. Then
$L(s, W) := \frac{1}{N^2}\sum_{x}\bar o(x)$ is the mean intensity and
$m(s, W) := \frac{2}{\hat o(0)}\max_{\|\omega\|\in\mathcal{B}}\bigl|\hat o(\omega)\bigr|$
is the modulation transfer at the lattice frequency, where
$\mathcal{B} := [0.03, 0.09]$ in cycles per pixel is the radial band that brackets it.
The level $L$ is the exposure, the light the frame received: the color sets how much the diodes
emit, and the gain and the polarizer pair scale it on the way to the sensor (see Figure~\ref{fig:lighttunnel-recipe}).
The transfer $m$ measures sharpness as the fraction of the array's own contrast that survives the
imaging. Defocus smears the diodes into the gaps between them and collapses $m$, while the ratio to
the mean level makes $m$ indifferent to how much light the frame received. With these, the reward
is
\begin{equation}
    R(s, W) := \frac{m(s, W)}{m^\ast}\exp\Bigl(-\beta \log^2\frac{L(s, W)}{L^\ast}\Bigr),
\end{equation}
where $m^\ast$, $L^\ast$ and $\beta$ are global calibration constants chosen so that $R$ is bounded
by $1$ and spreads over the position space.

The target set $\mathcal{M}_W$ is a two-dimensional surface, so an $R$-anchored action-coordinate
system of $\lighttunnel$ has rank $\ell = 2$. The first direction of $\mathcal{M}_W$ turns the two
polarizers together: by Malus' law, only the angle difference $\vartheta=\theta_1-\theta_2$ affects
the camera image. The second trades $\vartheta$ against $G$, as a change of $\vartheta$ can be
compensated by an adjustment of the gain. Figure~\ref{fig:reward-lighttunnel} shows their non-linear
interplay in the reward landscape.

\begin{figure}[ht!]
    \centering
    \includegraphics[width=\textwidth]{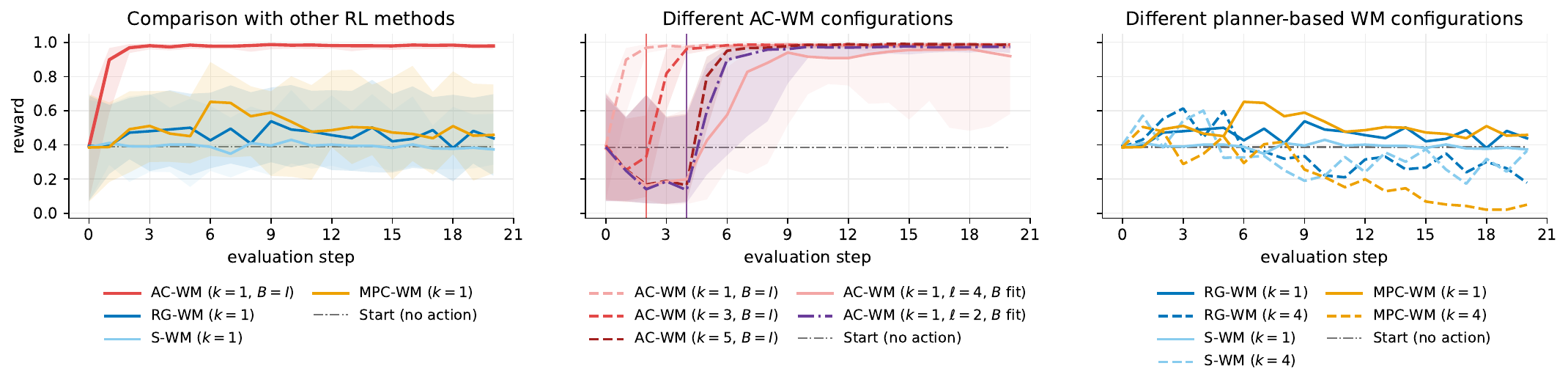}
    \caption{Reward against the evaluation step for $\lighttunnel$. }
    \label{fig:main-convergence-lighttunnel}
\end{figure}

The experiments run on the real device, so we collect a single anchored image dataset of $150$
episodes with $T=20$ steps each. Figure~\ref{fig:main-convergence-lighttunnel} shows the results.
For AC-WM we test $\ell=4$ with $B=I$ under varying $k$, and $\ell\in\{2,4\}$ with a fitted $B$. All these
configurations reach the optimum and differ essentially in the number of steps they need: once the probing
phase is over, all of them converge at nearly the same speed. 

We can observe that for a fitted $B$, AC-WM with $\ell=2$ performs better than with
$\ell=4$, exactly as our theory predicts. 
Nevertheless, we observe that AC-WM with $\ell=4$ and $B=I$ performs equally well,
although an $R$-anchored action-coordinate system must have rank $d-\dim(\mathcal{M}_W)=2$, implying
that the learned coordinate system may not be $R$-anchored.

\begin{figure}
    \centering
    \includegraphics[width=\textwidth]{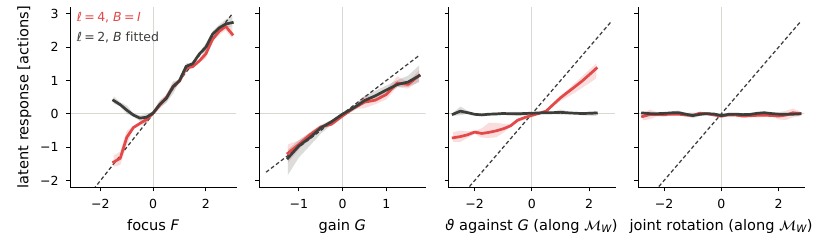}
    \caption{Response of the learned embedding of AC-WM using $\ell=2$ and $\ell=4$ to important actuator
    directions.}\label{fig:lighttunnel-latent-response}
\end{figure}

To analyze the learned embedding in more detail, we collect another dataset on the real device.
For each of three contexts $W$, we place the actuators at the $81$ positions $f(s_W, Da, W)$ with
$a\in\{-1,0,1\}^4$, where $D$ is the diagonal matrix of the step sizes of the four actuators. For
each context individually, we then fit a matrix $J_W\in\R^{4\times 4}$ and an offset
$c_W\in\R^4$ with $e_\theta(O(f(s_W,Da,W),W))\approx J_Wa+c_W$ by least squares. A full
action-coordinate system with $B=I$ would yield $J_W=I$. For AC-WM with $\ell=4$ and $B=I$, the
singular values $\sigma_1\ge\dots\ge\sigma_4$ of $J_W$, averaged over three seeds, instead satisfy
$\sigma_1\in[0.84,1.06]$, $\sigma_2\in[0.82,0.87]$, $\sigma_3\in[0.39,0.64]$ and
$\sigma_4\le 0.01$ over the three contexts. Let $v_1,\dots,v_4$ be the corresponding right
singular vectors. The plane spanned by $v_1$ and $v_2$ is nearly identical across contexts. It
consists of the focus $F$ and of the direction in which the sensor gain $G$ changes. These are the two directions transverse to
$\mathcal{M}_W$ and hence the coordinates of an $R$-anchored system of rank~$2$. The vectors
$v_3$ and $v_4$ are nearly identical across contexts as well and span the directions of
$\mathcal{M}_W$: $v_3$ opens the relative angle and raises $G$, that is, it trades
$\vartheta$ against $G$, and $v_4$ turns both polarizers by the same amount, which leaves
$\vartheta$ and hence the image unchanged. Figure~\ref{fig:lighttunnel-latent-response} visualizes
the individual responses 
$e_\theta(O(f(s_W,a,W),W))$ if actions in these directions are applied.
Consequently, AC-WM with $\ell=4$ and $B=I$ learns an equivalent
action-coordinate system of rank~$2$ as its two dominant directions, although it is not
constrained to do so, and resolves one further direction along $\mathcal{M}_W$.

\subsection{Bolt positioning (\texorpdfstring{$\bolt$}{SpheroEnv})}\label{sec:bolt-details}

\begin{figure}[ht!]
    \centering
    \hfill
    \begin{subfigure}[b]{0.28\textwidth}
        \centering
        \includegraphics[trim={0 0 0 100.00bp},clip,height=0.15\textheight]{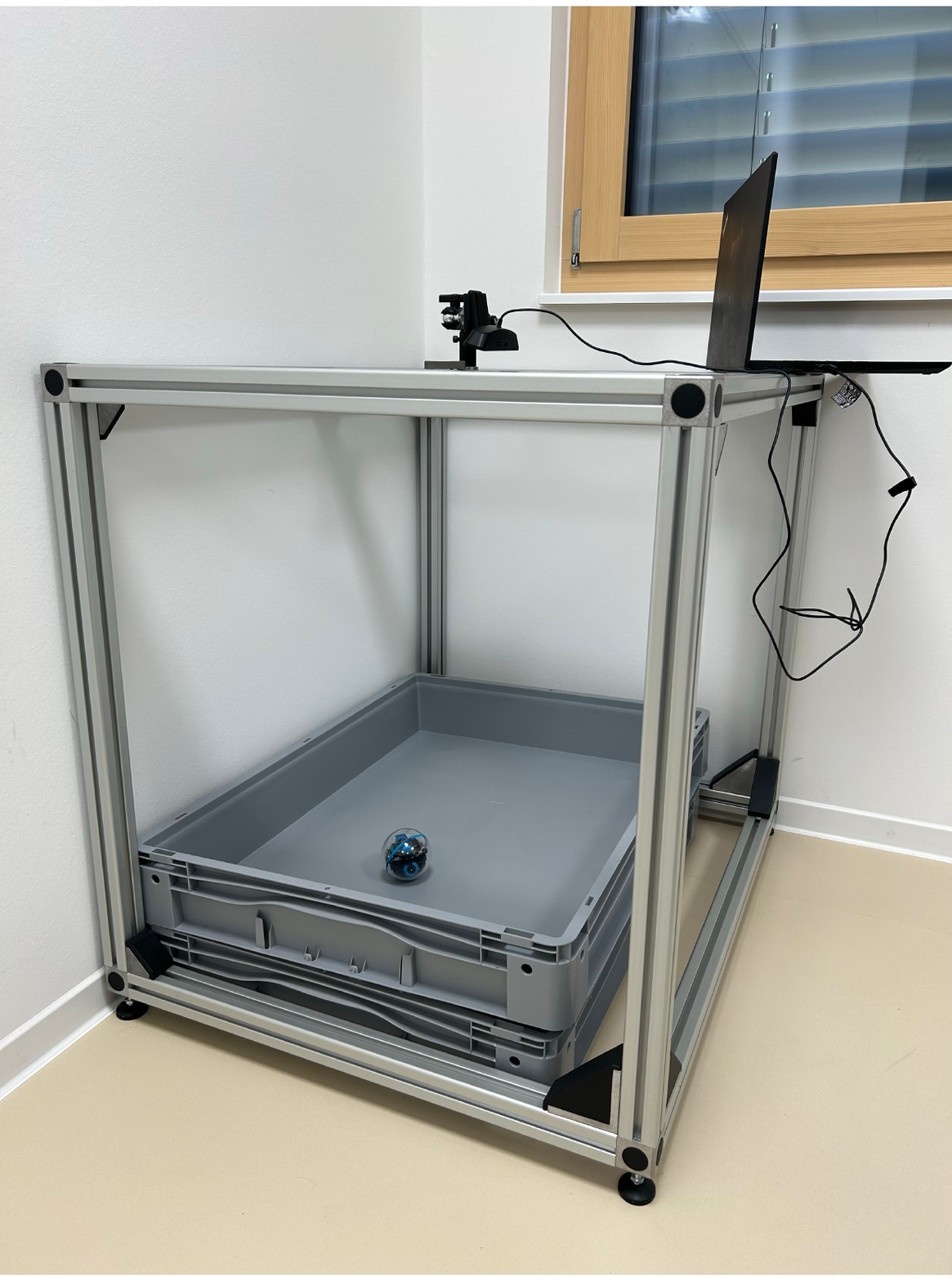}
        \caption{Hardware setup.}
        \label{fig:bolt-hardware}
    \end{subfigure}
    \hfill
    \begin{subfigure}[b]{0.60\textwidth}
        \centering
        \includegraphics[height=0.15\textheight]{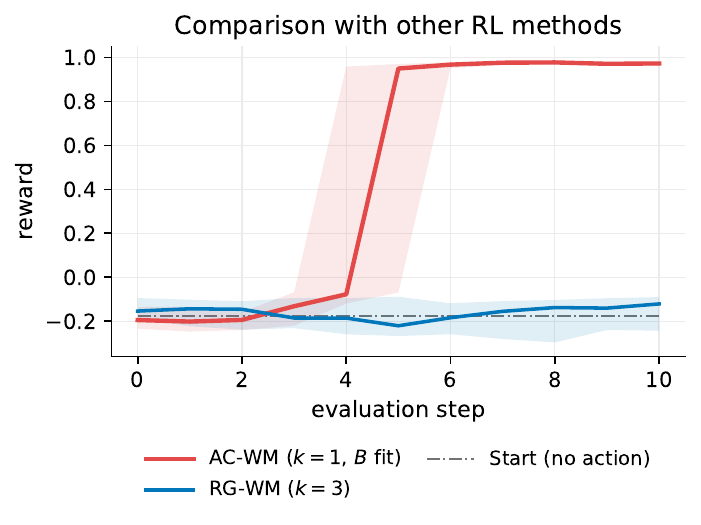}
        \caption{Reward against the evaluation step for the physical $\bolt$.}
        \label{fig:main-convergence-bolt-real}
    \end{subfigure}
    \caption{The physical $\bolt$ bench.}
\end{figure}

This environment follows the setup of~\citet{siffl_rlive}. The task is to navigate a rolling-ball
robot, a Sphero BOLT+, to a target $s_W$ in a planar area $\mathcal{P}=[0,1]^2$ using only RGB
camera observations, into which both the ball and the target are rendered
(Figure~\ref{fig:bolt-hardware}). For the ground-truth position $s\in\mathcal{P}$ of the ball and a
target $s_W$ drawn uniformly at random in each episode, the reward is $R(s,W)=-\|s-s_W\|$, with a
bonus for landing within a tolerance $C$ of the target. We refer to~\citet{siffl_rlive} for further
details.

On real hardware, the robot moves relative to its own coordinate system, which is fixed within an
episode and need not agree with the arena's. The distortion between the two systems and the target
$s_W$ form the per-episode context $W$, which a world model must identify from the probing part of
a trajectory instead of reading it off a frame. The SAPIEN simulation also offers an easier variant
in which the robot's coordinate system is aligned with the arena's.

\begin{figure}[ht!]
    \centering
    \includegraphics[height=0.15\textheight]{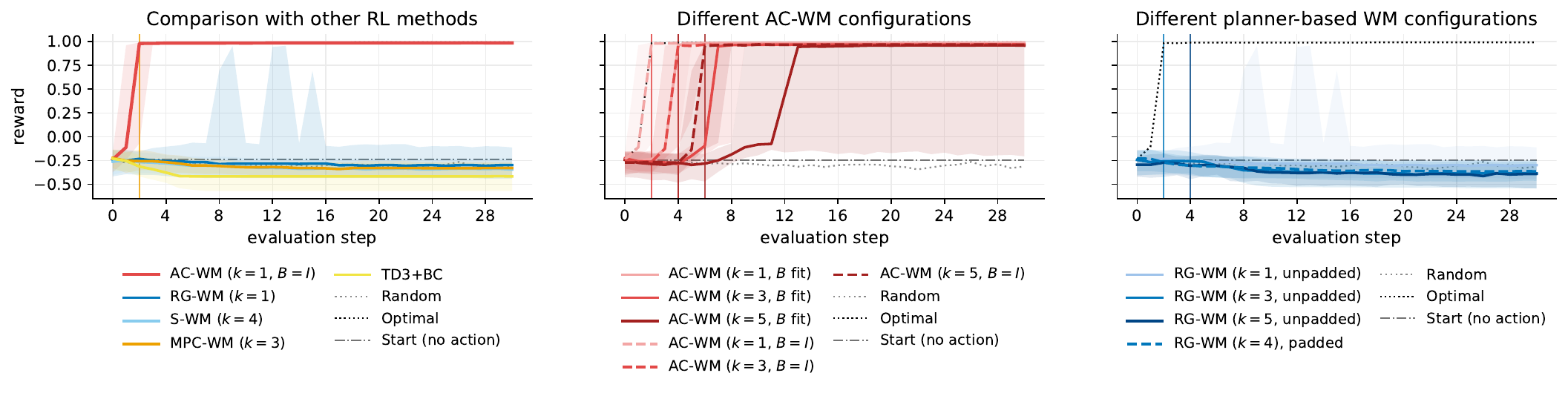}
    \caption{Reward against the evaluation step for $\bolt$ (simulation) in absolute coordinates.}
    \label{fig:main-convergence-bolt-abs}
\end{figure}

\begin{figure}[ht!]
    \centering
    \includegraphics[height=0.15\textheight]{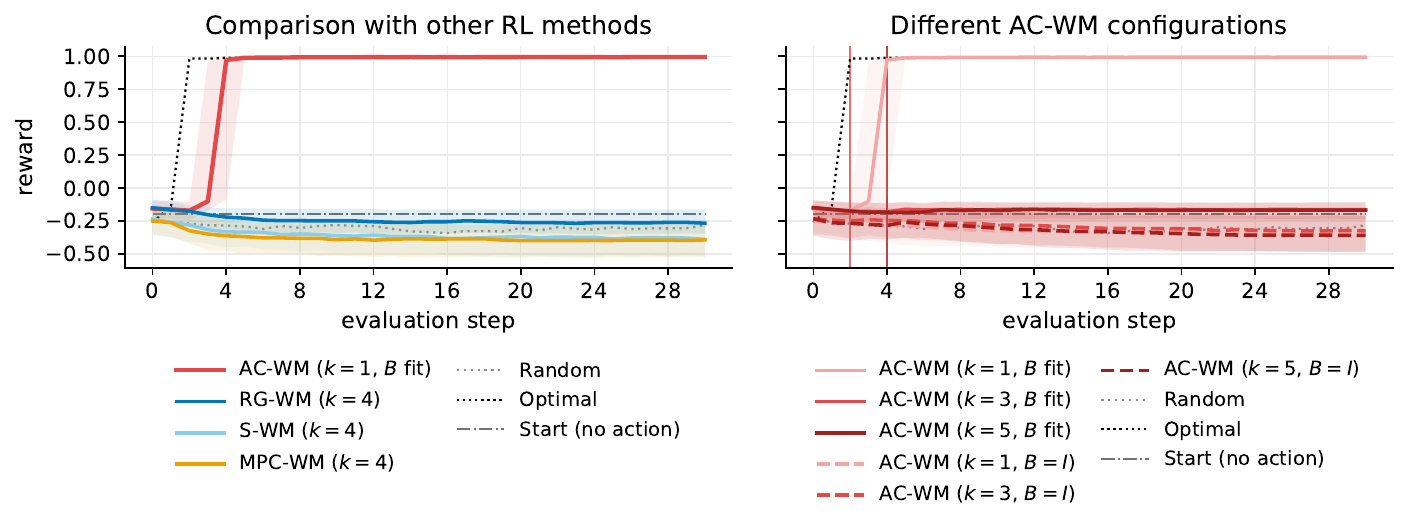}
    \caption{Reward against the evaluation step for $\bolt$ (simulation) with context-dependent
    rotated coordinates.}
    \label{fig:main-convergence-bolt-rot}
\end{figure}

\begin{figure}[ht!]
    \centering
    \hfill
    \begin{subfigure}[b]{0.48\linewidth}
        \centering
        \includegraphics[width=\linewidth]{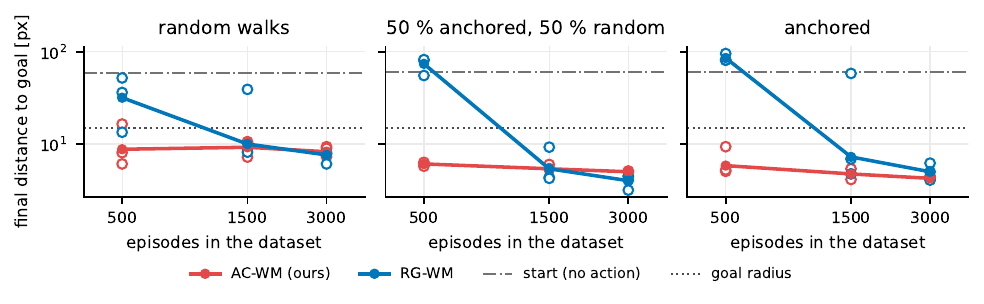}
        \caption{Final distance to the goal, pooled median over $100$ episodes for $3$ seeds,
        against the training-set size and the fraction of anchored episodes.}
        \label{fig:bolt-data-regime}
    \end{subfigure}
    \hfill
    \begin{subfigure}[b]{0.48\linewidth}
        \centering
        \includegraphics[width=\linewidth]{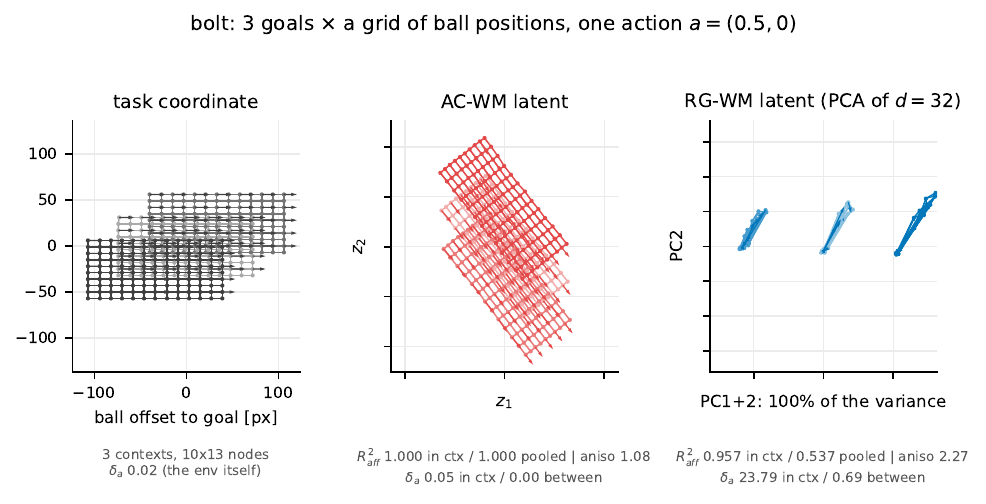}
        \caption{Learned embeddings of AC-WM and RG-WM for different contexts.}
        \label{fig:latent-geometry-bolt}
    \end{subfigure}
    \hfill
    \caption{Data regime and latent geometry on $\bolt$.}
    \label{fig:bolt-data-geometry}
\end{figure}

Figure~\ref{fig:main-convergence-bolt-abs}, Figure~\ref{fig:main-convergence-bolt-rot} and
Figure~\ref{fig:main-convergence-bolt-real} show the results for the two simulated variants and for
the real hardware. Despite careful tuning of the hyperparameters, and even on the easier variant
without distortion, no world model other than AC-WM works at $n=500$ episodes in simulation.
We therefore vary the number of episodes $n$ and the fraction of anchored ones
(Figure~\ref{fig:bolt-data-regime}): at $n=3000$, RG-WM solves the task as well as AC-WM. AC-WM
is best on anchored data and worst on purely random data, and at $n=3000$ the planner overtakes it there. This suggests that AC-WM
learns a globally valid representation from a small number of episodes already.
Figure~\ref{fig:latent-geometry-bolt} supports this: distances in the latent space of AC-WM are
globally consistent, while the latent space of RG-WM is distorted and shows no repeating structure.

The main challenge of this task is that the distortion between the two coordinate systems becomes
visible only through interaction. In the easier variant
(Figure~\ref{fig:main-convergence-bolt-abs}), AC-WM solves the task for every $k$ and whether the
gain is fitted or pinned, with small differences in the number of steps to the optimum that come
from the probing phase. In the harder variant (Figure~\ref{fig:main-convergence-bolt-rot}), AC-WM
works only if $B$ is fitted in every episode, although a realization with $B=I$ and $k=3$ exists.

On real hardware we therefore train the best AC-WM configuration of the harder simulated
variant, and RG-WM with $k=3$ and a longer schedule (Table~\ref{tab:grid-configs}). Data collection on hardware is slow, so the dataset has only $n=150$ episodes of $T=10$
steps (Table~\ref{tab:protocol}). Trained on it, AC-WM solves the task consistently
(Figure~\ref{fig:main-convergence-bolt-real}).

\section{Ablations on assumptions and design choices}\label{sec:abl-theory}

In this section, we study the learning behavior of AC-WM in a controlled way, by breaking one of the
hypotheses of Section~\ref{sec:acs} at a time. We use problem settings of analytic systems
with explicit $f$, $O$ and $R$ in varying dimensionality. 
We consider the noisy observation and reward functions
\begin{align}
    \label{eq:synth-obs}
    O(s, W)&=\tanh\!\big(C\cdot u(s, W) + b\big)+\eta, \qquad \eta\sim\mathcal{N}(0, \sigma_o^2 I) \\
    R(s,W) &= \exp\big(-(\delta(s,W)/\sigma_R)^2\big)
\end{align}
with $u(s, W)\in\R^q$ carrying all context-dependence,
$C\in\R^{3q\times q}$ and $b\in\R^{3q}$ context-independent constants drawn once,
$\delta$ a deviation that vanishes exactly on
$\mathcal{M}_W$, and $\sigma_R$ a normalizing factor. If not stated otherwise, we use
$u(s, W)=s-s_W$ and $\delta(s, W)=\|s-s_W\|$, with $s_W$ the target state of the episode. 
The action set is the box $\mathcal{A}=[-1,1]^d$. Unless stated otherwise, the experiments gather $n=1500$ anchored episodes of length
$T=10$ collected at action scale $\alpha=0.3$, use early stopping with patience $20$ in training,
and $100$ evaluation episodes of $60$ steps at the minimal probing budget over $3$ seeds each
seeding the dataset, the training and the evaluation. 

In most figures, we aggregate performance over evaluation steps, episodes, and seeds.
Here, a single evaluation episode is represented by
the running mean over five consecutive steps of its reward, maximized
over the windows that start in the second half of the evaluation episode. Multiple evaluation episodes are aggregated by the median
over the pooled episodes to get robust statistics.

\subsection{Dynamics with no action-coordinates}\label{sec:abl-nocoords}

In this experiment, we want to understand if AC-WM can solve tasks where the underlying dynamics does
not admit an action-coordinate system.

Let $\mathcal{P}=\R^2$, let $\mathcal{A}=[-1,1]^2$ and define
for $\lambda\in\R$
\begin{equation}
    f_\lambda(s, a, W) := s + \mathrm{Rot}(\lambda s_1)\,A_W\,a , \qquad \mathrm{Rot}(t) := \begin{pmatrix}\cos t & -\sin t\\ \sin t & \cos t\end{pmatrix}
\end{equation}
with an invertible $A_W$ drawn per episode.
Then $f_\lambda$ is smooth and driftless because $\mathrm{Rot}(\lambda s_1)A_W$ is invertible, which also
makes its actuation Jacobian $J(s) = \mathrm{Rot}(\lambda s_1)A_W$ invertible everywhere, so
$f_\lambda$ is fully actuated. For $\lambda = 0$ it is Example~\ref{ex:canonical} and thus
$f_0$ admits a full action-coordinate system.

Next, we show that for $\lambda\neq 0$, it admits no action-coordinate system of any rank. 
Assume otherwise and let $(g, B)$ be one
    of rank $\ell$ and let $b^\top$ be a row of $B$, which is non-zero as $B$ has rank $\ell$.
    By Proposition~\ref{prop:dchart} the corresponding coordinate $g_i$ is smooth with
    $$\nabla g_i(s)^\top = b^\top J^{-1}(s) = c^\top \mathrm{Rot}(-\lambda s_1)$$
    with $c^\top := b^\top A_W^{-1} \neq 0$.
    Then
$\partial_1 g_i = c_1\cos(\lambda s_1) - c_2\sin(\lambda s_1)$ and
    $\partial_2 g_i = c_1\sin(\lambda s_1) + c_2\cos(\lambda s_1)$. Neither depends on $s_2$, so
    $\partial_2\partial_1 g_i = 0$, while on the other hand  $\partial_1\partial_2 g_i = \lambda\,(c_1\cos(\lambda s_1) -
    c_2\sin(\lambda s_1))$. Since $g$ is smooth, both mixed partials must agree, so
    $\lambda\,(c_1\cos(\lambda s_1) - c_2\sin(\lambda s_1)) = 0$ for every $s_1$ and since $c\neq 0$, 
    $\lambda = 0$ follows.

\begin{figure}[ht!]
    \centering
    \includegraphics[width=\textwidth]{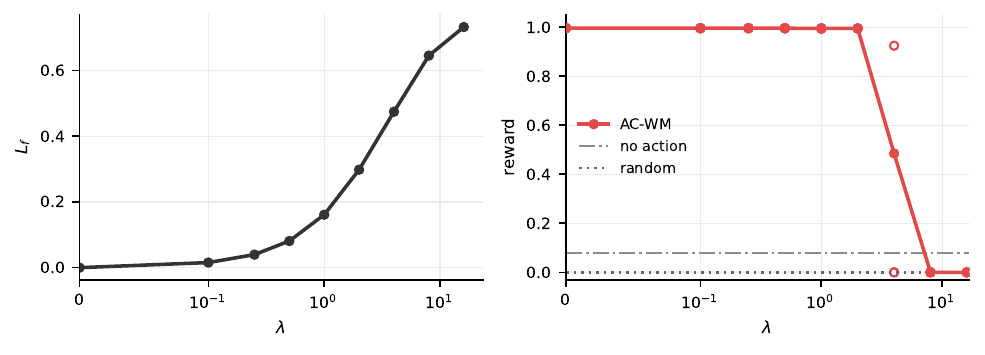}
    \caption{Dependence of AC-WM on existence of action-coordinate systems. \emph{Left:} 
    $L_f$ of~\citet{lift}, computed from the equations of the system and involving no model.
    \emph{Right:} the reward AC-WM reaches.}
    \label{fig:abl-nocoords}
\end{figure}

Yet, no canonical measure of the strength of \emph{not having} an action-coordinate
system exists, as this is a binary property. In our experiment, we use the LPE constant $L_f$ of~\citet[Definition~3.4]{lift}
(Section~\ref{sec:lpe}) as a proxy for this as this is a generalization of reversibility and can be
computed from the equations of the system alone. Figure~\ref{fig:abl-nocoords} sweeps $\lambda$ over
the non-zero range $[0.1, 16]$, about two decades, and shows the performance of AC-WM. There, we see
that AC-WM copes with deviations up to $\lambda=2$, starts to fail at $\lambda=4$, where the three
seeds split, two collapsing and one still near-perfect, and has fully collapsed by $\lambda=8$.

\subsection{Dependence on latent dimension $\ell$}\label{sec:abl-ell}

A crucial hyperparameter of AC-WM is the latent dimension $\ell$ of the encoder, which is the rank
of the $R$-anchored action-coordinate system it is asked to learn. In most applications, we argue that $\ell$ is
known from the physics of the system. Nevertheless, we study the effect of $\ell$ on the performance
of AC-WM in a controlled setting.

Here, we use two systems with $d=3$ actuators, one with a full-rank target coordinate system and one with a
rank-$2$ one, each trained for every feasible $\ell\in\{1,2,3\}$.
The first dynamics is $f(s,a,W)=s+A_Wa$ on $\R^3$, whose anchored system is full and has rank $3$. 
The second dynamics is a three-dimensional extension of Example~\ref{ex:ramp-anchored} with
$h(t)=t^2/2$ and a
second tool at the height $s_3$ and ramp $-\tfrac{2}{3}h$:
\begin{equation}
    f(s,a) := \big(s_1+\alpha a_1,\ s_2+\alpha a_2+h(s_1+\alpha a_1)-h(s_1),\ s_3+\alpha a_3-\tfrac{2}{3}\big(h(s_1+\alpha a_1)-h(s_1)\big)\big) .
\end{equation}
Each tool is asked for a clearance of its own above its ramp, so with the clearances
$c_W\in\R^2$ of the episode the deviation is $\delta(s,W) := \|g(s)\|$ for the pair of clearance
deviations $g(s) := \big(s_2-h(s_1)-c_{W,1},\ s_3+\tfrac{2}{3}h(s_1)-c_{W,2}\big)$. Two of the
three coordinates are hence pinned and the carriage is free, which makes
$\mathcal{M}_W=g^{-1}(0)$ a connected $1$-manifold and $(g,\alpha\,(e_2\ \ e_3)^\top)$ an
action-coordinate system anchored at it of rank $\ell=2$. 

\begin{figure}[ht!]
    \centering
    \begin{subfigure}[t]{0.47\textwidth}
        \centering
        \includegraphics[width=\linewidth]{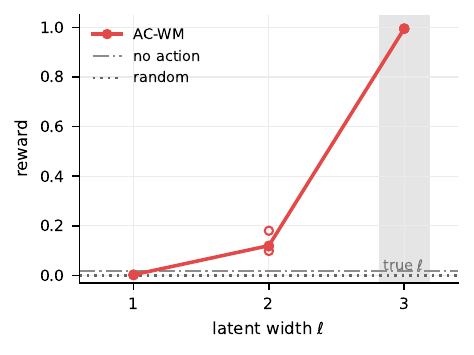}
        \subcaption{Task with $\mathcal{M}_W$ a single point, where the anchored system has rank
        $\ell=3$.}
    \end{subfigure}
    \hfill
    \begin{subfigure}[t]{0.47\textwidth}
        \centering
        \includegraphics[width=\linewidth]{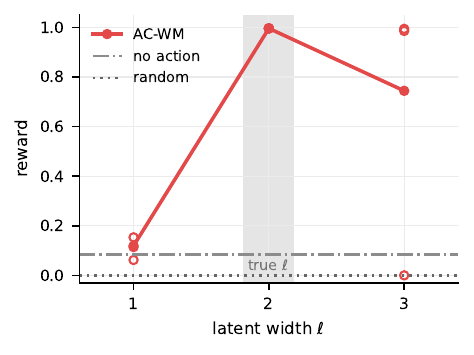}
        \subcaption{Task with $\mathcal{M}_W$ a $1$-manifold in
        $\R^3$, where the system anchored at it has rank
        $\ell=2$.}
    \end{subfigure}
    \caption{The latent width $\ell$ against the rank of the system anchored at
    $\mathcal{M}_W$.}
    \label{fig:abl-rank}
\end{figure}

Figure~\ref{fig:abl-rank} shows the performance of AC-WM when $\ell$ varies for both systems,
showing that the performance of AC-WM is best when $\ell$ matches the true rank of the system, and
degrades when $\ell$ is too small or too large.

\subsection{Dependence on history window $k$}\label{sec:abl-history}

\begin{figure}[ht!]
    \centering
    \includegraphics[width=0.8\textwidth]{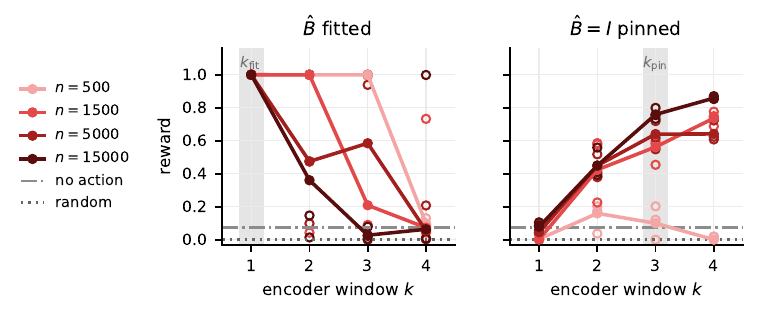}
    \hfill
    \caption{The encoder window $k$ against the amount of data when the gain is fitted or pinned.}
    \label{fig:abl-history-data}
\end{figure}

Next, we study the effect of the history window $k$ on the performance of AC-WM.
We use the canonical system $f(s,a,W)=s+A_Wa$, which is
precisely the setting studied in Proposition~\ref{prop:fitb}, where it is shown that if the gain $B_W$
is fitted per episode, then $k=1$ suffices, whereas if the gain is pinned to $I$, then $k=d+1$ is
required. Here, we use the noise-free observation function $O(s, W)=s-s_W$
and the default deviation $\delta(s, W)=\|s-s_W\|$
with randomized target $s_W$ to make
learning easier and to focus on the effect of $k$ and the gain. All
experiments take place in $d=2$ and we vary $k\in\{1,2,3,4\}$. The results are in
Figure~\ref{fig:abl-history-data}. There, we see that when the gain is fitted, $k=1$ suffices to
obtain the best possible performance, already for a very small amount of data.
Interestingly, the performance degrades when $k$ is increased and even larger amounts of data cannot
prevent this degradation. This is probably due to the fact that this saturation effect in the
latent space blocks efficient interplay between chart and gain. On the other hand, when the gain is pinned to $I$, we see that
learning improves the larger $k$ is, but even at $k=3$, which provides realizability, the
performance is not yet as good as when the gain is fitted. This emphasizes that realizability is not
necessarily learnability: Proposition~\ref{prop:fitb} states that an encoder with window $k=d+1$
exists, not that training finds it from finitely many episodes. The pinned arm has to learn the
inversion of $A_W$ from data, which the fitted arm obtains per episode in closed form
from~\eqref{eq:bhat}.

\subsection{Contributions to anchoring mechanism}\label{sec:abl-anchor}

This section explores the contributions of the loss terms $\Ls_{\mathrm{rad}}$ and
$\Ls_{\mathrm{tgt}}$ to the anchoring mechanism of AC-WM.
We take $f(s, a, W)=s+A_Wa$ and $O$ from~\eqref{eq:synth-obs} with $u(s, W)=s-s_W$ and use
AC-WM with $k=1$ and fit $B$ in every episode, which Proposition~\ref{prop:fitb} shows is
theoretically enough to learn the system. Although using the boxed action space
$\mathcal{A}=[-1,1]^d$ does not give precise radial rewards $\|\cdot\|_{A_W}$, the reward is still
strictly decreasing in $\|s-s_W\|$. The proposition only settles representability: every
translate $(g_W+v, A_W)$ is again an action-coordinate system by Proposition~\ref{prop:gauge}, of
which only $v=0$ is anchored, so the question is which term makes training select that one.
As all other loss terms are invariant under translation, the ablation on $\Ls_{\mathrm{rad}}$ and
$\Ls_{\mathrm{tgt}}$ constitutes a complete ablation of the anchoring mechanism.

\begin{figure}[ht!]
    \begin{subfigure}[t]{\textwidth}
        \centering
        \resizebox{0.9\linewidth}{!}{\includegraphics[width=\textwidth]{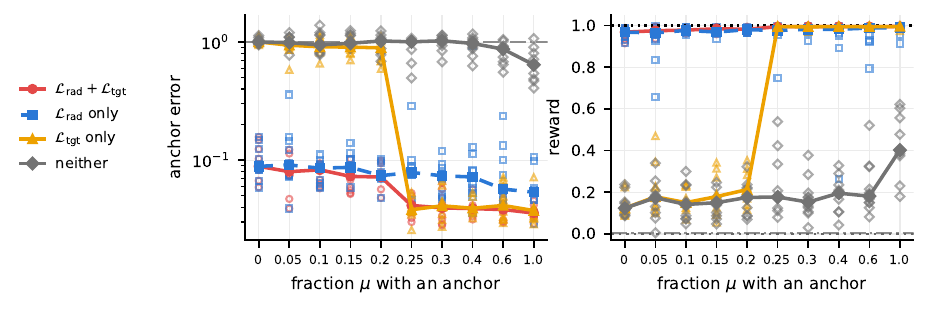}}
        \subcaption{$d=2$.}
    \end{subfigure}
    \begin{subfigure}[t]{\textwidth}
        \centering
        \resizebox{0.9\linewidth}{!}{\includegraphics[width=\textwidth]{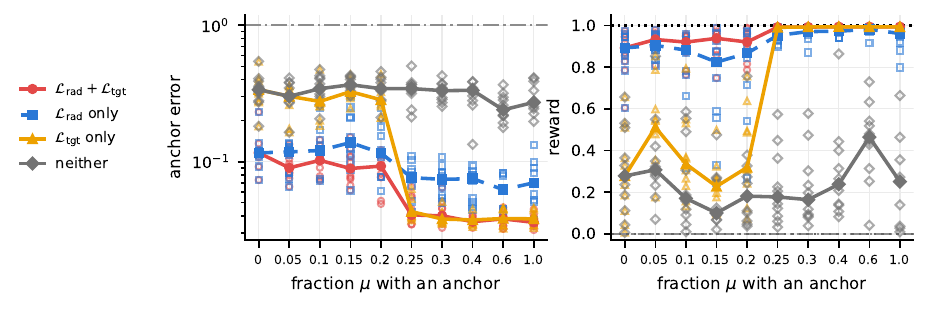}}
        \subcaption{$d=3$.}
    \end{subfigure}
    \caption{Anchoring error and reward over fraction of anchored episodes in dataset.}\label{fig:abl-anchor}
\end{figure}

As the performance of the final policy alone cannot distinguish between a latent that is not
anchored and a model whose training has not converged, we instead measure
how well the anchoring mechanism works by measuring $\|e_\theta(O(s_W, W))\|$ in
the scale of the latent coordinates. As that scale is itself fixed only up to the gauge of
Proposition~\ref{prop:gauge}, we read the number against a reference measured the same way, the
median radius $\|e_\theta(O(s,W))\|$ over reset positions $s$. The quotient of the two is the
\emph{anchor ratio}, the anchor error of Figure~\ref{fig:abl-anchor}.

We train AC-WM with and without $\Ls_{\mathrm{rad}}$ and $\Ls_{\mathrm{tgt}}$ respectively when the
fraction $\mu$ of anchored episodes in the training data varies. Those episodes are collected
anchored, starting at the target and hence carrying a frame for $\Ls_{\mathrm{tgt}}$,
and the remaining $1-\mu$ from a random start displaced by a fixed $c \neq 0$, that is, drawn around
$s_W + c$ and not around the target. Were both regimes centered at $s_W$, the observation
$O(s_W, W)$ would sit at the center of the data, and any bias that puts the latent origin at the
mean of the data would anchor the model for free: the measurement would then report an anchor that
no loss term produced. We run this for $d\in\{2,3\}$ on $500$ collected episodes of length $10$, over ten seeds, and set
$\|c\|$ to one half-width of the reset box. 
Figure~\ref{fig:abl-anchor} shows the result for $d=2$ and $d=3$. Below a threshold of anchored episodes,
$\Ls_{\mathrm{tgt}}$ is inactive and only using it in training does not provide any anchoring. In
these data regimes, the anchoring is essentially carried by
$\Ls_{\mathrm{rad}}$ alone. The term $\Ls_{\mathrm{tgt}}$ unfolds its effect once enough episodes
carry a target frame, boosting the anchoring of the latent coordinates. Interestingly,
here, anchoring seems solely carried by $\Ls_{\mathrm{tgt}}$ with only marginally better anchoring if
both terms are used. Clearly, using neither term introduces invariances in the latent space making effective control
impossible.

\begin{figure}[ht!]
        \centering
        \includegraphics[width=\textwidth]{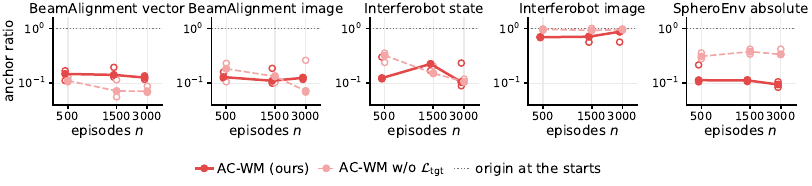}
        \caption{Anchor ratio of AC-WM when trained on random data. The $\bolt$ panel, here and in
        Figure~\ref{fig:main-anchoring-reward}, shows the runs of the random-walk column of
        Figure~\ref{fig:bolt-data-regime} and AC-WM trained without $\Ls_{\mathrm{tgt}}$ in the same
        configuration. There, $\Ls_{\mathrm{tgt}}$ anchors on the states that receive the reward bonus
        instead of the $50$ states of highest reward.}\label{fig:main-anchoring-ratio}
\end{figure}

We also compute the anchor ratio for the environments used in our experiments on random data as
shown in Figure~\ref{fig:main-anchoring-reward}. Here, we use the same trained models, trained with
and without $\Ls_{\mathrm{tgt}}$ on a varying number of random episodes and measure the anchor ratio.
The results of the experiments are shown in Figure~\ref{fig:main-anchoring-ratio} and they reveal
that when anchoring fails, control fails, too.

\subsection{Closed-form heuristics against optimization over action space}\label{sec:abl-controler} 
Section~\ref{sec:inference} calls
$\pi_{\hat B,\varepsilon}$ a heuristic where $\ell<d$, and Remark~\ref{rem:closedform} gives
the program the step-optimal action solves there. 

\begin{figure}[ht!]
    \centering
    \includegraphics[width=\textwidth]{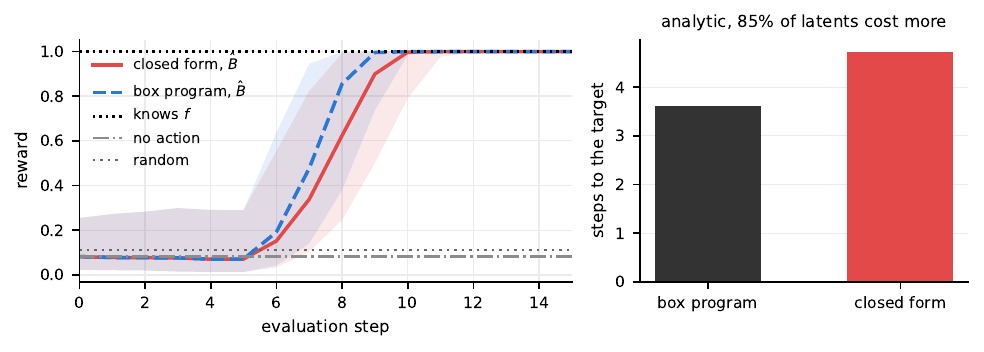}
    \caption{Performance of $\pi^*_{\hat B}$ and $\pi_{\hat B,\varepsilon}$ on an over-actuated
        system with $\ell=2$ and $d=5$.}
    \label{fig:abl-lp}
\end{figure}

We analyze these two policies on a highly over-actuated system, with $d=5$ actuators and $\ell=2$
latent coordinates. Concretely, we use $f(s,a,W)=s+A_W\cdot a$ on $\R^2$, actions from
$\mathcal{A}=[-1,1]^5$ and the deviation $\delta(s,W)=\|s-s_W\|$, where
$A_W := \frac{\alpha}{\|A\|_2}\cdot R_W\cdot A$ with 
$$A := \left(\begin{smallmatrix} 1 & 2 & 4 & 8 & 16\\ 16 & 8 & 4 & 2 &
1\end{smallmatrix}\right)\in\R^{2\times5},$$
the spectral norm $\|\cdot\|_2$ and a rotation $R_W\in\R^{2\times 2}$ drawn uniformly per episode.
Particularly, the context is the pair $(s_W, R_W)$.
An action-coordinate system anchored at $\mathcal{M}_W=\{s_W\}$ is 
$(g_W, A_W)$ with $g_W(s)=s-s_W$. At latent $z$, a step-optimal action is hence a $\|\cdot\|_\infty$-smallest solution of
$A_Wa=-z$, whose solutions form an affine subspace of dimension $d-\ell$, while $\pi_{\hat
B,\varepsilon}$
computes the Euclidean-smallest one. The special shape of $A$ makes the two actions point in very
different directions, as in Remark~\ref{rem:attain}. 
We run the two policies, the closed-form heuristic $\pi_{\hat B,\varepsilon}$
from~\eqref{eq:plan} and the step-optimal
policy $\pi^*_{\hat B}$ from Theorem~\ref{thm:optpolicy} obtained from a solution of
$$\argmin_{(a, t)\in\R^{d+1}}\big\{t\ :\ \hat Ba=-z,\ -t\cdot\mathbf{1}_d\le a\le t\cdot\mathbf{1}_d\big\}$$
and scaled to $\mathcal{A}$ as explained in Remark~\ref{rem:closedform}.
Figure~\ref{fig:abl-lp} shows the reward against the evaluation step, where we see that the
closed-form heuristic also reaches the optimum but requires more steps.

\subsection{Varying context within episodes}\label{sec:abl-violations}

A central assumption of our theoretical framework is that the context $W$ is constant over an
episode. In this section, we study how AC-WM copes with violations of this assumption. 
We study a dynamics $f(s, a, W)=s+A_W\cdot a$ on $\R^d$
with a general invertible $A_W\in\R^{d\times d}$
where
Proposition~\ref{prop:fitb} yields that a window of $k=1$ suffices. Instead of fixing $A_W$ over an
episode, we draw $A_W$ anew at every step according to a \emph{switch rate} $r\in[0,1]$. As a
controller at the target applies the zero action whatever the gain, a switch only matters while the
controller approaches the target. We therefore restrict the action set to
$\mathcal{A}=[-0.1,0.1]^d$, which makes the approach long enough for several switches.

Fitting $\hat B$ on the full history as in Section~\ref{sec:inference} mixes the gains before and
after a switch. We therefore refit $\hat B$ before every step on a sliding window of the last $n$
transitions,
\begin{equation}
    \label{eq:bhat-window}
    \hat B_{t} := \big(D_{t-n:n}^\top A_{t-n:n} + \reg\,\hat B_{t-1}\big)\big(A_{t-n:n}^\top A_{t-n:n} + \reg I\big)^{-1},
\end{equation}
which is~\eqref{eq:bhat} with the ridge centered at the previous estimate $\hat B_{t-1}$ instead of
at $0$. We use $n=d$ and scale $\reg$ by $0.1^2$ to the smaller action set.

\begin{figure}[ht!]
    \centering
    \includegraphics[width=\textwidth]{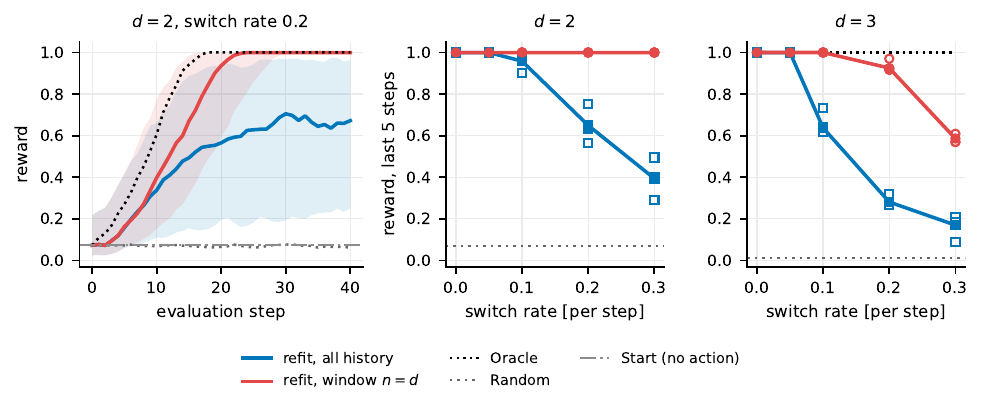}
    \caption{Context switches at test time for AC-WM trained without switches, actions in
    $[-0.1,0.1]^d$. \emph{Left:} reward against the evaluation step.
    \emph{Middle, right:} mean reward over the last $5$ steps against the switch rate
    $r$. Medians over $3$ seeds with $100$ evaluation episodes each.}
    \label{fig:abl-switch}
\end{figure}

In the first experiment, we train AC-WM with $k=1$ on data with a constant context per episode and
evaluate it for varying switch rates. Figure~\ref{fig:abl-switch} shows that with the
sliding-window refit, 
AC-WM keeps a reward of $1.00$ at the end of the episode for $d=2$ at every switch rate and for
$d=3$ up to $r=0.1$, where the refit on the full history already drops to $0.64$. The reward
decreases only for $d=3$ and $r\ge 0.2$, to $0.93$ at $r=0.2$ and $0.59$ at $r=0.3$. At $r=0.3$, the
matrix $A_W$ is redrawn on average every
$1/r\approx 3.3$ steps, barely longer than the $d=3$ linearly independent
transitions that determine a $3\times 3$ gain, making the task without information when dynamics
change almost impossible to solve.

\begin{figure}[ht!]
    \centering
    \includegraphics[width=\textwidth]{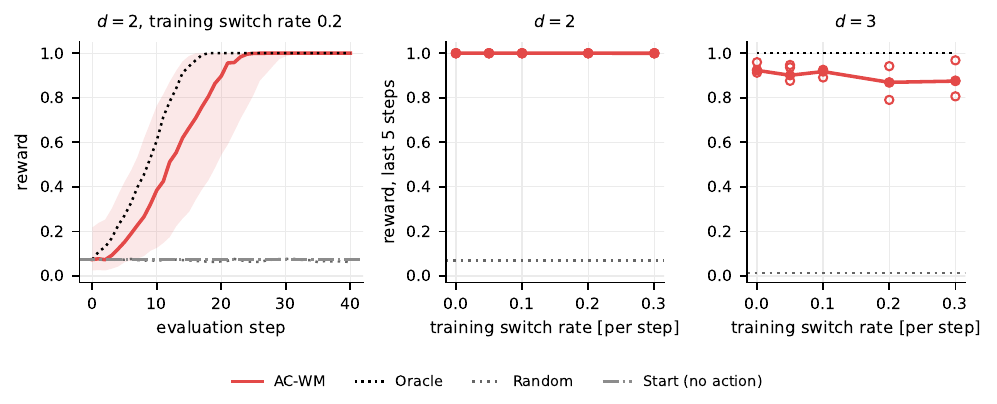}
    \caption{AC-WM trained on data with switch rate $r$ and evaluated at switch rate $0.2$ with the
    sliding-window refit~\eqref{eq:bhat-window}. \emph{Left:} reward against the evaluation step
    for $d=2$ and the models trained at $r=0.2$. \emph{Middle, right:} mean reward over the last
    $5$ of the $40$ steps against $r$ for $d=2$ and $d=3$. Aggregation as in
    Figure~\ref{fig:abl-switch}.}
    \label{fig:abl-swtrain}
\end{figure}

In the second experiment, the training data contain switches as well,
without additional information when a switch took place.
We train AC-WM with $k=1$
unchanged on data collected at switch rate $r$ and
evaluate every model at switch rate $r=0.2$ with the sliding-window refit from above. Figure~\ref{fig:abl-swtrain} shows
that although the per-episode estimate $\hat B(\theta,\tau)$ in $\Ls_{\mathrm{dyn}}$ and
$\Ls_{\mathrm{con}}$ assumes a constant gain per episode, AC-WM learns an encoder with which the
closed-loop controller can cope with switches at test time.

\subsection{Actuator non-linearities}\label{sec:abl-actuators}

\begin{figure}[ht!]
    \centering
    \includegraphics[width=\textwidth]{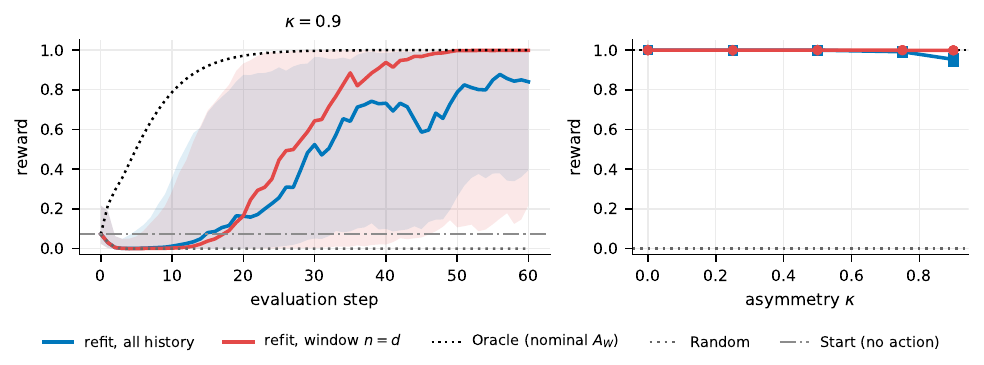}
    \caption{Asymmetric actuators, moving $(1+\kappa)$ times a positive and $(1-\kappa)$ times a
    negative command. \emph{Left:} reward against the evaluation step at $\kappa=0.9$.
    \emph{Right:} score against $\kappa$. The oracle applies the closed-form step with the mean
    gain $A_W$.}
    \label{fig:abl-asym}
\end{figure}

In this section, we investigate the effect of actuator non-linearities on the performance of AC-WM.
First, we consider $f(s,a,W)=s+A_W\cdot\mathrm{asym}_\kappa(a)$ with 
$$\mathrm{asym}_\kappa(a)_i:=\begin{cases}
    (1+\kappa)a_i,\text{ if } a_i\ge 0\\
    (1-\kappa)a_i,\text{ if } a_i<0
\end{cases}$$
leading to asymmetric behavior of the actuators, although the dynamics $f$ is
still driftless. However, $f$ is no longer reversible
and an anchored data collection where the actions are inverted is
not possible any more. Thus, the data is stored as collected, prepending an additional $0$ at the
beginning. Figure~\ref{fig:abl-asym} shows that AC-WM can solve the task under varying asymmetries.

Next, we want to evaluate how AC-WM performs under actuator friction effects, like stiction. Specifically, we
consider $f(s,a,W)=s+A_W\,\mathrm{stic}_\mu(a)$ with
$\mathrm{stic}_\mu(a)_i:=\mathrm{sign}(a_i)\max(|a_i|-\mu,0)/(1-\mu)$, so that an actuator does not
move below an action value of $\mu$.
Then $f$ is not
driftless and it is easy to see that for $\mu>0$, an action-coordinate system cannot exist. 

\begin{figure}[ht!]
    \centering
    \includegraphics[width=\textwidth]{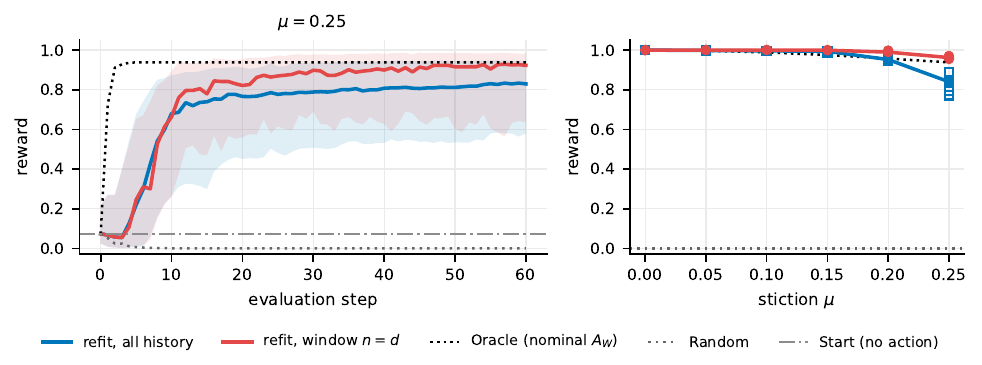}
    \caption{Stiction of width $\mu$ in every actuator. \emph{Left:} reward against the
    evaluation step at $\mu=0.25$. \emph{Right:} score against $\mu$. }
    \label{fig:abl-stiction}
\end{figure}

The data collection walks with a reduced action space $\alpha\cdot\mathcal{A}$ with $\alpha=0.3$, so
that a large fraction $\mu/\alpha$ of actions
do not move the system. For $\mu\ge0.2$, a few training episodes do not
move at all and we remove their estimates $\hat B=0$ from $\Ls_{\mathrm{con}}$.
Figure~\ref{fig:abl-stiction} shows that AC-WM with
the sliding-window refit can reach the target.
As the oracle applies $a=A_W^{-1}(s_W-s)$ scaled into $\mathcal{A}$, it stops moving once every
component of $A_W^{-1}(s_W-s)$ is at most $\mu$ and AC-WM is able to get closer to the target than
the oracle.

\subsection{Sensitivity to observation noise}\label{sec:abl-noise}

The design of AC-WM, where a closed-form controller is fitted online, may make it susceptible to
additional observation noise.
In this section, we therefore investigate how sensitive AC-WM, and particularly the derived controller,
is to noise in image observations not seen during training.
For that, we take the best image configuration of AC-WM on $\interferobot$ and on $\cheetah$
(see Table~\ref{tab:grid-configs}). 

\begin{figure}[ht!]
    \centering

    \begin{subfigure}[t]{0.9\textwidth}
        \centering
        \includegraphics[width=0.7\textwidth]{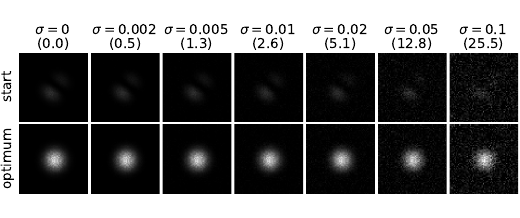}
        \includegraphics[width=0.28\textwidth]{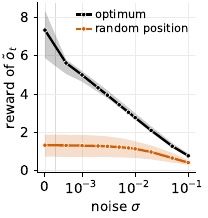}
        \caption{$\interferobot$ (only first frame of $16$-frame stack)}
    \end{subfigure}\hfill
    \begin{subfigure}[t]{0.9\textwidth}
        \centering
        \includegraphics[width=0.7\textwidth]{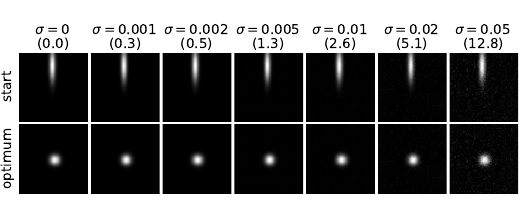}
        \includegraphics[width=0.28\textwidth]{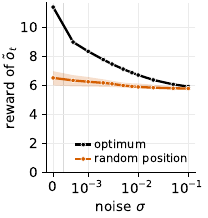}
        \caption{$\cheetah$}
    \end{subfigure}

    \caption{Image observations at increasing noise level $\sigma$ (in brackets the
    standard deviation in gray levels) at the start and at the optimum of
    one evaluation episode.}
    \label{fig:noise-examples}
\end{figure}

In our first experiment, we load the models trained on the original datasets and add, at test time,
white noise of standard deviation $255\cdot\sigma$ independently to each pixel of the observation
$o_t$, and clip each pixel to $[0,255]$ afterwards. Only the controller receives the resulting
observation $\tilde o_t$, while the reward is computed from the original state $s_t$ and
observation $o_t$. A noise level hence changes the controller and not the measurement of its
performance. Note that the reward of the studied tasks is highly sensitive to small deviations.
Adding exogenous noise therefore makes these scenarios considerably more challenging and potentially
unsolvable, as the received image and reward are not consistent anymore.
Figure~\ref{fig:noise-examples} shows example images for varying noise levels $\sigma$ and how the
reward degrades if it is computed from the noisy images.

\begin{figure}[ht!]
    \centering
    \begin{subfigure}[t]{0.49\textwidth}
        \centering
        \includegraphics[width=\textwidth]{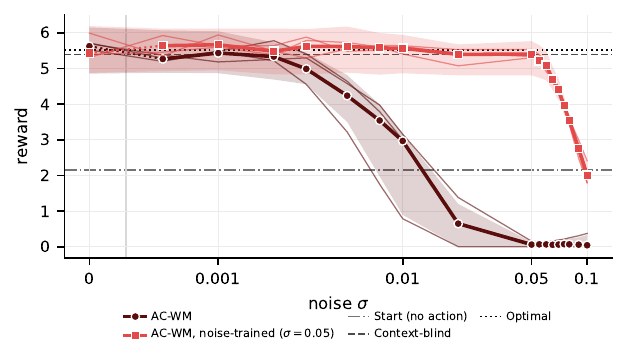}
        \caption{$\interferobot$}
    \end{subfigure}\hfill
    \begin{subfigure}[t]{0.49\textwidth}
        \centering
        \includegraphics[width=\textwidth]{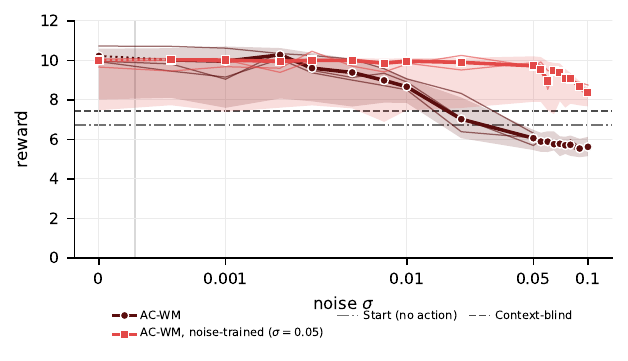}
        \caption{$\cheetah$}
    \end{subfigure}
    \caption{Final reward of AC-WM against the test-time observation noise $\sigma$, trained on
    original data and on partially noised data with $\sigma=0.05$. Thick lines are
    the median over $30$ episodes for each of $3$ seeds, pooled, bands the interquartile range,
    thin lines the median of each seed.}
    \label{fig:noise-reward}
\end{figure}

In our second experiment, we retrain both configurations on the same datasets and only replace, in
every batch, a random half of the episodes by noisy copies at the fixed noise level $\sigma=0.05$,
with fresh noise per pixel, frame and batch, to keep the original task formulation solvable in
principle. Figure~\ref{fig:noise-reward} shows the final reward against $\sigma$. When trained on
the original dataset, AC-WM copes with a certain degree of noise, but its performance then degrades
quickly. When trained on a noisy dataset, AC-WM copes with a much higher degree of noise and
degrades once the noise at test time exceeds the noise level seen in training. Hence,
AC-WM is sensitive to observation noise outside its training distribution, and adding noise to the
training images is sufficient to make it robust up to the trained level.

\section{Implementation details}

\subsection{Tensions in loss terms}\label{sec:tensions}

All experiments share one set of weights, $\lambda_{\mathrm{dyn}} = \lambda_{\mathrm{con}} =
\lambda_{\mathrm{rad}} = \lambda_{\mathrm{var}} = 1$, $\lambda_{\mathrm{tgt}} = 2$ and
$\lambda_{\mathrm{rew}} = 0.1$, together with the anisotropy threshold $\nu = 4$ in~\eqref{eq:con}
and the variance floor $\sigma_{\min} = 1$. Two environments deviate. On $\optiland$ and
$\lighttunnel$, we use $\lambda_{\mathrm{tgt}} = 32$, and on $\optiland$ additionally
$\lambda_{\mathrm{dyn}} = 0.03$ for the MTF observation and $\lambda_{\mathrm{dyn}} = 0.06$ for the
rendered image.

These loss terms create tensions in the training, where the sharpest is between $\Ls_{\mathrm{tgt}}$ and
$\Ls_{\mathrm{var}}$: the first contracts the frames of $\tau\cap\mathcal{T}_C$ onto the origin, the
second keeps a floor under the spread of every latent coordinate over the batch. The frames in
$\mathcal{T}_C$ are a very small part of a batch and contracting them alone barely moves that
spread. What the floor resists is the global shrinking of the latent by which the encoder achieves
it. Raising the weight of $\Ls_{\mathrm{tgt}}$ therefore need not sharpen the anchor, as it
contracts the latent near the target and away from it alike, and the resolution improves by far less
than the weight. The floor competes with $\Ls_{\mathrm{con}}$ as well, since a latent of larger
scale carries a gain of larger determinant, which the first term of~\eqref{eq:con} pins to $1$.

\subsection{Implementation of $\scale_{\mathcal{A}}$}\label{sec:scaleA}

In this section we give a closed form for the action $\scale_{\mathcal{A}}(v)$
of~\eqref{eq:plan}.
Writing
$\|\cdot\|_I$ for $\|\cdot\|_B$ with $B = I$, the gauge of the action set itself whose closed unit
ball is $\mathcal{A}$, it is
$$\scale_{\mathcal{A}}(v) := \frac{v}{\max\{1, \|v\|_I\}} ,$$
so a $v$ outside $\mathcal{A}$ is pulled back onto its boundary and one inside stays untouched. This
is not a component-wise saturation: for the box $\mathcal{A} = [-1,1]^d$ it divides by $\max\{1,
\|v\|_\infty\}$ rather than clipping every coordinate, so the action keeps the direction the
pseudoinverse picked and only its length is cut.

\subsection{Numerical stability}\label{sec:numerical-stability}

For numerical stability we compute $\det(\hat B \hat B^\top)^{1/2}$
in~\eqref{eq:con} as the absolute product of the diagonal of $R$ in a QR decomposition of $\hat B^\top$,
and the action~\eqref{eq:plan} as the least-squares solution of the stacked system $[\hat B;
\sqrt{\varepsilon} I]\, a = [-z; 0]$. Both are the quantities written above, but neither forms
$\hat B^\top \hat B$ or $\hat B \hat B^\top$, whose condition number is the square of that of
$\hat B$. The per-episode estimates~\eqref{eq:bhat} are occasionally near-singular in every
task, and there the normal equations lose the gradient of~\eqref{eq:con} and perturb the planned
action in single precision, while the QR and least-squares forms are backward stable.
Moreover, AC-WM standardizes the reward before training: with $\mu_R$ and $\sigma_R$ the mean and
standard deviation of the reward over all transitions of the training data, the reward head
$r_\psi$ regresses $(R_t - \mu_R)/\sigma_R$ instead of $R_t$ in $\Ls_{\mathrm{rew}}$. This is a
strictly increasing affine map, so it leaves the ordering constrained by $\Ls_{\mathrm{rad}}$
in~\eqref{eq:rad} unchanged and only removes the unit of the reward from $\Ls_{\mathrm{rew}}$.

\end{document}